\documentclass{article}

\usepackage{microtype}
\usepackage{graphicx}
\usepackage{booktabs} 

\usepackage{hyperref}

\usepackage[accepted]{icml2024}

\usepackage{amsmath}
\usepackage{amssymb}
\usepackage{mathtools}
\usepackage{amsthm}

\usepackage[capitalize,noabbrev]{cleveref}

\theoremstyle{plain}
\newtheorem{theorem}{Theorem}[section]
\newtheorem{proposition}[theorem]{Proposition}
\newtheorem{corollary}[theorem]{Corollary}
\theoremstyle{remark}
\newtheorem{remark}[theorem]{Remark}
\AddToHook{env/proposition/begin}{\crefalias{theorem}{proposition}}
\AddToHook{env/corollary/begin}{\crefalias{theorem}{corollary}}
\AddToHook{env/remark/begin}{\crefalias{theorem}{remark}}

\usepackage[textsize=tiny]{todonotes}

\icmltitlerunning{StrWAEs to Invariant Representations}

\usepackage{nicefrac}       
\usepackage{xcolor}         

\usepackage{amsmath,amsfonts,bm}
\def\plaineqref#1{(\ref{#1})}
\DeclareMathOperator{\Expect}{\mathbb{E}}
\newcommand\independent{\protect\mathpalette{\protect\independenT}{\perp}}
\def\independenT#1#2{\mathrel{\rlap{$#1#2$}\mkern2mu{#1#2}}}

\usepackage{lscape}
\usepackage{color}
\usepackage{setspace}
\usepackage{enumitem}
\usepackage{makecell}
\usepackage{subcaption} 
\usepackage{tikz}
\usetikzlibrary{bayesnet}
\usetikzlibrary{arrows}
\usepackage{array}
\usepackage{multirow}
\usepackage{footnote}
\newcolumntype{M}[1]{>{\centering\arraybackslash}m{#1}}

\begin{document}

\twocolumn[
\icmltitle{StrWAEs to Invariant Representations}



\icmlsetsymbol{equal}{*}

\begin{icmlauthorlist}
\icmlauthor{Hyunjong Lee}{equal,yyy}
\icmlauthor{Yedarm Seong}{equal,zzz}
\icmlauthor{Sungdong Lee}{xxx}
\icmlauthor{Joong-Ho Won}{yyy,zzz}
\end{icmlauthorlist}

\icmlaffiliation{yyy}{Department of Statistics, Seoul National University, Seoul, Korea}
\icmlaffiliation{zzz}{Interdisciplinary Program in Artificial Intelligence, Seoul National University, Seoul, Korea}
\icmlaffiliation{xxx}{Department of Medicine, Yong Loo Lin School of Medicine, National University of Singapore, Singapore}

\icmlcorrespondingauthor{Joong-Ho Won}{wonj@stats.snu.ac.kr}

\icmlkeywords{Optimal transport, Wasserstein metric, Variational representations, Latent variable models, Generative models}

\vskip 0.3in
]



\printAffiliationsAndNotice{\icmlEqualContribution} 

\begin{abstract}
Autoencoders 
have become an indispensable tool for generative modeling and representation learning in high dimensions. 
Imposing structural constraints such as conditional independence in order to capture invariance of latent variables to nuisance information has been attempted through adding \textit{ad hoc} penalties to the loss function mostly in the variational autoencoder (VAE) context, 
often based on heuristics. 
This paper demonstrates
that Wasserstein autoencoders (WAEs) are highly flexible in embracing such structural constraints. 
Well-known extensions of VAEs for this purpose are gracefully handled within the framework of WAEs.
In particular, given a conditional independence structure of the generative model (decoder), corresponding encoder structure and penalties are \emph{derived}
from the functional constraints that define the WAE. These structural uses of WAEs, termed StrWAEs (``stairways''), open up a principled way of penalizing autoencoders to impose structural constraints.
Utilizing these advantages, we present a handful of results on semi-supervised classification, conditional generation, and invariant representation tasks.
\end{abstract}

\section{Introduction}\label{sec:intro}
The ability to learn informative representations of data with minimal supervision is a key challenge in machine learning \citep{tschannen_recent_2018}.
To address this challenge, autoencoders have become an indispensable toolkit.
An autoencoder consists of the encoder, which maps the input to a low-dimensional representation, and the decoder, that maps a representation back to a reconstruction of the input.
Thus an autoencoder can be considered a nonlinear factor analysis model as the latent variable provided by the encoder carries the meaning of ``representation'' and
the decoder can  be used for generative modeling of the input data distribution.
%
%
Most autoencoders can be formulated as minimizing some ``distance'' between the distribution $P_X$ of input random variable $X$ and the distribution $g_{\sharp}P_Z$ of the reconstruction $G=g(Z)$, where $Z$ is the latent variable or representation having distribution $P_Z$, $g$ is either deterministic or probabilistic decoder, and $\sharp$ is the push-forward operator (in the latter case $g$ is read as the conditional distribution of $G$ given $Z$), which is variationally described in terms of an 
encoder $Q_{Z|X}$. For instance, the variational autoencoder \citep[VAE,][]{kingma2013auto} minimizes
\begin{align}\label{eqn:VAE}
    & D_{\text{VAE}}(P_X, g_{\sharp}P_Z) \nonumber
    \\&
    =
    \!\!\!
    \inf_{Q_{Z|X}\in\mathcal{Q}} \Expect_{P_X}{\![\mathcal{D}_{KL}(Q_{Z|X} \Vert P_Z) -
    \Expect_{Q_{Z|X}}{\log g(Z)}]} 
\end{align}
over the set of 
probabilistic decoders or
conditional densities $g$ of $G$ given $Z$,
where $\mathcal{D}_{KL}$ is the Kullback-Leibler (KL) divergence, 
and
the Wasserstein autoencoder \citep[WAE,][]{tolstikhin2018wasserstein} minimizes
\begin{equation}\label{eqn:WAE}
    D_{\text{WAE}}(P_X, g_{\sharp}P_Z) 
    =
    \!\!\!\!
    \inf_{Q_{Z|X}\in\mathcal{Q}}
    \Expect_{P_X}{\! \Expect_{Q_{Z|X}}{\! d^p(X, g(Z))}}
\end{equation}
over the set of deterministic decoders $g$,
where $d$ is the metric in the space of input $X$ and $p \geq 1$.
Set $\mathcal{Q}$ restricts the search space for the encoder. In VAEs, a popular choice is 
a class of normal distributions
\begin{equation*}
    \mathcal{Q} = \{ Q_{Z|\{X=x\}} = N(\mu(x), \text{diag}(\Sigma(x))) \mid \mu, \Sigma \in \mathcal{NN} \}
\end{equation*}
where $\mathcal{NN}$ is a class of functions parametrized by neural networks.
In WAEs, the choice
\begin{align}\label{eqn:WAEconstraint}
    \mathcal{Q} = \{Q_{Z|X} \mid
    Q_Z := \Expect_{P_X}{Q_{Z|X}} = P_Z \}
\end{align}
is considered;
$Q_Z$ 
is called an \emph{aggregate posterior} of $Z$.

Of course, the notion of ``informativeness'' depends on the downstream task. The variation in the observations that are not relevant to the particular task is often called ``nuisance'' and is desirable to be suppressed from the representation. For example, 
in semi-supervised learning where the goal is to use labeled as well as unlabeled data to perform learning tasks such as digit generation \citep{van2020survey}, and learning representations separated from class specification performs well \citep{kingma_semi-supervised_2014}; %
in obtaining representations of facial images, those that are invariant to attributes (such as lighting conditions, poses, or presence of eyeglasses) are often sought.
A popular approach to this goal is to explicitly separate informative and nuisance variables in the generative model by factorization. This approach imposes a structure on the decoder. Additionally the encoder is further factorized and a penalty promoting \emph{invariance} of the encoded representation to the nuisance variable can be added. 
A well-known example is 
the  HSIC-constrained VAE \citep[HCV,][]{lopez2018information}, in which a decoder with a nuisance variable is factorized in a similar way to the semi-supervised VAE \cite{kingma_semi-supervised_2014}.  
A resembling factorization of the encoder (variational posterior) is \emph{assumed}, 
and penalties promoting this factorization, such as the Hilbert-Schmidt Independence Criterion \citep[HSIC,][]{gretton2007kernel} are added to the evidence lower bound (ELBO). 
The Characteristic Capturing VAE \citep[CCVAE,][]{joy2021capturing} splits the latent space and only certain elements of the latent variable are associated with the nuisance variables. %
Another example is the Fader Networks \cite{lample_fader_2018}, in which the deterministic decoder takes an additional input of the attribute 
and an adversarial penalty that hinders the accurate prediction of the attribute by the deterministic, unfactorized encoder.

These examples illustrate that, while the generative model (decoder structure) can be chosen suitably for the downstream task, \emph{there is no principled way of imposing the corresponding encoder structure}.
The goal of this paper is to show that the WAE framework allows us to \emph{automatically determine} the encoder structure corresponding to the imposed decoder structure. Specifically, when the deterministic decoder $g$ in \plaineqref{eqn:WAE} is structured to handle the conditional independence relations in the imposed generative model, then the constraint set (amounting to the $\mathcal{Q}$ in \plaineqref{eqn:WAEconstraint}) that makes the left-hand side of \plaineqref{eqn:WAE} a proper (power of) Wasserstein distance determines the factorization of the (deterministic) encoder.
In practice, the hard constraints in $\mathcal{Q}$ are relaxed and \plaineqref{eqn:WAE} is solved in a penalized form. 
Another benefit of the WAE framework is that
the cited constraint set can be \emph{systematically translated to penalties}. Therefore, in addition to the theoretical advantage that the penalized form equals a genuine distributional distance for sufficiently large penalty parameter while that of \plaineqref{eqn:VAE} remains a lower bound of the negative log-likelihood of the model,
the \textit{ad hoc} manner of designing penalties for the assumed encoder structure prevalent in the VAE literature can be avoided in the WAE framework. Further, 
nuisance variables are treated in a unified fashion and the downstream tasks are not limited to semi-supervised classification.


After providing necessary background in \Cref{sec:prelim},
we explain how the WAE framework leads to structured encoders given a generative model through examples reflecting downstream tasks in \Cref{sec:invariant}.
We would call these structured uses of WAEs the \emph{Structured Wasserstein AutoEncoders}, abbreviated as StrWAEs (pronounced ``stairways'').
Various instances of
StrWAEs are experimented in \Cref{sec:experiments} for various datasets
in tasks such as semi-supervised classification, conditional generation, style transfer, attribute manipulation, and obtaining invariant representations.
Several implications of our framework are discussed in \Cref{sec:conclusion}.

\section{Preliminaries}\label{sec:prelim}
In fitting a given probability distribution $P_X$ of a random variable $X$ on a measurable space $(\mathcal{X}, \mathcal{B}(\mathcal{X}))$, where $\mathcal{X} \subset \mathbb{R}^{D}$ equipped with metric $d$, by a generative model distribution $P_G$ of sample $G$ on the same meaurable space, one may consider minimizing the ($p$-th power of) $p$-Wasserstein distance between the two distributions,
i.e., 
\[
    \min_{P_G \in \mathcal{M}} \left\{W_p^p(P_X, P_G)
    := \inf_{\pi \in \mathcal{P}(P_X, P_G)}\Expect_{\pi}d^p(X, G) \right\}
    .
\] 
Here, $\mathcal{M}$ is the model space of probability distributions, $\mathcal{P}(P_X, P_G)$ is the coupling or the set of all joint distributions on $(\mathcal{X}\times\mathcal{X}, \mathcal{B}(\mathcal{X}\times\mathcal{X}))$ having marginals $P_X$ and $P_G$. Often the sample $G$ is generated by transforming a variable in a latent space. When $G \stackrel{\text{a.s.}}{=} g(Z)$ for a latent variable $Z$ in a probability space $(\mathcal{Z}, \mathcal{B}(\mathcal{Z}), P_Z)$, $\mathcal{Z} \subset \mathbb{R}^{l}$ (typically $l \ll D$), and measurable function $g$, then $P_G$ is denoted by $g_{\sharp}P_Z$.
In this setting, as discussed in \Cref{sec:intro}, \citet{tolstikhin2018wasserstein} show that $W_p^p(P_X, g_{\sharp}P_Z) = D_{\text{WAE}}(P_X, g_{\sharp}P_Z)$ (see \plaineqref{eqn:WAE}), with the constraint set given in \plaineqref{eqn:WAEconstraint}. It is further claimed by \citet[Theorem A.1]{patrini2020sinkhorn} that the set of probabilistic encoders $Q_{Z|X}$ can be reduced to be deterministic, i.e., $Z \stackrel{\text{a.s.}}{=} f(X)$ for $f$ measurable. 
However, their proof relies on the existence of a right inverse $\tilde{g}$ of $g$ when the codomain of the latter is restricted to its range. Unfortunately, it is incorrectly stated that  $(\tilde{g}\circ g)_{\sharp}P_Z(A)$ is equal to $P_Z(\tilde{g}^{-1}(g^{-1}(A))$, whereas the correct statement is $(\tilde{g}\circ g)_{\sharp}P_Z(A)=P_Z(g^{-1}(\tilde{g}^{-1}(A)))$. From the latter, the key equality $(\tilde{g} \circ T)_{\sharp}P_X = P_Z$, where $T$ is the optimal transport map, does not hold. 
To this end, if $\tilde{g}$ is a \emph{left} inverse of $g$, the desired equality holds.
The reason that a right inverse is needed in \citet{patrini2020sinkhorn} is to ensure that $g \circ (\tilde{g} \circ T) = T$ almost surely in $P_X$ and treat $\tilde{g} \circ T$ as the sought deterministic encoder $f$. To achieve this goal with a left inverse, a more involved argument is needed.
The proof of the following result can be found in \Cref{sec:proofs}.

\begin{theorem}\label{thm:deterministic}
    If $P_X$ is not atomic, a cost function $c$ is continuous,
    and the measurable function $g: \mathcal{Z}\to\mathcal{X}$ is injective, then
    \begin{equation}\label{eqn:WAE0}
        W_c(P_X, g_{\sharp}P_Z) = 
        \inf_{f\in\mathcal{Q}} \Expect_{P_X} c(X, g(f(X)))
        ,
    \end{equation}
where $\mathcal{Q}$ is the set of all measurable functions from $\mathcal{X}$ to $\mathcal{Z}$ such that $f_{\sharp}P_X = P_Z$.
\end{theorem}
%
%
\begin{remark}\label{rmk:injective}
    Injectivity of decoder $g$ can be imposed by using convolutional layers with leaky ReLU activation function; $g$ is injective if the convolution kernels form bases of the corresponding vector spaces, which occurs almost surely if they are initialized randomly \cite{puthawala2022globally}.
\end{remark}

In practice the set $\mathcal{Q}$ can be relaxed to $\mathcal{F}$, a class of all measurable functions paremeterized by deep neural networks, which contains a minimizer of the right-hand side of \plaineqref{eqn:WAE0}; the constraint $f_{\sharp}P_X = P_Z$ can be met by adding a penalty $\lambda \mathcal{D}(f_{\sharp}P_X \Vert P_Z)$ for sufficiently large multiplier $\lambda > 0$ and a divergence $\mathcal{D}$ between two distributions. Thus the generative modeling problem based on $p$-Wasserstein distance can be formulated as 
\begin{equation}\label{eqn:WAElearning}
    \inf_{g \in \mathcal{G}} \inf_{f \in \mathcal{F}} \{ \Expect_{P_X} \! d^p(X, g(f(X))) \!+\! \lambda \mathcal{D}(f_{\sharp}P_X \Vert P_Z) \},
\end{equation}
for $\mathcal{G}$ a set of injective measurable functions from $\mathcal{Z}$ to $\mathcal{X}$, typically parameterized by deep neural networks. The function $f: \mathcal{X} \to \mathcal{Z}$ has an interpretation of an \emph{encoder} and $g: \mathcal{Z} \to \mathcal{X}$ has an interpretation of a \emph{decoder}.

\begin{figure*}[t]
\vskip 0.1in
\centering
\begin{subfigure}[b]{0.23\textwidth}
    \centering
    \scalebox{0.8}{
    \begin{tikzpicture}[node distance={5mm}, main/.style = {draw, circle}] 
    \node[obs] (x) [label={[xshift=3mm]above: $g_1$}] {$G$};%
    \node[obs, above=of x, xshift=1.5cm] (y1) {$Y_1$}; %
    \node[latent, above=of x] (z) {$Z_1$}; %
    \node[latent, above=of z, draw=white, yshift=-0.6cm] (z2) [label={[xshift=3mm]above: $g_n$}] {$\vdots$}; %
    \node[latent, above=of z2] (zn) {$Z_n$}; %
    \node[latent, above=of z2, xshift=1.5cm, path picture={\fill[gray!25] (path picture bounding box.south) rectangle (path picture bounding box.north west);}] (yn) {$Y_n$};
    \edge {y1, z} {x} 
    \edge {z2} {z}
    \edge {zn, yn} {z2}
    \end{tikzpicture}
    }
    \caption{Chain model}\label{fig:graph-MNIST-vgg:chain}
\end{subfigure}
\begin{subfigure}[b]{0.23\textwidth}
\centering
    \scalebox{0.8}{%
    \begin{tikzpicture}[node distance={10mm}, main/.style = {draw, circle}] 
     \node[obs] (x) [label=above:$g$] {$G$};
     \node[latent,above=of x, xshift=1cm, path picture={\fill[gray!25] (path picture bounding box.south) rectangle (path picture bounding box.north west);}] (s) {$Y$}; 
     \node[latent,above=of x,xshift=-1.2cm] (z) {$Z$}; %
     \edge {s,z} {x} 
    \end{tikzpicture}%
    }
\caption{M2 model}\label{fig:graph-MNIST-vgg:MNIST}
\end{subfigure}
\begin{subfigure}[b]{0.23\textwidth}
    \centering
    \scalebox{0.8}{%
    \begin{tikzpicture}[node distance={10mm}, main/.style = {draw, circle}] 
     \node[obs] (x) [label=right:$g$] {$G$};%
     \node[latent, above=of x, xshift=1.5cm, path picture={\fill[gray!25] (path picture bounding box.south) rectangle (path picture bounding box.north west);}] (s) {$S$}; %
     \node[latent, above=of x] (z) {$Z$}; %
     \node[latent, above=of x,xshift=-1.5cm, path picture={\fill[gray!25] (path picture bounding box.south) rectangle (path picture bounding box.north west);}] (y) {$Y$}; %
     \edge {s,y,z} {x} 
    \end{tikzpicture}%
    }
    \caption{M2 + nuisance}\label{fig:graph-MNIST-vgg:vgg}
\end{subfigure}
\begin{subfigure}[b]{0.23\textwidth}
\centering
    \scalebox{0.8}{%
    \begin{tikzpicture}[node distance={5mm}, main/.style = {draw, circle}] 
    \node[obs] (x) [label={[xshift=3mm]above: $g_1$}] {$G$};%
    \node[obs, above=of x, xshift=2cm] (s) {$S$}; %
    \node[latent,above=of x] (w) [label={[xshift=3mm]above: $g_2$}]  {$Z_1$}; %
    \node[latent,above=of w, xshift=2cm, path picture={\fill[gray!25] (path picture bounding box.south) rectangle (path picture bounding box.north west);}] (y) {$Y$};
    \node[latent,above=of w] (z) {$Z_2$}; %
    \edge {s,w} {x} 
    \edge {y,z} {w} 
    \end{tikzpicture}%
    }
\caption{stacked model}\label{fig:graph-MNIST-vgg:fair}
\end{subfigure}
\caption{Examples of generative models for StrWAEs. Gray nodes (resp. white nodes) represent the observable (resp. missing) variables. Half-filled nodes indicate that they are partially observable. (b), (c), and (d) are special cases of (a).}
\label{fig:graph-MNIST-vgg}
\end{figure*}
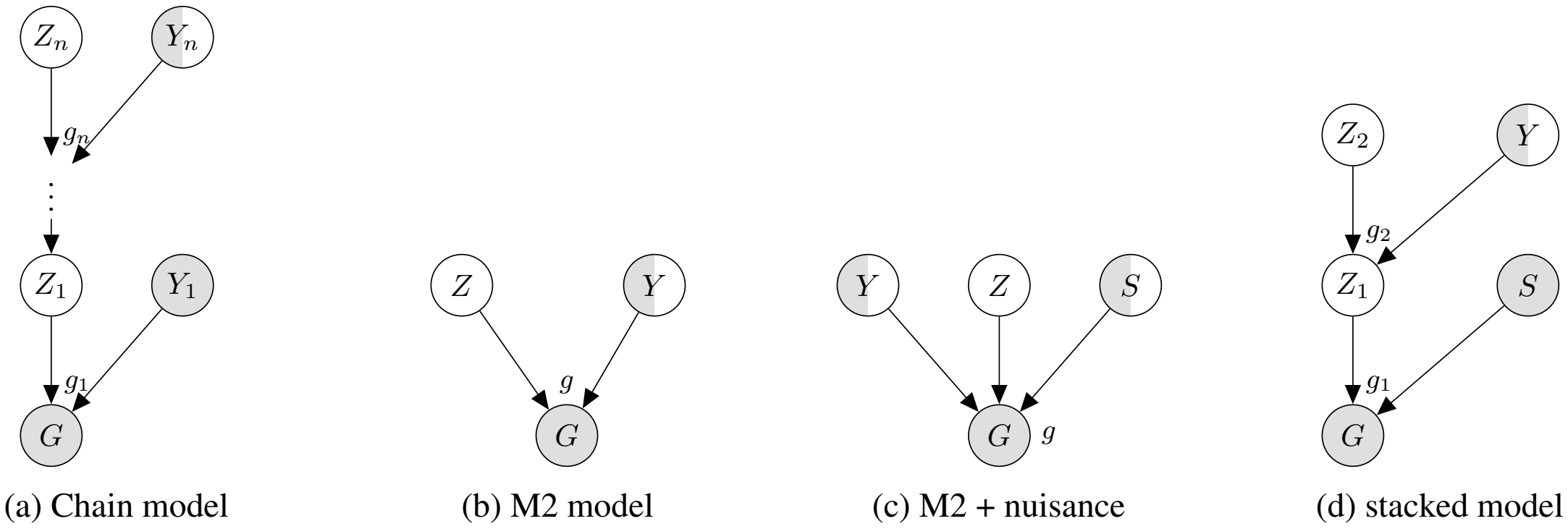

\section{Learning invariant representations with StrWAEs}\label{sec:invariant}

In this section, we illustrate how a WAE is fully specified by a model of decoder. Consider the graphical models of \Cref{fig:graph-MNIST-vgg:chain}
, which we call the chain model.
As we see in \Cref{rmk:missing} and \Cref{sec:invariant}, the chain model is flexible and captures many of the decoder structures considered in the VAE literature
\cite{kingma_semi-supervised_2014, louizos2016variational, lopez2018information, joy2021capturing, feng2021shot}.
Variables $Y_i \in \mathcal{Y}_i \subset \mathbb{R}^{k_i}$ for $i = 1, \dots, n$ represent the observed nuisance variables but $Y_n \in \mathbb{R}^{k_n}$ may be partially observed. The $Z_i \in \mathcal{Z}_i \subset \mathbb{R}^{l_i}$ for $i = 1, \dots, n$ is a latent variable carrying information of $Y_{i+1}, \dots, Y_{n}$ about $G$ with which we want to mimic the observable variable $X$. Here, $Y_1, \dots, Y_n$ are assumed to be independent. Notice that all functions are measurable.

\subsection{Formulating the Wasserstein Distance as Structured Autoencoder}

\paragraph{Notation.} First, we define some notation for readability.
\vspace{-3mm}
\begin{itemize}
  \setlength\itemsep{0mm}
    \item $\mathcal{A}_0: h \mapsto (\cdot, h(\cdot))$ 
    \item $\mathcal{A}_1: f \mapsto ((x,s,y) \mapsto (s,y, f(x,s,y)))$, i.e., $(\mathcal{A}_1 f)(x,s,y) = (s, y, f(x, s, y))$; $s$ can be omitted.
    \item $(f_1, f_2): x \mapsto (f_1(x), f_2(x))$
    \item $Y_{i:j} = (Y_i, \dots, Y_j)$, $\mathcal{Y}_{i:j} = \Pi_{k=i}^{j} \mathcal{Y}_k$ for $i \leq j$
    \item The joint distribution $P_{XY_{1:n}}$ of $X$ and $Y_{1:n}$ has marginals $P_X, P_{Y_1}, \dots, P_{Y_n}$
\end{itemize}
The operators $\mathcal{A}_i$ are related to the graph of the function, and the subscript indicates how many elements to fix when drawing the graph.
\vspace{-3mm}

\paragraph{Complete data.} 
For the chain model, we derive simple autoencoder forms of the Wasserstein distance between the data distribution and the generative model following the approach in \Cref{thm:deterministic}. 
The chain model well-defines the joint distribution $P_{GY_{1:n}} = P_{G|Y_{1:n}}P_{Y_{1:n}} = (g(Y_{1:n}, \cdot)_{\sharp}P_{Z_n}) P_{Y_{1:n}}$ where $g(y_{1:n}, z) := g_1(Y_1,\cdots, g_n(Y_n, z))$. However, since the decoder $g$ depends both on the observable $Y_{1:n}$ and latent variable $Z_{n}$, whether an equivalent of \Cref{thm:deterministic} holds for the chain model remains a question. The following theorem answers this question affirmatively. When all the input variables are observed, the encoder that takes as inputs the observed labels $Y_{1:n}$ in addition to $X$ and the distributional constraints are naturally derived during formulation.

\begin{theorem}\label{thm:supervised-obj}
    If the conditional distributions $P_{X|Y_{1:n}}$ are non-atomic and $g_1, \dots, g_n$ are injective, then
    \begin{align}\label{eqn:supervised-chain}
        & W_p^p(P_{X Y_{1:n}}, P_{G Y_{1:n}}) 
        \nonumber \\
        & = \inf_{f \in \mathcal{F}} \! \Expect_{P_{X Y_{1:n}}} d^p(X, g\circ(\mathcal{A}_1 f)(X,Y_{1:n})),
    \end{align}
    where $\mathcal{F} = \{f: \mathcal{X} \times \mathcal{Y}_{1:n} \to \mathcal{Z}_n \mid (\mathcal{A}_1f)_{\sharp} P_{X Y_{1:n}} = (\bigotimes_{i=1}^n P_{Y_i}) \otimes P_{Z_n}\}$.
\end{theorem}

%
The proof is given in \Cref{sec:proof-supervised-obj}. 
This result states that the encoder $f$ should satisfy the constraint $f(X, Y_{1:n}) \!\stackrel{d}{=}\! Z_n$ and $f(X, Y_{1:n}) \!\independent\! Y_{1:n}$, where $\stackrel{d}{=}$ denotes equality in distribution.
The intuition behind \Cref{thm:supervised-obj} is as follows. 
In unstructured WAEs, in order to find the optimal transport between the distribution $P_X$ and the decoded one $g(Z)$, the aggregated posterior $f_{\sharp}P_X$ 
should match perfectly the prior distribution $P_Z$. If there is a observed nuisance variable $Y \equiv Y_{1:n}$ and the decoder takes the form of $g(Y, Z_n)$, then the \textit{joint} distributions of the pairs $(X, Y)$ and $(g(Y, Z_n), Y)$ need to be close. Within the WAE framework, proceeding as above, the encoder should take both $X$ and $Y$ as input and the distribution of $f(X, Y)$ should match perfectly that of the latent variable $Z_n$, i.e., $f(X, Y) \stackrel{d}{=} Z_n$. Since $Y$ and $Z_n$ are independent by construction, so should be $Y$ and $f(X, Y)$, i.e., $f(X, Y) \independent Y$.
We also emphasize that the functional form of the encoder \emph{mirrors} that of the decoder.

\paragraph{Missing observations.}
If $Y_n$ is missing, then only $X, Y_1, \dots, Y_{n-1}$ are observable hence we can estimate the Wasserstein distance between $P_{XY_{1:(n-1)}}$ and $P_{GY_{1:(n-1)}}$.
\Cref{thm:supervised-obj} applies directly if we replace $P_{Z_n}$ with $P_{Y_n} \otimes P_{Z_n}$:
\begin{align}\label{eqn:missing-deterministic}
    & W_p^p(P_{XY_{1:(n-1)}}, P_{GY_{1:(n-1)}}) \!=\!\! \inf_{(h,\breve{h}) \in \mathcal{H}} \! \Expect_{P_{XY_{1:(n-1)}}} \big[ 
    \nonumber \\
    & \qquad d^p(X, g \circ (\mathcal{A}_1(h, \breve{h}))(X, Y_{1:(n-1)})) \big],
\end{align}
where $\mathcal{H} = \{(h, \breve{h}) | h :\! \mathcal{X} \!\times\! \mathcal{Y}_{1:(n-1)} \!\to\! \mathcal{Y}_n, \breve{h} :\! \mathcal{X} \!\times\! \mathcal{Y}_{1:(n-1)} \!\to\! \mathcal{Z}_n, (h, \breve{h})_{\sharp}P_{XY_{1:(n-1)}} = P_{Y_n} \otimes P_{Z_n} \}$.
However, the pair $(h, \breve{h})$ yields an unintuitive structure $h(X, Y_{1:(n-1)}) \stackrel{d}{=} Y_n$, $\breve{h}(X, Y_{1:(n-1)}) \stackrel{d}{=} Z_n$. The following result shows that there is an equivalent pair that mirrors the decoder: $f(X, Y_{1:(n-1)}, \tilde{Y}_n^h) \stackrel{d}{=} Z_n$ where $\tilde{Y}^{h}_{n} := h(X, Y_{1:(n-1)})$ for a function $h: \mathcal{X} \times \mathcal{Y}_{1:(n-1)} \to \mathcal{Y}_n$.

\begin{corollary}\label{thm:missing-obj}
    Under the condition of \Cref{thm:supervised-obj}, there holds
    \begin{align}\label{eqn:missing-chain}
        & W_p^p(P_{XY_{1:(n-1)}}, P_{GY_{1:(n-1)}}) = \inf_{(f, h) \in \mathcal{I}}
        \Expect_{P_{XY_{1:(n-1)}}} \big\{ 
        \nonumber \\ 
        & \qquad d^p(X, g\circ(\mathcal{A}_1 f)\circ (\mathcal{A}_0 h)(X,Y_{1:(n-1)})) \big\},
    \end{align}
    where $\mathcal{I} = \{(f,h)| f:\! \mathcal{X} \!\times\! \mathcal{Y}_{1:n} \!\to\! \mathcal{Z}_n, h: \mathcal{X} \!\times\! \mathcal{Y}_{1:(n-1)} \to \mathcal{Y}_n, ((\mathcal{A}_1 f) \circ (\mathcal{A}_0 h))_{\sharp}P_{XY_{1:(n-1)}} \!=\! \textstyle(\bigotimes_{i=1}^n P_{Y_i}) \otimes P_{Z_n} \}$.
\end{corollary}

\begin{remark}\label{rmk:missing}
    (i) \Cref{thm:missing-obj} implies that if $Y_n$ is missing, one can simply write the objective function by replacing $Y_n$ with the $\tilde{Y}_{n}^{h}$, 
    which predicts $Y_n$ from $(X,Y_{1:(n-1)})$, in \plaineqref{eqn:supervised-chain} of the complete data case. The functional constraints are derived in the same manner.
    \\
    (ii) From the independence of $Y_{1:n}$, we can let $h(x,y_{1:(n-1)}) \!\equiv\! h(x)$. We leverage this fact in our experiments.
    \\
    (iii) Let $S = Y_{1:(n-1)} \in \mathbb{R}^{K}, K = \sum_{i=1}^{n-1} k_i$, the set of all observable nuisance variables; $S = \emptyset$ if $n=1$. The chain model reduces to the M2 model (\Cref{fig:graph-MNIST-vgg:MNIST}) or the stacked model (\Cref{fig:graph-MNIST-vgg:fair}), both are from \citet{kingma_semi-supervised_2014}, since we use a deterministic decoder.
\end{remark}
So far, we have assumed that $Y_n$ and $S = Y_{1:(n-1)}$ are independent. However, there are relevant cases in which $Y$ and $S$ are correlated, e.g., $S$ is the age of a person and $Y$ is the indicator of high income in socioeconomic datasets \citep[cf.][]{louizos2016variational}.
In this setting, \emph{conditional}, not joint, modeling is required and we need to derive the Wasserstein distance between $P_{XY|S}$ and $P_{GY|S}$ or between $P_{X|S}$ and $P_{G|S}$. We summarize these results in the \Cref{sec:app-strwae-fair}.

\subsection{Building StrWAEs}

Based on the previous theorem and corollary, we derive the objective function of WAEs for the three decoder models, depicted in \crefrange{fig:graph-MNIST-vgg:MNIST}{fig:graph-MNIST-vgg:fair}, 
allowing for missing data. 
\Cref{rmk:missing} suggests that the chain model generally reduces to two cases: the case with only nuisance variables and the case with nuisance variables and labels. In the latter case, the goal is to find a representation that is independent of nuisance variables but has the information in the labels.
%
\subsubsection{M2 Model}\label{ex:M2}

The M2 model 
has been considered for semi-supervised classification. 
It can be interpreted as the chain model in case $n=1$. Here, variable $Y$ represents the observed nuisance variation, and $Z$
encodes the representation \emph{invariant} to the unwanted variation in $Y$.

For the complete data, recall that the constraint defining $\mathcal{F}$ in \plaineqref{eqn:supervised-chain} is equivalent to
\begin{equation}\label{eqn:constraint_supervised}
    f(X, Y) \stackrel{d}{=} Z
    ,
    \quad
    Y \independent f(X, Y) 
    .
\end{equation}
If $\mathcal{D}$ is a divergence between the distributions of two random variables, such as the maximum mean discrepancy \citep[MMD,][]{gretton2012kernel, rustamov2020closed} or Jensen-Shannon divergence \cite{goodfellow2014generative} and $\mathcal{H}$ is a criterion for measuring independence of two random variables, such as the HSIC or mutual information, then the constraints in \plaineqref{eqn:constraint_supervised} can be written as
\begin{equation*}
    \mathcal{D}(f_{\sharp}P_{XY} \Vert P_Z) = 0,
    \quad
    \mathcal{H}(Y, f(X,Y)) = 0
    .
\end{equation*}
Thus 
a penalized version of \plaineqref{eqn:supervised-chain} is
\begin{align}\label{eqn:conditionalWAE_supervised}
    \inf_{f} & \{ \Expect_{P_{XY}} d^p(X, g\circ(\mathcal{A}_1f)(X,Y)) \nonumber
    \\		
    & \;\; + \lambda_1 \mathcal{D}(f_{\sharp}P_{XY} \Vert P_Z)
    + \mu_1 \mathcal{H}(Y, f(X,Y)) \}
\end{align}
for appropriate $\lambda_1, \mu_1 > 0$.
The first term in \plaineqref{eqn:conditionalWAE_supervised} is the reconstruction error and the second term is the prior matching term, aiming to align the aggregate posterior with the prior distribution. The third term promotes independence between the latent variable $Z$ and the label $Y$ to achieve an invariant representation. In previous studies, this independence term was either arbitrarily included or implicit in the decoder architecture. However, in the WAE framework, it is \emph{naturally} incorporated through the imposed constraint \plaineqref{eqn:constraint_supervised}.

If $Y$ is missing, the constraint set $\mathcal{I}$ in \plaineqref{eqn:missing-chain} is equivalent to 
$h(X) \!\stackrel{d}{=}\! Y, ~ f(X, h(X)) \!\stackrel{d}{=}\! Z, ~ h(X) \!\independent\! f(X, h(X))$.
Proceeding as above, we obtain 
\begin{align}\label{eqn:conditionalWAE_missing}
\inf_{f, h} & \{ \Expect_{P_{X}} d^p(X, g\circ(\mathcal{A}_1f)(X, h(X))) 
    \nonumber \\
    &
    + \lambda_1 \mathcal{D}((f \circ (\mathcal{A}_0h))_{\sharp}P_X \Vert P_Z)
    \\
    &
    + \lambda_2 \mathcal{D}(h_{\sharp}P_X \Vert P_Y)
    \!+\! \mu_1 \mathcal{H}(h(X), f(X, h(X))) \}
    . \nonumber
\end{align}
for appropriate $\lambda_1, \lambda_2, \mu_1 > 0$.
The catch here is that $\mathcal{D}(h_{\sharp}P_X \Vert P_Y)$ involves $Y$ and thus cannot be estimated if the labels are completely missing in the sample. 
Fortunately, it can be estimated if they are \emph{partially observed}. In this semi-supervised setting, $P_Y$ can be estimated from the observed response variables, and the distribution $h_{\sharp}P_X$ of $h(X)$ can be estimated from the whole sample. 
So we need to merge \plaineqref{eqn:conditionalWAE_supervised} and \plaineqref{eqn:conditionalWAE_missing}, akin to how the loss function in a semi-supervised model involves a weighted sum of supervised and unsupervised losses \cite{yang2022survey}.
Note that \plaineqref{eqn:missing-chain} is valid even if the expectation is taken w.r.t. $P_{XY}$, i.e., as if $Y$ is observed. 
If we define a random variable $\hat{Y}_h$ as $\hat{Y}_h = Y$ if $Y$ is observed and $\hat{Y}_h = h(X)$ otherwise, 
then
\begin{align}\label{eqn:conditionalWAE_semisupervised}
    & \Expect_{P_{X\hat{Y}_h}} \! d^p(X, g\circ(\mathcal{A}_1f)(X, \hat{Y}_h)) 
    \!+\! \lambda_1 \mathcal{D}(f_{\sharp}P_{X\hat{Y}_h} \Vert P_Z)
    \nonumber \\
    &\qquad
    \!+\! \lambda_2 \mathcal{D}(P_{\hat{Y}_h} \Vert P_Y)
    \!+\! \mu_1 \mathcal{H}(\hat{Y}_h, f(X, \hat{Y}_h))
\end{align}
is the desired combination of the reconstruction error and penalties that can be minimized by stochastic optimization.

\textbf{Comparison with VAEs.}
In semi-supervised VAEs \cite{kingma_semi-supervised_2014}, the variational posterior is \emph{assumed} to be factorized as $q_{\phi}(y,z|x) = q_{\phi}(y|x)q_{\phi}(z|y,x)$ and is not genuine posterior induced by the Bayes theorem. The first and second factors correspond to $h(x)$ and $f(x,y)$ in $\mathcal{I}$ from \Cref{thm:missing-obj}. While the former factorization is rather arbitrary, the constraints in the encoder set $\mathcal{I}$ are derived from the first principle. 

%
\textbf{Connection to adversarial autoencoders.}
If $\mathcal{D}$ is chosen as the Jensen-Shannon divergence, $\mu = 0$, and $\hat{Y}_h \equiv h(X)$, then \plaineqref{eqn:conditionalWAE_semisupervised} recovers the reconstruction and regularization phases of the semi-supervised version of the adversarial autoencoder \citep[AAE,][]{makhzani2015adversarial}, provided that $P_Y$ is replaced with an equiprobable multinomial distribution and optimization is carried out for each term. 
Since the classification phase of the AAE can be implemented by 
optimizing the third term $\mathcal{D}_{KL}(h_{\sharp}P_X \Vert P_Y)$ over the complete data,
\plaineqref{eqn:conditionalWAE_semisupervised} provides a theoretical justification of the semi-supervised AAE; matching the distribution of $\hat{Y}_h$ directly to $P_Y$ by minimizing the cited functional appears more natural than fitting to an equiprobable model.
Note that both models possess an equivalent number of parameters; the AAE has the learning rates of the optimizer for each of the three phases, while the StrWAE has the penalty coefficients associated with its three penalties.\footnote{\citet{makhzani2015adversarial} suggest to train AAE in several phases. This is equivalent to cyclically minimize the individual terms in \plaineqref{eqn:conditionalWAE_semisupervised}; the number of penalty coefficients is equivalent to that of the learning rates for those phases.}

\subsubsection{Extended M2 model with possibly missing nuisance variables}\label{ex:attributes}

The M2 model can be extended with two additional independent nuisance variables that can be missing. In \Cref{fig:graph-MNIST-vgg:vgg}, $Y$ may represent a person's identity in her portrait, which may be missing, and $S$ partially observed attributes 
in the VGGFace2 dataset \cite{cao2018vggface2}.
In this model, we assume that the number of identities may not be known a priori, which means the test data may contain portraits of new individuals that were not in the training data. 
In this setup we want to obtain a representation $Z$ that is invariant to the two nuisance variables.
\Cref{thm:supervised-obj} and \ref{thm:missing-obj} apply directly by replacing $Y$ with $(S, Y)$ and $\mathcal{Y}$ with $\mathcal{S}\times\mathcal{Y}$.
We then minimize
\begin{equation}\label{eqn:M2ext_semisupervised}
    \begin{split}
        &
        \Expect_{P_{X\hat{S}_{h_1}\hat{Y}_{h_2}}} \! d^p(X, g\circ(\mathcal{A}_1f)(X, \hat{S}_{h_1}, \hat{Y}_{h_2}))
        \\
        & \quad
        \!+\! \lambda_1 \mathcal{D}(f_{\sharp}P_{X\hat{S}_{h_1}\hat{Y}_{h_2}} \Vert P_Z)
        \!+\! \lambda_2 \mathcal{D}( P_{\hat{S}_{h_1}\hat{Y}_{h_2}} \Vert P_{SY} )
        \\
        & \quad
        \!+\! \mu_1 \mathcal{H}((\hat{S}_{h_1},\hat{Y}_{h_2}), f(X, \hat{S}_{h_1}, \hat{Y}_{h_2}))
    \end{split}
\end{equation}
over $f, g, h_1, h_2$ where $\hat{S}_{h_1} = S$ if $S$ is observed and $\hat{S}_{h_1} = h_1(X)$ otherwise, and $\hat{Y}_{h_2} = Y$ if $Y$ is observed and $\hat{Y}_{h_2} = h_2(X)$ otherwise. We underscore that the number of identities may be \emph{infinite}. Accordingly, it is necessary to embed $Y$ into a Euclidean space. 

\subsubsection{Stacked generative model with possibly missing nuisance variables}\label{ex:M1M2}

The graphical model of \Cref{fig:graph-MNIST-vgg:fair} is employed as the decoder in \citet{louizos2016variational, lopez2018information} for learning invariant representations given nuisance variables. It can be posed as a chain model with $n=2$. The response variable $Y$ may represent the identity of a person, and the nuisance parameter $S$ may represent the light condition of a picture $X$. In addition, it is required that $Z_1$ and $S$ are independent in order to impose invariance of representation to the nuisance variable. That is, we want two different portraits of a person to have similar values of $Z_1$, and those of two different people to have quite distinct values of $Z_1$, even if the encoder does not know whose portraits they are, and we also want $Z_1$ to represent something immune to the light condition $S$.

Note that the independence of $Y$ and $S$ enables us to carry out a \emph{joint} modeling. As in \Cref{ex:M2} considering the additional independence constraint $Z_1 = g_2(\hat{Y}_h, f(X, S, \hat{Y}_h)) \independent S$, the semi-supervised loss is derived as 
\begin{equation}\label{eqn:missing-fair}
    \begin{split}
        & \Expect_{P_{XS\hat{Y}_h}} d^p(X, g \circ (\mathcal{A}_1f)(X, S, \hat{Y}_h))
        \\
        & \quad + \lambda_1 \mathcal{D}(f_{\sharp}P_{XS\hat{Y}_h} \Vert P_Z) + \lambda_2 \mathcal{D}(P_{\hat{Y}_h} \Vert P_Y)
        \\
        & \quad + \mu_1 \mathcal{H}(S, \hat{Y}_h, f(X, S, \hat{Y}_h)) 
        \\
        & \quad + \mu_2 \mathcal{H}(S, g_2(\hat{Y}_h, f(X, S, \hat{Y}_h)))
    \end{split}
\end{equation}
for $\lambda_1, \lambda_2, \mu_1, \mu_2 > 0$, where the fourth term is aiming for the independence of the three terms, so one can utilize the dHSIC \cite{lopez2018information}.

\Cref{alg:strwae} describes the training procedure of StrWAEs. The hat notation denotes the empirical distribution or sample estimate.

\begin{minipage}{0.5\textwidth}
\renewcommand*\footnoterule{}
\begin{savenotes}
\begin{algorithm}[H]
    \caption{Traning StrWAEs in \crefrange{ex:M2}{ex:M1M2}}\label{alg:strwae}
    \begin{algorithmic}
        \REQUIRE $f$: encoder, $g$: decoder, $h$: $Y$-embedder, $Y$: partially observed labels, $S$: observed labels (can be $\emptyset$), $\lambda_1, \lambda_2, \mu_1, \mu_2$: hyperparameters
        \STATE Initialize $f, g, h$; $L_l \gets 0, L_u \gets 0$
        \REPEAT
            \STATE Sample $(x_l, s_l, y) \sim P_{XSY}, (x_{u}, s_{u}) \sim P_{XS}$
            \STATE Sample $z \sim P_Z$
            \STATE Compute $\begin{cases}
                G_{l} = g \circ (\mathcal{A}_1f)(x_l, s_l, y),
                \\
                G_{u} = g \circ (\mathcal{A}_1f) \circ (\mathcal{A}_0h)(x_{u}, s_{u})
            \end{cases}$
            \STATE{
                $\begin{aligned}
                    L_{l} \gets & ~ d^p(X_l, G_l) + \lambda_1 \hat{\mathcal{D}}(f_{\sharp}\hat{P}_{XSY} \Vert \hat{P}_Z) \\
                    & + \lambda_2 \hat{\mathcal{D}}(h_{\sharp}\hat{P}_X^l \Vert \hat{P}_Y)
                    + \mu_1 \hat{\mathcal{H}}(s_l,\! y,\! f(x_l,s_l,y))
                    \\
                    & + \mu_2 \hat{\mathcal{H}}(s_l, g_2(y,\! f(x_l,s_l,y)))
                \end{aligned}$
            }
            \STATE{
                $\begin{aligned}
                    L_{u} \gets & ~ d^p(X_{u}, G_{u}) + \lambda_1\hat{\mathcal{D}}((f \!\circ\! (\mathcal{A}_0h))_{\sharp}\hat{P}_{XS} \Vert \hat{P}_Z)
                    \\
                    & + \lambda_2 \hat{\mathcal{D}}(h_{\sharp}\hat{P}_{X}^{u} \Vert \hat{P}_{Y}) 
                    \\
                    & + \mu_1 \hat{\mathcal{H}}(s_{u}, h(x_{u}), f(x_{u}, s_{u}, h(x_{u})))
                    \\
                    & + \mu_2 \hat{\mathcal{H}}(s_u, g_2(h(x_{u}),\! f(x_u,s_u,h(x_u))))
                \end{aligned}$
            }
            \STATE Take a gradient descent step \footnote{ Each term can be optimized separately; see footnote in \S\ref{ex:M2}.} on $L_{l} + L_{u}$
        \UNTIL{$f, g, h$ converge}
    \end{algorithmic}
\end{algorithm}
\end{savenotes}
\end{minipage}

\section{Experiments}\label{sec:experiments}


We experimented StrWAEs with various real-world datasets.\footnote{Code available at \url{https://github.com/comp-stat/StrWAE}}
The generative model in \Cref{ex:M2} is applied for semi-supervised learning and conditional generation on the MNIST and SVHN \cite{netzer2011reading} datasets. The models in \Cref{ex:M1M2,ex:attributes} are used for learning conditional generation on the VGGFace2 datasets \citep{cao2018vggface2} and invariant representation on the Extended Yale B dataset \cite{georghiades2001few, lee2005acquiring}.
We compared StrWAEs with semi-supervised VAE models that are capable of conditional generation.
The metric $d$ was chosen to be the Euclidean distance and $p=2$ was used for the power, so that the reconstruction error equals the mean squared error. For the independence criterion $\mathcal{H}$, dHSIC was employed as in \citet{lopez2018information}. For the distributional divergence $\mathcal{D}$, we used the Jensen-Shannon divergence (implemented with GAN) to match the encoded and prior distributions.
In light of \Cref{rmk:injective}, we used Leaky ReLU activations for the decoder to assure injectivity.

\begin{table*}[ht]
\centering
\caption{Semi-supervised classification and generation performance. The classification accuracy for the M1+M2 model is excerpted from \citet{kingma_semi-supervised_2014}, as the reported level of accuracy was not reproducible. ${}^\dagger$ In the SVHN dataset, clusters were generated based on background rather than the labels, resulting in low accuracies.}
{\small
\begin{tabular}{ccccccc}
\toprule
\multirow{3}{*}{Model} & \multicolumn{3}{c}{MNIST(100)} & \multicolumn{3}{c}{SVHN(1000)} \\ \cline{2-7} 
& \multirow{2}{*}{Classification} & \multicolumn{2}{c}{Conditional Generation} & \multirow{2}{*}{Classification} & \multicolumn{2}{c}{Conditional Generation} \\ \cline{3-4} \cline{6-7} 
 & & $\raisebox{-0.9ex}{$Y$}$ & $\raisebox{-0.9ex}{$\hat{Y}$}$ & & $\raisebox{-0.9ex}{$Y$}$ & $\raisebox{-0.9ex}{$\hat{Y}$}$ \\ 
\midrule
M1+M2 & 96.67 & - & - & 63.98 & - & - \\
GMVAE${}^\dagger$ 
& 86.40(±1.80) & \underbar{87.44 (±1.45)} & \underbar{83.00 (±2.90)} & 17.45 (±2.20) & 13.57 (±1.19) & 17.54 (±0.49) \\
AAE & \underbar{98.10 (±0.35)} & 36.69 (±1.74) & 35.75 (±2.10) & 82.97 (±1.25) & \underbar{82.99 (±3.17)} & \underbar{69.65 (±3.54)} \\
CCVAE & 93.18 (±0.45) & 16.03 (±0.57) & 67.42 (±5.71) & \textbf{90.02 (±0.07)} & 14.92 (±0.89) & 17.55 (±1.89)\\
Smooth-ELBO & 95.97 (±1.95) & 27.27 (±1.42)& 11.75 (±1.34) & 84.51 (±0.11) & 81.85 (±0.09) & 52.99 (±1.98) \\
StrWAE & \textbf{98.69 (±0.04)} & \textbf{96.06 (±0.57)} & \textbf{94.74 (±0.55)} & \underbar{85.59 (±0.22)} & \textbf{98.80 (±0.44)} & \textbf{82.69 (±0.32)} \\ 
\bottomrule
\end{tabular}
}
\label{tab:semi}
\end{table*}

\begin{figure*}
    \centering
    \setlength{\tabcolsep}{1pt}
    {\small
    \begin{tabular}{cM{27mm}M{27mm}M{3mm}M{23mm}M{23mm}M{8mm}M{23mm}}
        \toprule
        Dataset & \multicolumn{2}{c}{SVHN} & & \multicolumn{2}{c}{EYaleB} & & VGGFace2 \\ \cline{1-8} 
        Model & StrWAE & Smooth-ELBO & & StrWAE & HCV & & StrWAE \\
        \midrule
        GT & \includegraphics[height = 0.6cm]{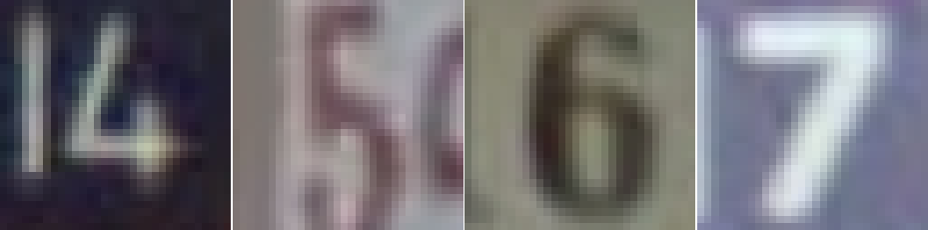} & \includegraphics[height = 0.6cm]{figs/sample/svhn_gt.png} & 
        & \includegraphics[height = 0.6cm]{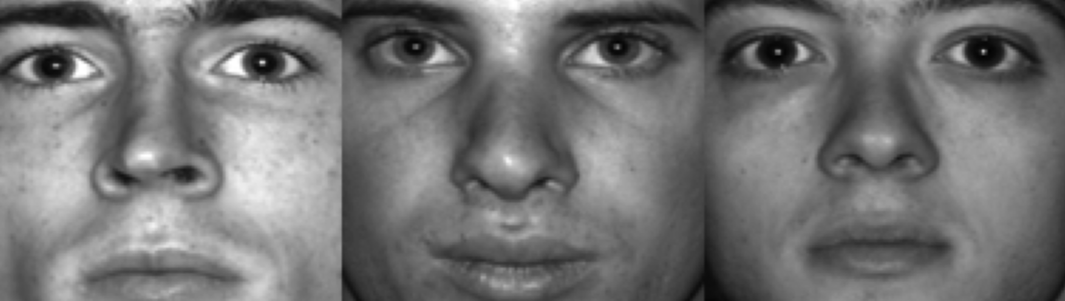} & \includegraphics[height = 0.6cm]{figs/sample/yaleb_gt.png} & & \includegraphics[height = 0.6cm]{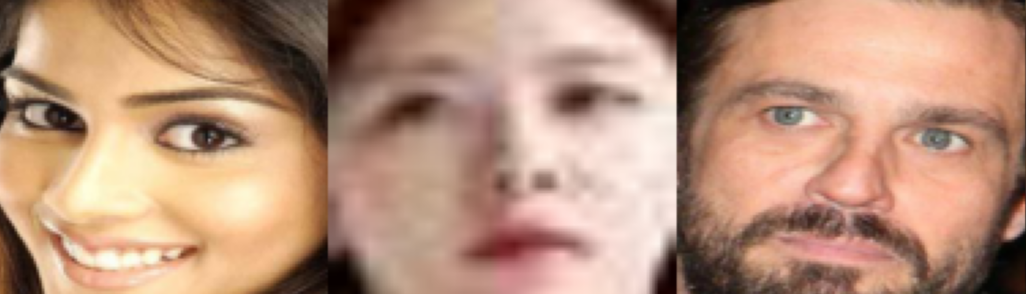} \\
        Reconstruction & \includegraphics[height = 0.6cm]{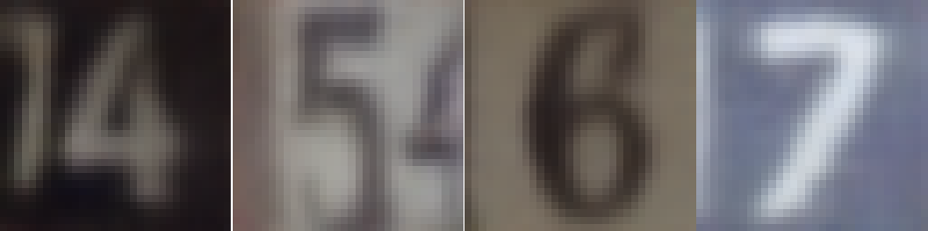} & \includegraphics[height = 0.6cm]{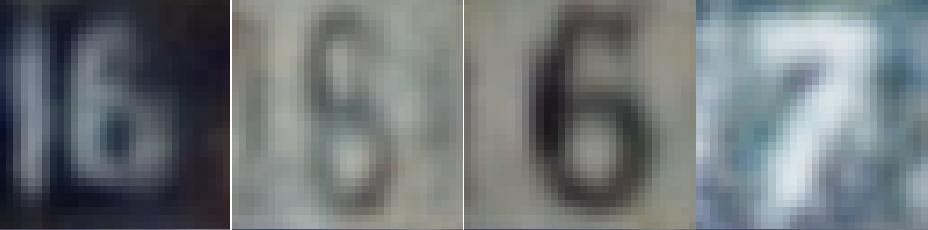} & & \includegraphics[height = 0.6cm]{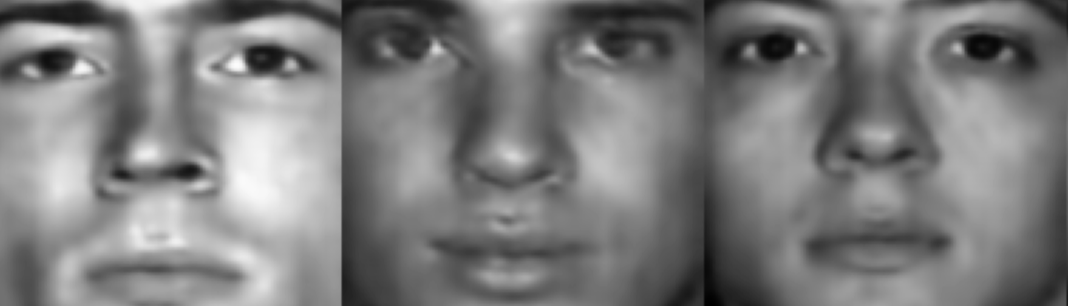} & \includegraphics[height = 0.64cm]{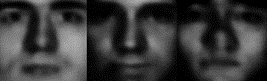} & & \includegraphics[height = 0.6cm]{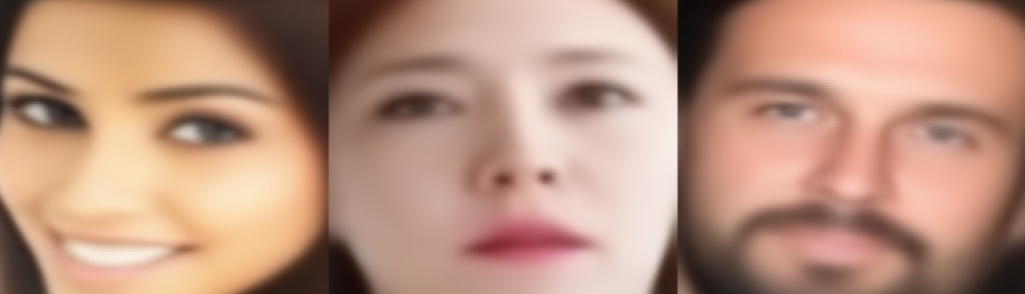} \\
        Generation & \includegraphics[height = 2.3cm]{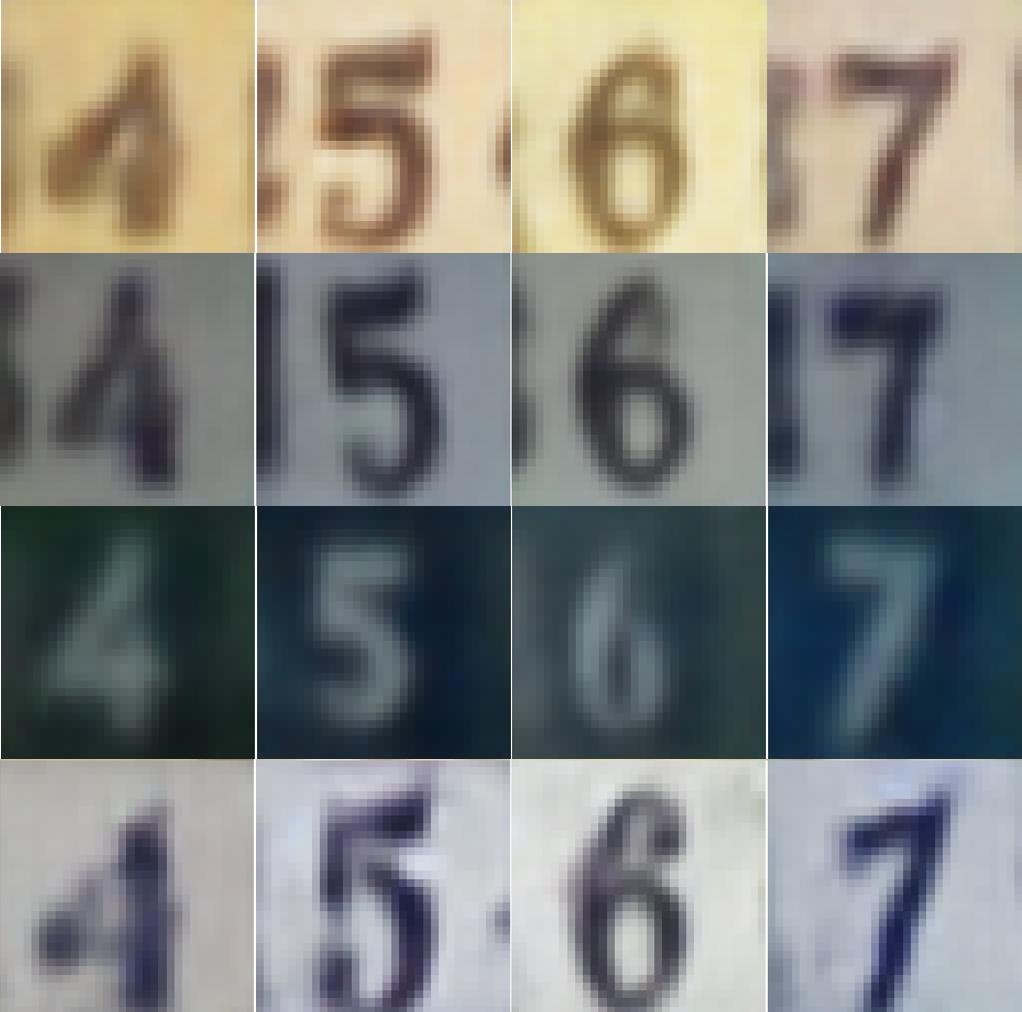} & \includegraphics[height = 2.3cm]{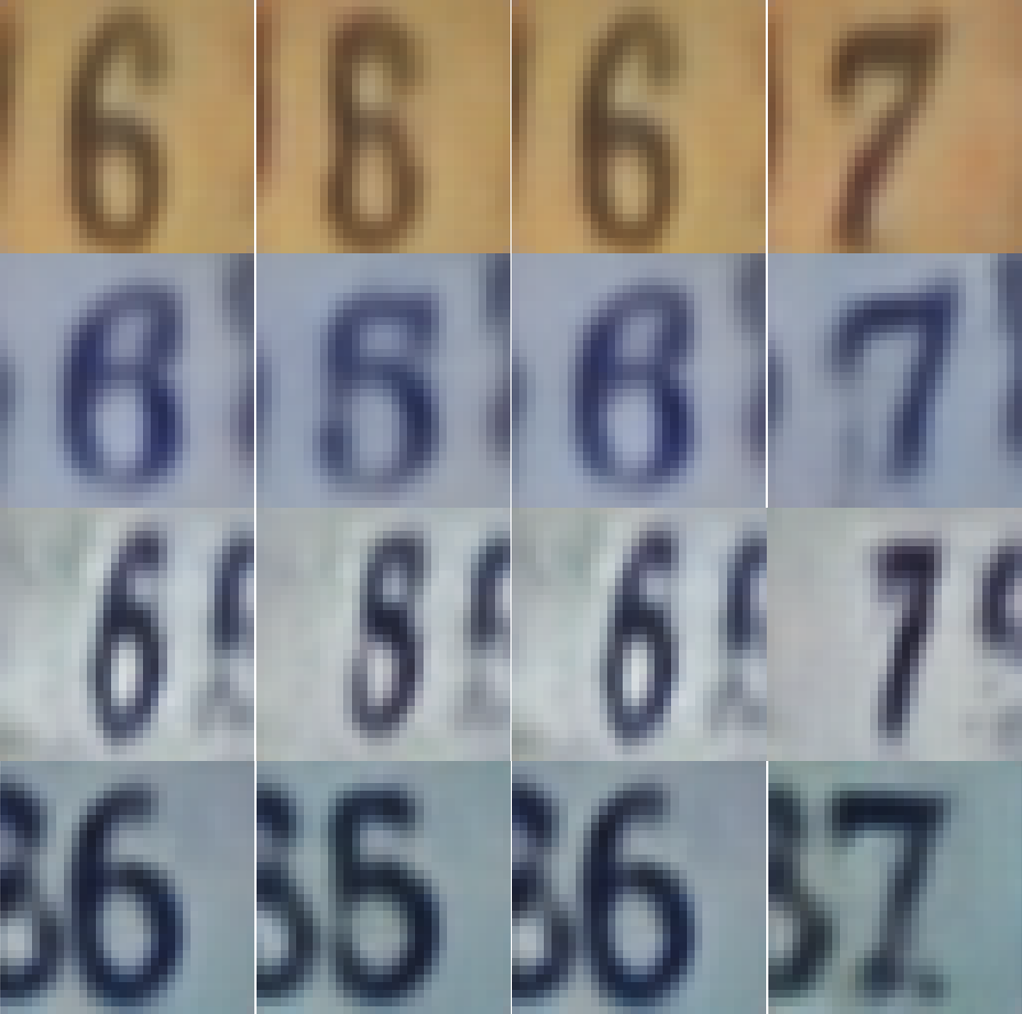} & & \includegraphics[height = 2.1cm]{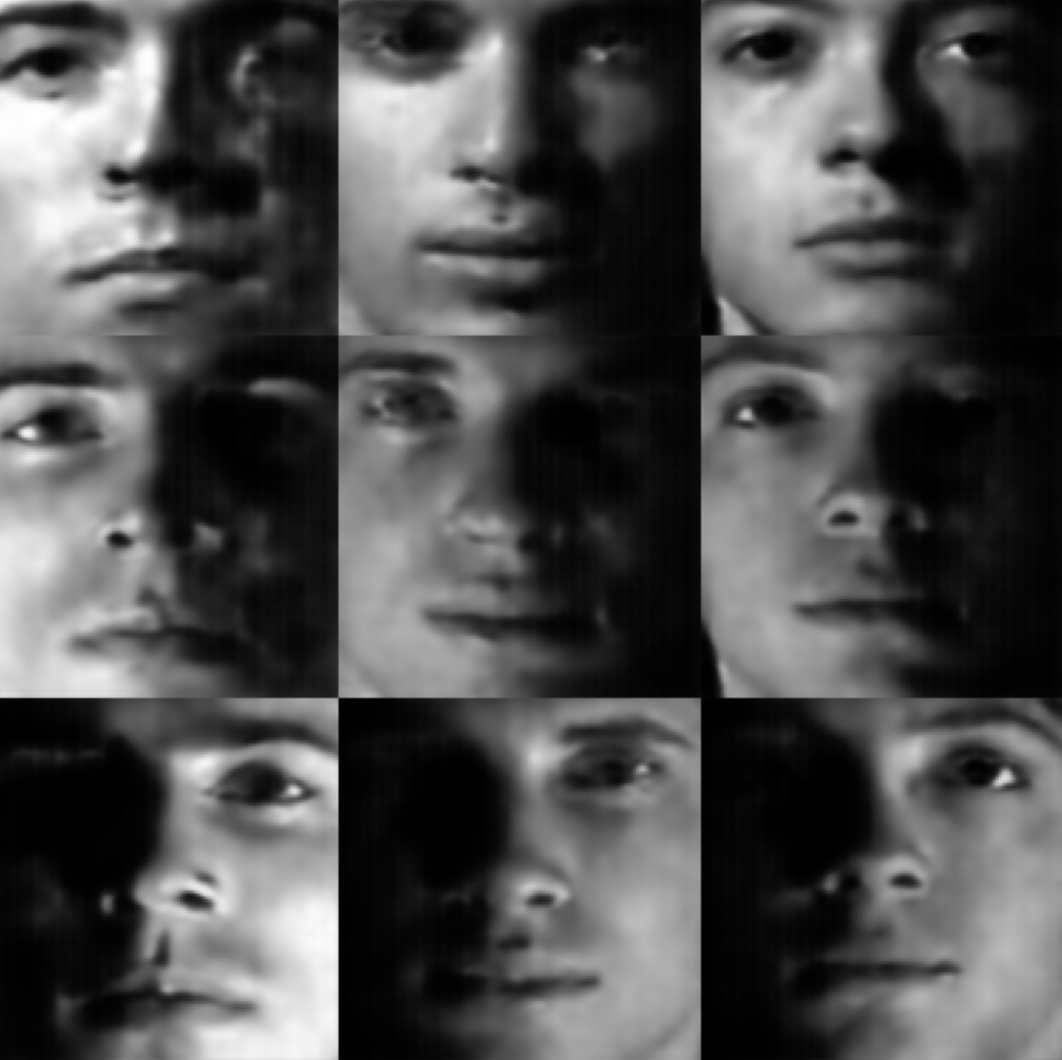} & \includegraphics[height = 2.1cm]{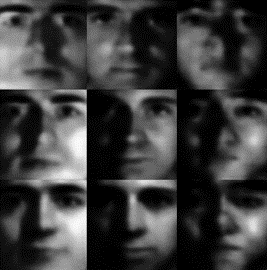} & & \includegraphics[height = 2.1cm]{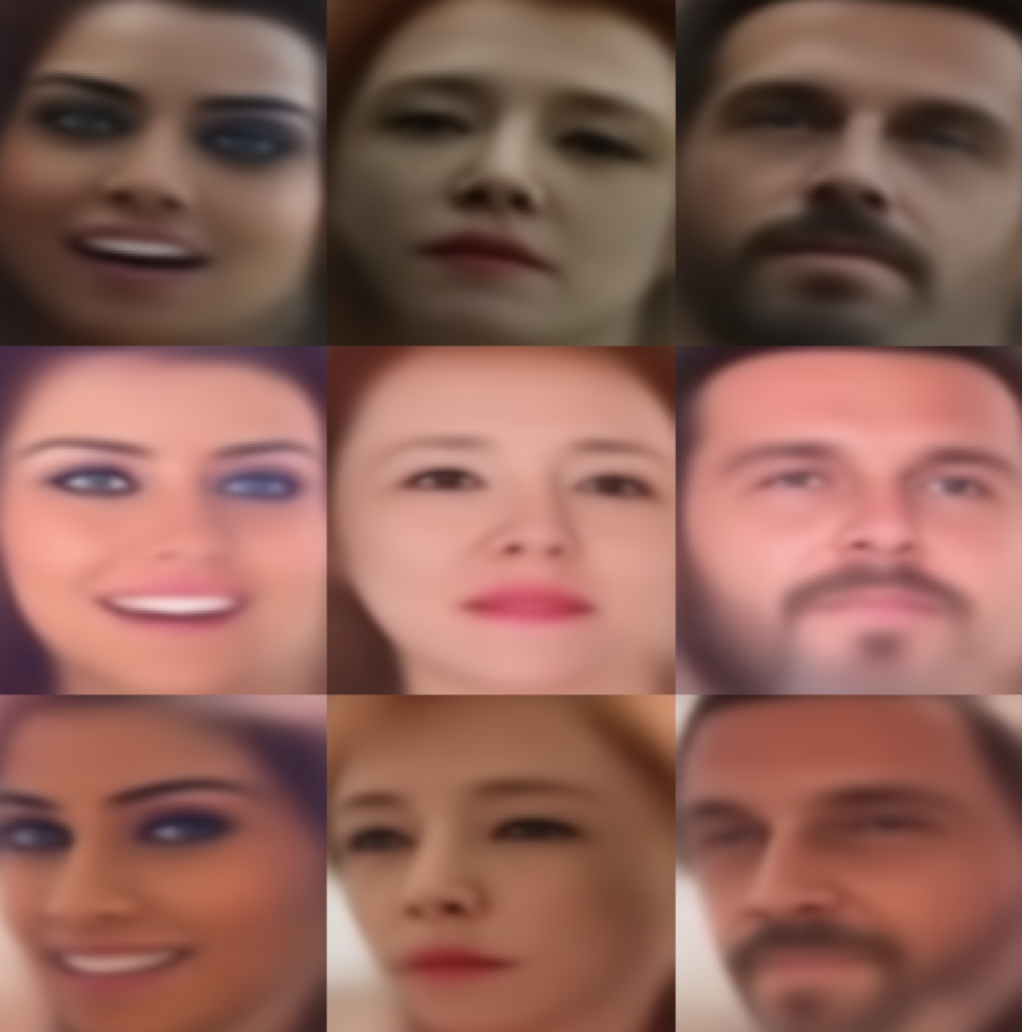} \\
        \bottomrule
    \end{tabular}
    }
    \caption{
        Class-preserving generation examples 
    }
    \vskip -0.1in
    \label{fig:condgen}
\end{figure*}

\subsection{Semi-supervised Learning}\label{sec:experiments:semi}

We performed semi-supervised classification tasks on the MNIST dataset with 100 labeled observations and the SVHN dataset with 1000 labeled observations. All digits were sampled evenly. 
The class label $Y$ was embedded in the 10-dimensional probability simplex. 
The latent distribution $P_Z$ was chosen as a standard normal.
The divergence $\mathcal{D}(P_{\hat{Y}_h} \Vert P_Y)$ in \plaineqref{eqn:conditionalWAE_semisupervised} was chosen as the sum of the cross entropy (if $Y$ is observed, 0 otherwise) and the MMD between two random variables.
To train this term using mini-batch gradient descent, labeled observations in a batch were sampled with maintaining the proportion in the overall observed labels.
Note that this model was trained end-to-end.
The classification accuracy of the trained StrWAE was compared with the Gaussian mixture VAE \citep[GMVAE,][]{dilokthanakul2016deep}, semi-supervised VAE \citep[M1+M2,][]{kingma_semi-supervised_2014}, AAE \citep{makhzani2015adversarial}, CCVAE \citep{joy2021capturing}, and the M2 model with the Smooth-ELBO objective \cite{feng2021shot}. 
In addition, conditional generation was conducted by sampling a latent variable $Z$ from $P_Z$ and setting $Y$ as the one-hot encoding of the digit from the test dataset. Then the image was generated by computing the decoder output $g(Y, Z)$.
To assess the quality of this conditional generation procedure, the classification accuracy of the generated images on a separate, pretrained digit classifier were computed. The pretrained classifiers had 99.32\% (MNIST) and 96.46\% (SVHN) of accuracy.
To further assess the ability of class-preserving generation, we also examined the accuracy of generated images with the embedding $\hat{Y} = h(X)$ as input to the decoder instead of $Y$.

The result is summarized in \Cref{tab:semi}. 
The StrWAE achieved the highest classification accuracy on the MNIST dataset, and the second-highest accuracy on the SVHN dataset.
Furthermore, StrWAE showed a substantially better performance in conditional generation, surpassing other models by a large margin and generation performance did not differ significantly whether an actual label or a predicted label were given as input.
Compared to AAE, all the terms in \plaineqref{eqn:conditionalWAE_semisupervised} use the full data, and additionally, an independence penalty appears naturally. These differences are attributed to the relatively good conditional generation and class-preserving generation performance of StrWAE. 
We hypothesize that 
CCVAE has the highest classification accuracy on the SVHN dataset 
because CCVAE is intended for multi-label settings rather than assigning a single label to an input, and the images in the SVHN dataset contain extra digits in the background in addition to the labels. 
The generation quality of Smooth-ELBO was poor while its classification accuracy was high. It is likely due to that the gap between the likelihood and the smooth-ELBO still exists even after the smooth-ELBO incorporates the ELBO and the classification loss. StrWAE does not suffer this kind of difficulties as it directly targets the Wasserstein distance between the source and target distributions.
In the MNIST dataset, latent vectors of GMVAE clustered on different digits. Consequently GMVAE outperformed the other semi-supervised VAE models in conditional generation. However, this was not the case for predicting digits. This suggests that in the VAE framework, clustering latent vectors is desirable for conditional generation and semi-supervised learning is better for predicting missing labels. On the contrary, the WAE framework performed well on both tasks.



\begin{figure}
    \centering
    \vskip 0.1in
    %
    %
    \begin{subfigure}{0.21\textwidth}
        \centering
        \includegraphics[width=\textwidth]{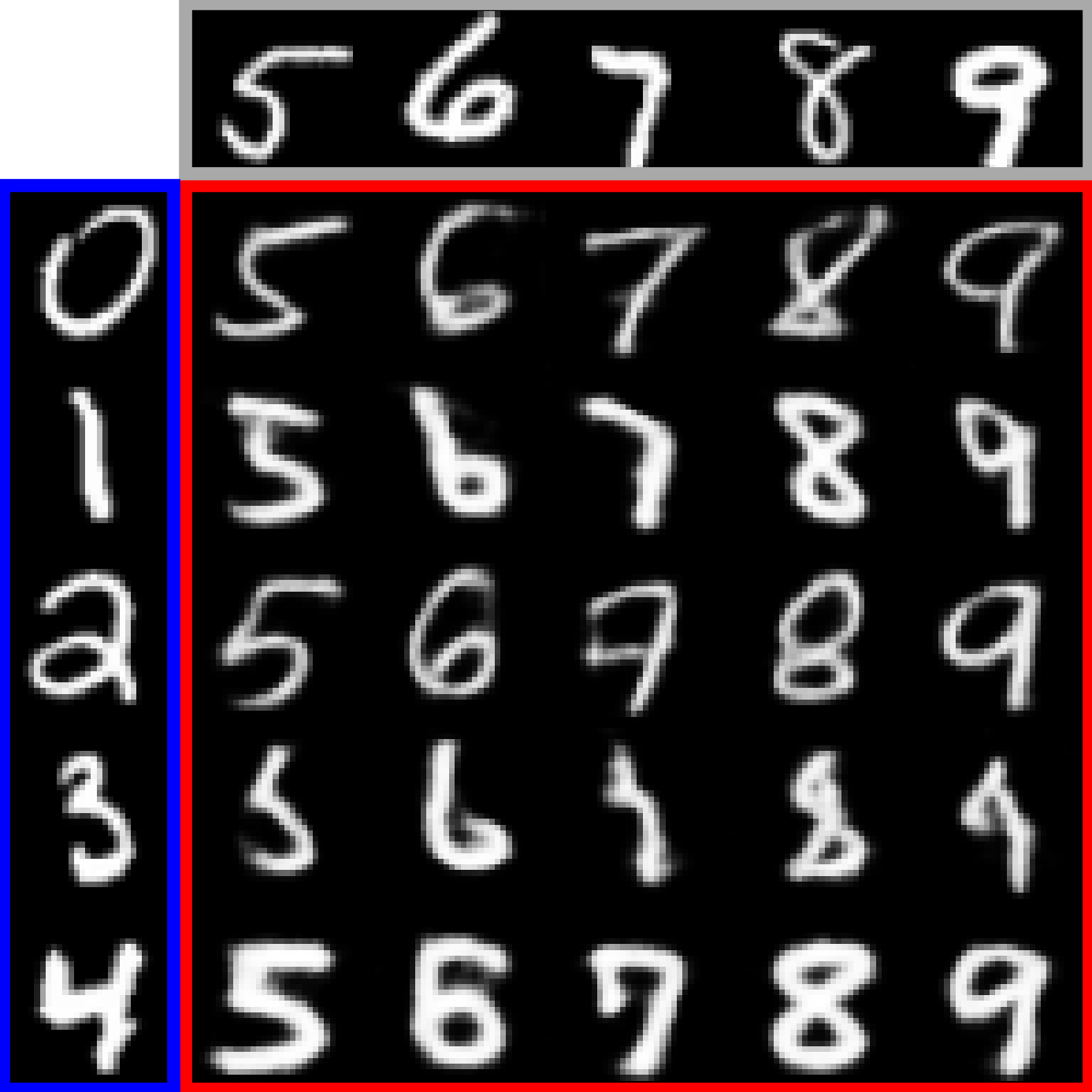}
    \end{subfigure}
	\hspace{0.15cm}
    \begin{subfigure}{0.21\textwidth}
        \centering
        \includegraphics[width=\textwidth]{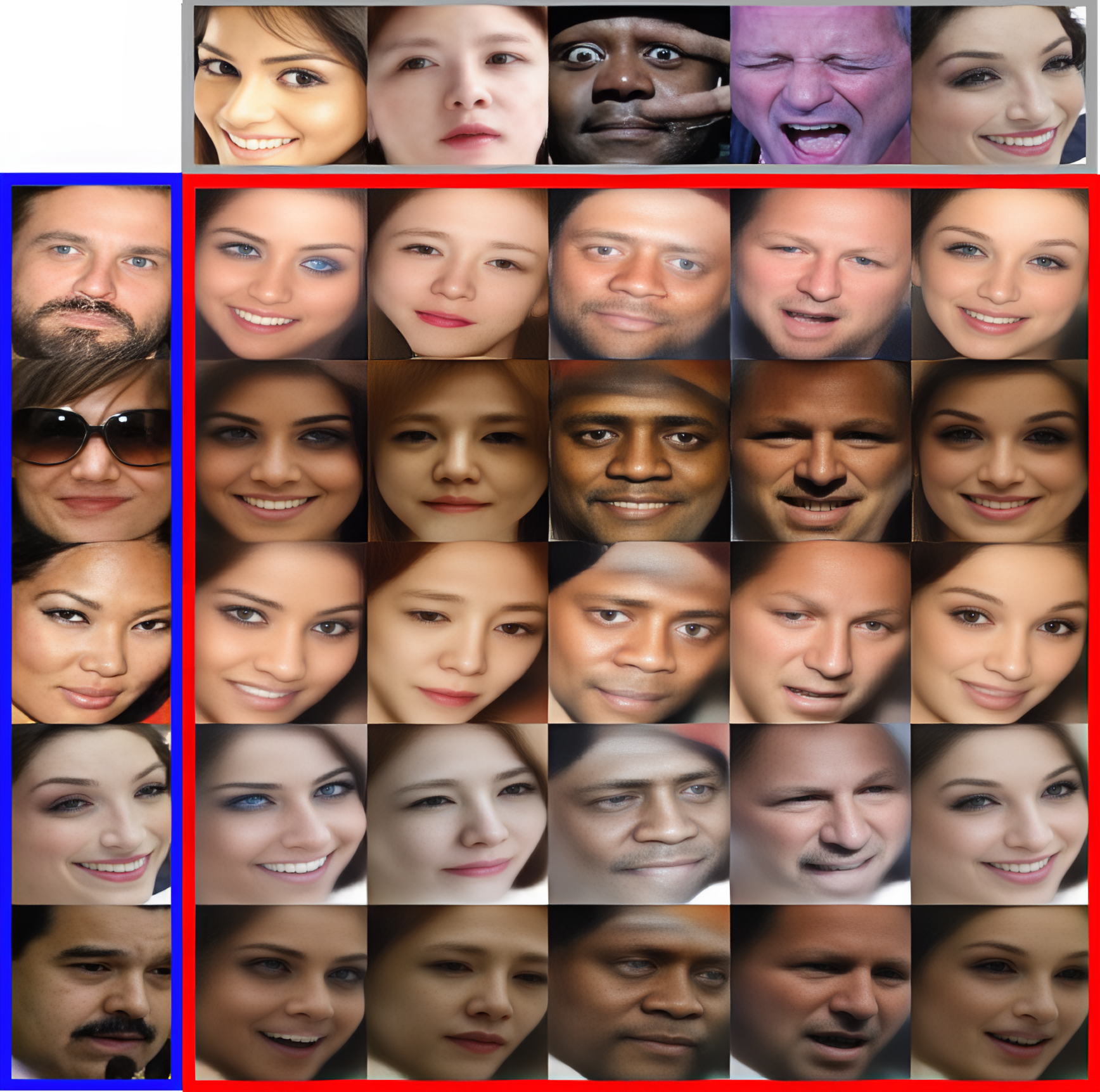}
    \end{subfigure}
    \caption{Style transfer examples of StrWAEs. Left most column: source style. Top most row: target class.}
    \vspace{-5mm}
    \label{fig:style-transfer}
\end{figure}

\Cref{fig:condgen} provides a qualitative comparison of 
class-preserving generation performance 
on the SVHN dataset.
The second row was generated by putting the encoder output as input to the decoder.
The last four rows 
contains the 
class-preserving generation results.
Images generated by the StrWAE all retained the digit class of the input, a phenomenon not observed in Smooth-ELBO.
\Cref{fig:style-transfer} shows the style transfer results, where  the class label was predicted by $h(X)$ from the source image $X$ and from the target image $X^{\prime}$ its ``style of handwriting'' (representation invariant to digit variation) $f(X^{\prime}, h(X^{\prime}))$ was estimated. The output was generated by computing $g(h(X), f(X^{\prime}, h(X^{\prime})))$. Images generated from the StrWAE successfully inherited information from different target and source images. For more results, see \Cref{sec:extra-figures}.




\subsection{Conditional Generation Using Embedded Variables}\label{sec:experiments:vgg}

\textbf{Image data}. 
We 
further investigated the conditional generation capability of StrWAEs using the VGGFace2 dataset \citep{cao2018vggface2}. 
This dataset comprises 3.14 million training images, featuring faces from a total of 8,631 subjects, and 169,000 test images from 500 subjects. Binary attributes such as gender, presence of sunglasses, and mouth state (open or closed) are partially observed and documented for a subset of 30,000 images.
Here, we let $Y$ be the identity of the person in the image and $S$ be the vector of attributes.
The generative model for this dataset is 
the same as \Cref{ex:attributes}.
In order to embed $Y$ and $S$ to the Euclidean space $\mathbb{R}^{B}$ where $B$ does not necessarily depend on the number of categories, we employed the entity embedding network \citep{guo_entity_2016} for the observed labels. The trained embedding network naturally becomes pretrained encoders $h_1$ and $h_2$ in \plaineqref{eqn:M2ext_semisupervised},
which are held fixed when training the rest of the network.
A by-product of this embedding is that it is even possible to impute a person's identity not present in training data. 

\begin{figure}
    \vskip 0.1in
    \centering
    \includegraphics[width=0.44\textwidth]{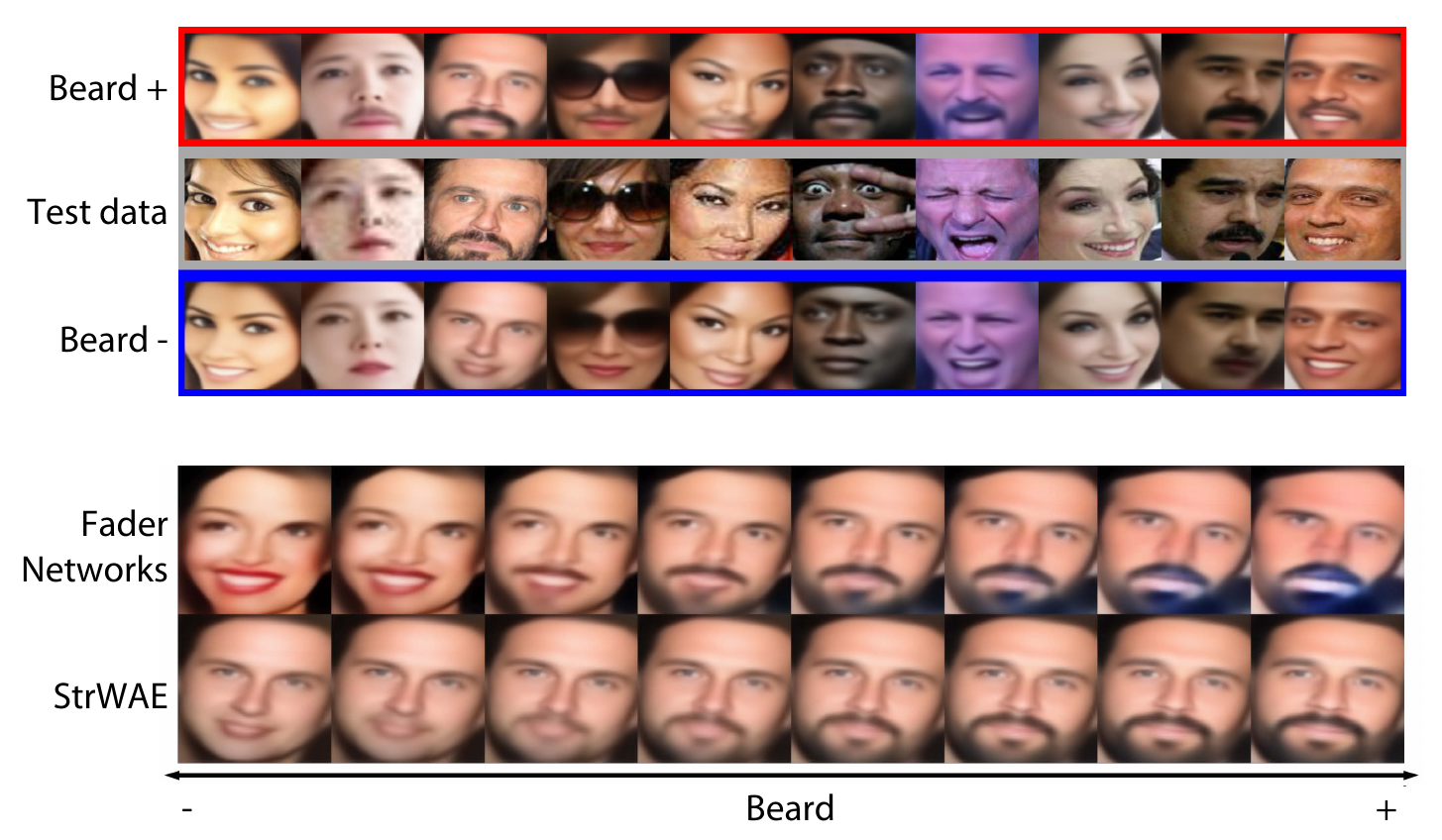}
    \vspace{-3mm}
    \caption{Attribute manipulation and interpolation examples on the VGGFace2 dataset.}
    \vspace{-5mm}
    \label{fig:attribute}
\end{figure}

The class-preserving generation and style transfer tasks were conducted in the same manner as MNIST. In \Cref{fig:condgen}, although images of persons who were \emph{not} in the training data were used, the StrWAE was able to successfully generate images retaining the identity 
with varying identity-invariant features, e.g., camera angle, lighting condition. 
In the style transfer task (\Cref{fig:style-transfer}), the generated images possess the styles from the source data and tend to preserve the specified attribute of the target data. For example, the generated images tend to have open mouth if the target image has mouth wide open.
In addition, we also tried generating samples with manipulated attributes. Since the ``attribute encoder'' $h_2$ 
embeds $S$ in the Euclidean space, we could extrapolate input $S$ to decoder $g$ beyond 0 and 1. 
For this attribute manipulation task, we compared results with Fader Networks \citep{lample_fader_2018} trained with a similar architecture. 
In the attribute manipulation task, we could successfully generate images with the desired attributes changed. 
In \Cref{fig:attribute}, letting the ``Beard'' attribute positive produced images having shaggy beard; making it negative produced images without beard.
For the Fader Networks, 
we extrapolated the attribute scores 
to a large magnitude as far as $\pm 400$, but it only distorted the original image. 
When we manipulated the ``beard'' attribute, we observed that both the mouth state (open or closed) and gender attributes were affected alongside the beard attribute in Fader Networks. This suggests that the latter model was not successful in obtaining representations invariant to nuisance attributes. On the other hand, StrWAE was relatively immune to the nuisance information.

\begin{table*}[ht]
    \centering
    \caption{Invariant representation of Extended Yale B. RF=random forest, Logistic=logistic regression, Linear=linear regression. Classification accuracy for discrete and mean squared error for continuous variables.}
    \scriptsize
    \begin{tabular}{>{\centering}p{0.06\textwidth}>{\centering}p{0.07\textwidth}>{\centering}p{0.07\textwidth}>{\centering}p{0.08\textwidth}>{\centering}p{0.07\textwidth}>{\centering\arraybackslash}p{0.08\textwidth}>{\centering}p{0.08\textwidth}>{\centering\arraybackslash}p{0.12\textwidth}}
        \toprule
        \multirow[m]{2}{*}{\makecell[c]{Model}} & 
        \multirow[m]{2}{*}{\makecell[c]{ID accu-\\racy}} & 
        \multicolumn{2}{c}{\makecell[c]{Lighting group (Acc.)}}  & 
        \multicolumn{2}{c}{\makecell[c]{Lighting direction (MSE)}} & 
        \multicolumn{2}{c}{\makecell[c]{Generation}} \\
        \cmidrule(lr){3-4} \cmidrule(lr){5-6} \cmidrule(lr){7-8}
         & & \makecell[c]{RF} & \makecell[c]{Logistic} & \makecell[c]{RF} & \makecell[c]{Linear} & \makecell[c]{FID} & \makecell[c]{Sharpness} \\ \midrule
         VAE & 0.71 & 0.73 & 0.74 & 0.03 & 0.07 & 222 & 7.67e-5 \\
         HCV & 0.72 & 0.51 & 0.46 & 0.18 & 0.21 & 232 & 8.27e-5 \\
         StrWAE & \bf 0.98 & \bf 0.23 & \bf 0.24 & \bf 0.25 & \bf 0.24 & \bf 55.7 & \bf 3.94e-4 \\
         \bottomrule
    \end{tabular}
    \vspace{-3mm}
    \label{tab:eYaleb}
\end{table*}

\subsection{Invariant representations}\label{sec:experiments:invariant}
The same structure as \Cref{ex:M1M2} was used to test the ability of StrWAEs to learn invariant representations of controlled photographs, where the control variable is the light direction.
The cropped Extended Yale B dataset \cite{georghiades2001few, lee2005acquiring} comprises of facial 
images of 38 human subjects in various lighting conditions. For each subject, the pictures of the person are split into training and test data with a fixed ratio, resulting in 1,664 and 750 images for the training and test 
respectively. We set the identity of the image as $Y$ and the lighting condition (elevation and azimuth of the light direction normalized into $[-1, 1]\times[-1,1]$) as $S$. 
In the training stage, we first pretrained the $h$ in \plaineqref{eqn:missing-fair} to estimate $Y$ and fixed $h$ for the rest of the training procedure.
In consequence, we were able to encode and decode the test data without the information about $Y$ by replacing it with $h(X)$. 

\begin{figure}[]
    \centering
    \includegraphics[width=0.44\textwidth]{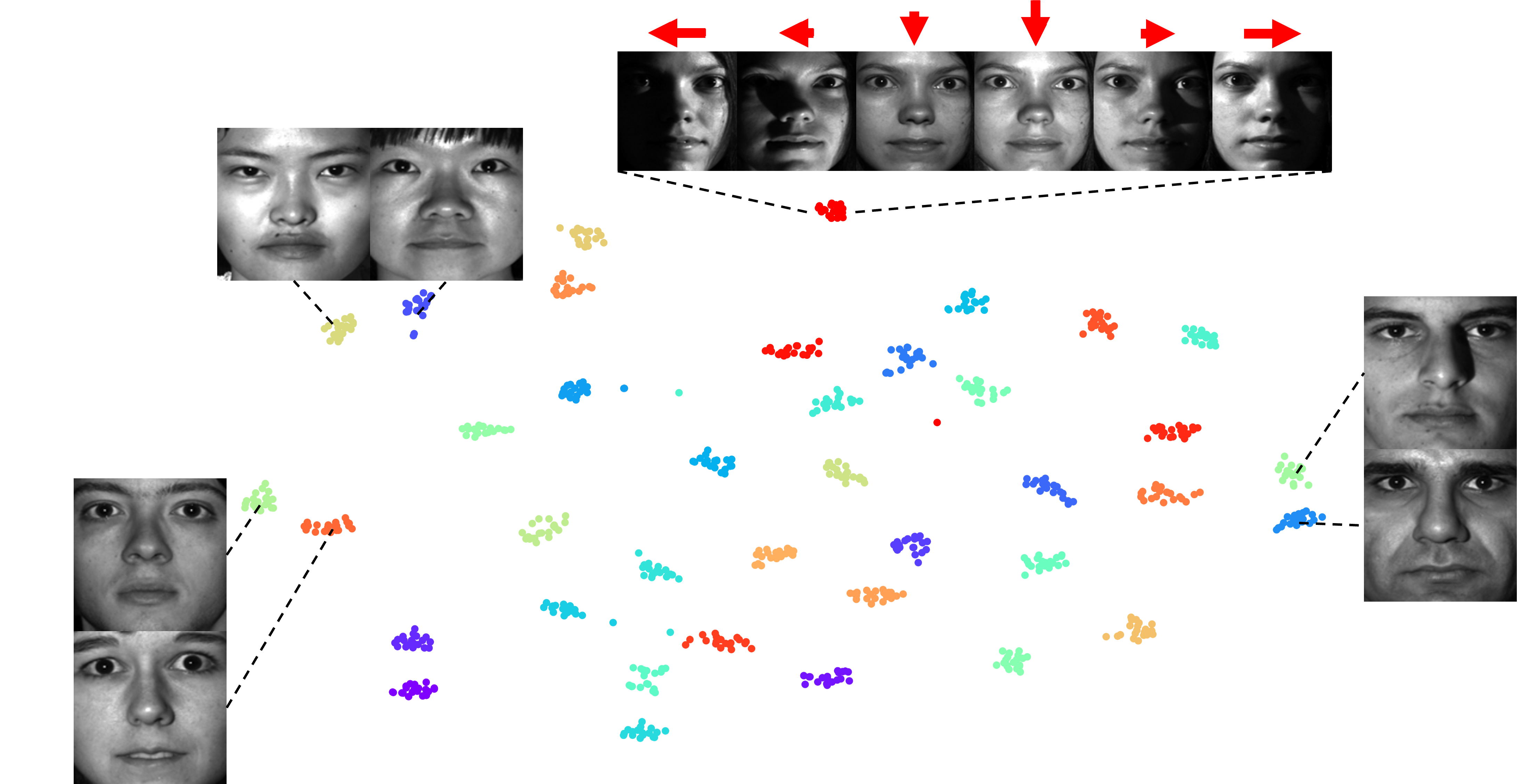}
    \caption{t-SNE map of $Z_1$ colored by identities in Extended Yale B. Each person formed a cluster within which various lighting conditions were collected. Similarly-looking faces appear to locate closely.}
    \vspace{-4mm}
    \label{fig:eYaleb-tsne}
\end{figure}

\Cref{tab:eYaleb} and \Cref{fig:eYaleb-tsne} collect the results for predicting identity and lighting direction (grouped in five and continuous), and image generation, following \citet{lopez2018information}.
Recall that the goal is to learn latent representations $Z_1 = g_2(h(X), f(X, S, h(X)))$ that are invariant to the light direction while retaining the identity information.
The $Z_1$ encoded by StrWAE shows better performance in predicting $Y$ and worse in predicting $S$ on the test dataset than others, suggesting better invariant representation; training without the HSIC penalty led to performance degradation. 
The t-SNE visualization 
of $Z_1$ (\Cref{fig:eYaleb-tsne}) accords with 
this result, showing noticeable separation with respect to person ($Y$), but not with respect to lighting ($S$).
Sample images were generated by using the representation of the test images but setting $S = (\pm 0.3, \pm 0.3)$; see \Cref{fig:condgen}.
StrWAE produced reconstructions closer to the input than HCV 
and perturbing $S$ only kept the identity of the input in the generated images.
The sharpness \citep{tolstikhin2018wasserstein} and the Fr{\'e}chet inception distance (FID) scores \citep{heusel2017gans} 
show that
StrWAE produced sharper images than HCV, 
confirming the visual inspection.
Since the sample generation was conducted by varying the variable $S$,
the generated samples should be different from the test data with scarce images and thus the FID scores should be taken with caution, though.
%
Overall, that StrWAE uses deterministic encoder and decoder unlike the VAE-based model likely contributed to achieving the desired representation and good conditional generation performance at the same time. %

\textbf{Speech Data}.
To investigate the versatility of StrWAEs extends beyond facial images, we conducted semi-supervised classification and conditional generation experiments on the Mini Speech Recognition dataset\footnote{\url{https://www.tensorflow.org/tutorials/audio/simple_audio}} comprising eight short words, which were used as labels. Each word consists of 1,000 pronunciations, 
and we employed 9:1 train-test split on the dataset. Notably, we trained our model with only 20\% of the data containing labels. All audio samples were transformed into mel-spectrograms.
The inclusion of speech recognition tasks within VAE frameworks is limited by the inherent complexity of audio data. Our    experimental results with AAE highlight this challenge. 
While the latent variables in AAE fail to capture crucial audio information, 
StrWAE demonstrates its capability to effectively encode intricate audio data and facilitate conditional generation.

\begin{table}[ht]
\centering
\caption{Speech recognition results.}
\small
\begin{tabular}{cccc}
\toprule
\multirow{2}{*}{Model} 
& \multirow{2}{*}{Classification} & \multicolumn{2}{c}{Conditional Generation} \\ \cline{3-4}
 & & $\raisebox{-0.9ex}{$Y$}$ & $\raisebox{-0.9ex}{$\hat{Y}$}$ \\ 
\midrule
StrWAE & \textbf{60.88} & \textbf{57.63} & \textbf{37.50} \\
AAE & 24.03 & 13.9 & 13.9 \\
\bottomrule
\end{tabular}
\label{tab:speech_recog}
\end{table}

\textbf{Tabular data}. 
We also explored StrWAEs' possibility in fair representation learning using tabular data. Due to the lack of space, the details are provided in \Cref{sec:exp_diverse}.

We conclude this section by emphasizing that these various flavors of invariant representation learning are possible within the single framework of WAEs.

\section{Discussion}\label{sec:conclusion}

We have shown that the WAE framework is rich enough to handle various conditional independence structures, leading to solid formulations of invariant learning problems, in the setting that the decoder is structured and nuisance information is (partially) available. 
Coining penalties to promote the assumed factorization of the variational posterior (encoder), often mimicking the factorization, or conditional independence structure, of the decoder, is a commonly found approach in the vast literature on VAEs, whether nuisance information is present \citep{kingma_semi-supervised_2014,louizos2016variational,lopez2018information,Liu2022FairDisCo} or not \citep{higgins_beta-vae_2017,kim2018disentangling,chen2018}. The sheer number of proposed penalties indicates the difficulty and lack of principles in determining the encoder structure matching that of the decoder.
%
%
The WAE framework discussed in this paper can overcome these pitfalls. 

To this end, we provide in \Cref{sec:ablation} some ablation studies and provide a guide on selecting the penalty parameters for StrWAEs.

Since the penalty parameters are finite in practice, the choice of the divergence $\mathcal{D}$ and independence criterion $\mathcal{H}$ may affect the performance of StrWAEs.
In \Cref{sec:various_divergences}, we compare popular basic divergences. It appears that those that require adversarial training perform better.

The WAE literature has focused on improving the divergence that matches the prior $P_Z$ and the aggregated posterior $Q_Z$ in \plaineqref{eqn:WAE}, e.g., 
sliced Wasserstein distance \citep{kolouri_sliced-wasserstein_2019}, 
Sinkhorn divergence \citep{patrini2020sinkhorn,genevay_learning_2018}, 
and relational divergences \citep{xu_learning_2020,nguyen_improving_2021}.
Note that these exotic divergences are also compatible with our framework. 
Investigating which divergences will perform effectively in the structured settings would be an interesting direction.

\section*{Acknowledgements}



This work was supported by the AI-Bio Research Grant through Seoul National University, by the Institute of Information \& Communications Technology Planning \& Evaluation (IITP) grant funded by the South Korean government (MSIT) [No. 2021-0-01343-004, Artificial Intelligence Graduate School Program (Seoul National University)], and by the National Research Foundation of Korea (NRF) grant funded by the Korea government (MSIT) (No. RS-2024-00337691).

\section*{Impact Statement}


This paper presents work whose goal is to advance the field of 
Machine Learning. There are many potential societal consequences 
of our work, none which we feel must be specifically highlighted here.



\bibliography{ref}
\bibliographystyle{icml2024}

\newpage
\appendix
\crefalias{section}{appendix}\crefalias{subsection}{appendix}
\onecolumn

\section{Proofs}\label{sec:proofs}

\subsection{Proof of \Cref{thm:deterministic}}

\begin{proof}
Under the conditions of the theorem statement, the Monge-Kantorovich equivalence holds \citep[Theorem B]{AIHPB_2007__43_1_1_0}: 
\[
    W_p^p(P_X, P_G) = \inf_{T:\mathcal{X}\to\mathcal{X}: T_{\sharp}P_X = P_G}\Expect_{P_X}d^p(X, T(X))
    .
\]
Hence it suffices to show that
\[
    \inf_{f:\mathcal{X}\to\mathcal{Z}: f_{\sharp}P_X = P_Z} \int_{\mathcal{X}} d^p(x, g(f(x)))dP_X(x)
    = \inf_{T:\mathcal{X}\to\mathcal{X}: T_{\sharp}P_X = P_G} \int_{\mathcal{X}} d^p(x, T(x))dP_X(x)
    .
\]

First observe that, for any measurable $f:\mathcal{X}\to\mathcal{Z}$ such that $f_{\sharp}P_X = P_Xf^{-1} = P_Z$, we have $g\circ f: \mathcal{X}\to\mathcal{X}$ measurable and for any Borel set $E \subset \mathcal{X}$
\begin{align*}
    (g\circ f)_{\sharp}P_X(E) = P_X(g\circ f)^{-1}(E) &= P_X(f^{-1}(g^{-1}(E))) \\
    &= g_{\sharp}[P_Xf^{-1}](E)
    = g_{\sharp} P_Z(E) = P_G(E)
\end{align*}
or $(g\circ f)_{\sharp} P_X = P_G$,
resulting in
\[
    \inf_{f:\mathcal{X}\to\mathcal{Z}: f_{\sharp}P_X = P_Z} \int_{\mathcal{X}} d^p(x, g(f(x)))dP_X(x)
    \geq 
    \inf_{T:\mathcal{X}\to\mathcal{X}: T_{\sharp}P_X = P_G} \int_{\mathcal{X}} d^p(x, T(x))dP_X(x)
    .
\]

For the opposite direction, suppose $T:\mathcal{X}\to\mathcal{X}$ that is measurable and satisfies $T_{\sharp}P_X = P_G = g_{\sharp} P_Z$ approximately attains the infimum, i.e., given $\epsilon > 0$,
$$
    \int_{\mathcal{X}}d^p(x, T(x))dP_X(x)
    <
    \inf_{T':\mathcal{X}\to\mathcal{X}:T'_{\sharp}P_X=P_G} \int_{\mathcal{X}}d^p(x, T'(x))dP_X(x)
    + \epsilon
    .
$$
Consider any Borel set $B \subset \mathcal{Z}$ such that $B^c$ is a null set of $P_Z$. From the Lusin-Suslin theorem \citep[Corollary 15.2 of][]{kechris2012classical}, $g(B)$ is Borel measurable because $g$ is an injective Borel measurable function.
Then $T_{\sharp}P_X = g_{\sharp} P_Z$ entails that 
\begin{equation}\label{eqn:prob1}
    1 = P_Z(B) = P_Z(g^{-1}(g(B))) = g_{\sharp} P_Z(g(B))
    = T_{\sharp}P_X(g(B)) = P_X(T^{-1}(g(B)))
    .
\end{equation}
Since $g$ is injective, for each $x \in g(\mathcal{Z})$ there is a unique $z$ such that $x = g(z)$. Let us denote this $z$ by $g^{-1}(x)$.
Pick any $z_0 \in \mathcal{Z}$ and define $g^{\dagger}:\mathcal{X} \to \mathcal{Z}$ as
$$
    g^{\dagger}(x) = 
    \begin{cases}
        g^{-1}(x), & x \in g(\mathcal{Z})
        \\
        z_0, & \text{otherwise}.
    \end{cases}
$$
If we let $f = g^{\dagger}\circ T$, then for each $x \in T^{-1}(g(B))$,
$$
    g\circ f(x) = g\circ g^{\dagger}\circ T(x)
    = g(g^{\dagger}(T(x)))
    = g(g^{-1}(T(x))
    = T(x)
$$
since $T(x) \in g(B) \subset g(\mathcal{Z})$.
From \plaineqref{eqn:prob1}, $T = g\circ f$, $P_X$-a.e.
Notice that $g^{\dagger}$ is a left inverse of $g$ and it is measurable again by Corollary 15.2 of \citet{kechris2012classical}.
Thus for any Borel set $F\subset\mathcal{Z}$,
\begin{align*}
    f_{\sharp}P_X(F) = P_X(g^{\dagger}\circ T)^{-1}(F) &= P_X(T^{-1}((g^{\dagger})^{-1}(F)))
    \\
    &= T_{\sharp}P_X((g^{\dagger})^{-1}(F))
    \\
    &= P_G((g^{\dagger})^{-1}(F))
    \\
    &= g_{\sharp}P_Z((g^{\dagger})^{-1}(F))
    \\
    &= P_Z(g^{-1}((g^{\dagger})^{-1}(F)))
    \\
    &= P_Z((g^{\dagger}\circ g)^{-1}(F))
    = P_Z(F)
    ,
\end{align*}
which shows $f_{\sharp} P_X = P_Z$.
Therefore,
\begin{align*}
    \inf_{f':\mathcal{X}\to\mathcal{Z}: f'_{\sharp}P_X = P_Z} \int_{\mathcal{X}} d^p(x, g(f'(x)))dP_X(x)
    &\leq 
    \int_{\mathcal{X}} d^p(x, g(f(x)))dP_X(x)
    \\
    &=
    \int_{\mathcal{X}} d^p(x, T(x))dP_X(x)
    \\
    &<	
    \inf_{T':\mathcal{X}\to\mathcal{X}: T'_{\sharp}P_X = P_G} \int_{\mathcal{X}} d^p(x, T'(x))dP_X(x)
    + \epsilon
    .
\end{align*}
Since $\epsilon > 0$ is arbitrary, we are done.
\end{proof}

\subsection{Proof of \Cref{thm:supervised-obj}}\label{sec:proof-supervised-obj}
In order to prove the claim, we need the following result. A similar result can be found in \citep[Theorem 2]{kim2022conditional}.
\begin{proposition}
\label{prop:expectedwasserstein}
    Let random variables $(X, X', Y)$ on $\mathcal{X}\times\mathcal{X}\times\mathcal{Y}$ satisfies $(X, Y) \sim P_{XY}$, $(X', Y) \sim P_{X'Y}$, and $Y \sim P_Y$. In particular the $Y$-marginals of $P_{XY}$ and $P_{X'Y}$ are both $P_Y$.
	Then,
	$$
		W_p^p(P_{XY}, P_{X'Y}) = \Expect_{P_Y}W_p^p(P_{X|Y}, P_{X'|Y})
		.
	$$
\end{proposition}

\begin{proof}
	Recall that
	$$
		W_p^p(P_{XY}, P_{X'Y})
		=
		\inf_{\gamma_{XYX'Y'}\in\Pi(P_{XY}, P_{X'Y})}
		\int_{\mathcal{X}\times\mathcal{Y}\times\mathcal{X}\times\mathcal{Y}}
		\tilde{d}^p((x,y), (x',y'))d\gamma_{XYX'Y'}(x,y,x',y')
	$$
	where $\Pi(P_{XY}, P_{X'Y})$ is the set of joint distributions of $(X,Y,X',Y')$ with marginals $P_{XY}$ and $P_{X'Y}$.

	For any $\gamma_{XYX'Y'} \in \Pi(P_{XY}, P_{X;Y})$,
	\begin{align*}
		&\int_{\mathcal{X}\times\mathcal{Y}\times\mathcal{X}\times\mathcal{Y}}
		\tilde{d}^p((x,y), (x',y'))d\gamma_{XYX'Y'}(x,y,x',y')
		\\
		&\geq
		\int_{\mathcal{X}\times\mathcal{Y}\times\mathcal{X}\times\mathcal{Y}}
		d^p(x, x')d\gamma_{XYX'Y'}(x,y,x',y')
		\\
		&\geq
		\int_{\mathcal{X}\times\mathcal{Y}\times\mathcal{X}\times\mathcal{Y}}
		d^p(x, x')I_{\{y=y'\}}d\gamma_{XYX'Y'}(x,y,x',y')
		\\
		&=
		\int_{\mathcal{Y}\times\mathcal{Y}}
		\left[
		\int_{\mathcal{X}\times\mathcal{X}}
		d^p(x,x')d\gamma_{XX'|YY'}(x,x'|y,y')
		\right]
		I_{\{y=y'\}}d\gamma_{YY'}(y,y')
		\\
		&=
		\int_{\mathcal{Y}}
		\left[
		\int_{\mathcal{X}\times\mathcal{X}}
		d^p(x,x')d\gamma_{XX'|YY'}(x,x'|y,y)
		\right]
		dP_Y(y)
		\\
		&\geq
		\int_{\mathcal{Y}}
		W_p^p(P_{X|y}, P_{X'|y}) dP_Y(y)
		.
	\end{align*}
	The last line holds because $\gamma_{XX'|YY'}(\cdot|y,y')\delta_y \in \Pi(P_{X|y}, P_{X'|y})$.
	Therefore,
	$$
		W_p^p(P_{XY}, P_{X'Y}) \geq \Expect_{P_Y}W_p^p(P_{X|Y}, P_{X'|Y})
		.
	$$

	For the opposite direction, fix $\epsilon > 0$ and let $\gamma_{XX'|y} \in \Pi(P_{X|y}, P_{X'|y})$ approximately attains $W_p^p(P_{X|y}, P_{X'|y})$, i.e.,
	$$
		\int_{\mathcal{X}\times\mathcal{X}} d^p(x,x') d\gamma_{XX'|y}(x,x')
		<
		W_p^p(P_{X|y}, P_{X'|y}) + \epsilon
		.
	$$
	Taking expectation with respect to $P_Y$, we obtain
	\begin{align*}
		\Expect_{P_Y}W_p^p(P_{X|y}, P_{X'|y}) + \epsilon
		& >
		\int_{\mathcal{Y}}
		\int_{\mathcal{X}\times\mathcal{X}} d^p(x,x') d\gamma_{XX'|y}(x,x')
		dP_Y(y)
		\\
		& =
		\int_{\mathcal{X}\times\mathcal{Y}\times\mathcal{X}\times\mathcal{Y}} 
		\tilde{d}^p((x,y),(x',y')) 
		\delta_y(y') 
		d\gamma_{XX'|y}(x,x')
		d\gamma_{YY'}(y, y')
		\\
		& \geq
		W_p^p(P_{XY}, P_{X'Y})
	\end{align*}
	where $\gamma_{YY'}$ is a joint distribution whose marginals are both $P_Y$.
	The last line holds since the measure $\pi$ such that $\pi(B) = \int_B \delta_y(y')d\gamma_{XX'|y}(x,x')d\gamma_{YY'}(y, y')$ for any Borel set $B \in \mathcal{X}\times\mathcal{Y}\times\mathcal{X}\times\mathcal{Y}$ satisfies $\pi \in \Pi(P_{XY}, P_{X'Y})$.
	Sending $\epsilon\to 0$, 
	$$
		W_p^p(P_{XY}, P_{X'Y}) \leq \Expect_{P_Y}W_p^p(P_{X|Y}, P_{X'|Y})
		.
	$$
\end{proof}

\begin{proof}[Proof of \Cref{thm:supervised-obj}]
It is sufficient to prove that only if $n=1$. The case of $n \geq 2$ can be proven similarly by substituting $Y_{1:n}, P_{Y_1} \!\otimes\! \cdots \!\otimes\! P_{Y_n}$ for $Y, P_Y$ respectively.
Let $A \subset \mathcal{Y}$ be such that $P_{Y}(A) = 1$. Fix $y \in A$.
From \Cref{thm:deterministic}, 
$$
    W_p^p(P_{X|y}, P_{G|y}) = \inf_{f_y:\mathcal{X}\to\mathcal{Z}, f_{y\sharp}P_X = P_Z}\Expect_{P_{X|y}}d^p(X, g_y(f_y(X)))
    .
$$
Thus for any $f_y$ satisfying the constraint,
$$
    W_p^p(P_{X|y}, P_{G|y}) \leq \Expect_{P_{X|y}}d^p(X, g_y(f_y(X)))
$$
Define $f:\mathcal{X}\times\mathcal{Y} \to \mathcal{Z}$ as $(x,y) \mapsto f_y(x)$.
Then the above inequality holds $P_Y$-a.e. and $f\in\mathcal{F}$, where
$$
    \mathcal{F}=\{ f: \mathcal{X}\times\mathcal{Y}\to\mathcal{Z} \mid f(\cdot,y)_{\sharp}P_{X|y}=P_{Z},~ P_Y\text{-a.e.},~f~\text{is measurable}\}
.
$$
Recall that $g_y = g(y, \cdot)$. 
Take expectation with respect to $P_Y$ on both sides and apply 
\Cref{prop:expectedwasserstein}
to have
\begin{equation}\label{eqn:Wupper}
    W_p^p(P_{XY}, P_{GY}) \leq \Expect_{P_{XY}}d^p(X, g(Y, f(X,Y)))
\end{equation}
for any $f\in\mathcal{F}$.

Given $\epsilon >0$, let $f_y^\ast: \mathcal{X} \to \mathcal{Z}$ approximately attains $W_p^p(P_{X|y}, P_{G|y})$, i.e., $f_{y\sharp}^\ast P_X = P_Z$ and
$$
    \Expect_{P_{X|y}}d^p(X, g_y(f_y^\ast(X)))
    <
    W_p^p(P_{X|y}, P_{G|y}) + \epsilon
    .
$$
Define $f^\ast:\mathcal{X}\times\mathcal{Y} \to \mathcal{Z}$, $(x,y)\mapsto f_y^\ast(x)$.
Taking expectation with respect to $P_Y$ on both sides and applying \Cref{prop:expectedwasserstein},
$$
    \Expect_{P_{XY}}d^p(X, g(Y, f^\ast(X,Y)))
    <
    W_p^p(P_{XY}, P_{GY}) + \epsilon
    .
$$
Since $f^\ast \in \mathcal{F}$,
$$
    \inf_{f\in\mathcal{F}}
    \Expect_{P_{XY}}d^p(X, g(Y,f(X,Y)))
    \leq
    \Expect_{P_{XY}}d^p(X, g(Y, f^\ast(X,Y)))
    <
    W_p^p(P_{XY}, P_{GY}) + \epsilon
    .
$$
Sending $\epsilon\to 0$ yields
\begin{equation}\label{eqn:Wlower}
    \inf_{f\in\mathcal{F}}
    \Expect_{P_{XY}}d^p(X, g(Y,f(X,Y)))
    \leq
    W_p^p(P_{XY}, P_{GY})
    .
\end{equation}
Combining \plaineqref{eqn:Wupper} and \plaineqref{eqn:Wlower} 
yields the desired equality.

It remains to show that the $\mathcal{F}$ is equal to
$$
    \{ f: \mathcal{X}\times\mathcal{Y}\to\mathcal{Z}~\text{measurable} \mid \tilde{f}_{\sharp}P_{XY}=P_Y\otimes P_{Z}, \tilde{f}: \mathcal{X}\times\mathcal{Y}\ni (x,y)\mapsto(y, f(x,y))\}
    .
$$
To see this, observe that if $f_{y\sharp}P_{X|y} = P_Z$, $P_Y$-a.e., then
$$
    P_Y\otimes P_Z(E\times F) 
    = \int_{E} f_{y\sharp}P_{X|y}(F) dP_Y(y)
.
$$
for any measurable rectangle $E\times F \subset \mathcal{Y}\times\mathcal{Z}$. 
On the other hand, if the above equality holds, then
$$
    \int_{\mathcal{Y}} P_Z(F) dP_Y(y)
    = P_Y\otimes P_Z(\mathcal{Y}\times F) 
    = \int_{\mathcal{Y}} f_{y\sharp}P_{X|y}(F) dP_Y(y)
$$
for any event $F \subset \mathcal{Z}$, yielding $f_{y\sharp}P_{X|y} = P_Z$, $P_Y$-a.e.
Now observe that
\begin{align*}
\int_{E} f_{y\sharp}P_{X|y}(F) dP_Y(y)
&= \int_{E} P_{X|y}(f_y^{-1}(F))dP_Y(y)
\\
&= \int_{E} P_{X|y}(\{x\in\mathcal{X}\mid f(x,y)\in F\})dP_Y(y)
\\
&= P_{XY}(\{(x,y)\in\mathcal{X}\times\mathcal{Y}\mid y \in E, f(x, y) \in F\})
\\
&= P_{XY}(\{(x,y)\in\mathcal{X}\times\mathcal{Y}\mid \tilde{f}(x, y) \in E\times F\})
= \tilde{f}_{\sharp} P_{XY}(E\times F)
.
\end{align*}
\end{proof}

\subsection{Proof of \Cref{thm:missing-obj}}\label{sec:pf-missing-obj}

\begin{proof}
Let \[
    S = Y_{1:(n-1)} \in \mathcal{S}:=\mathcal{Y}_{1:(n-1)},~
    P_S = \bigotimes_{i=1}^{n-1} P_{Y_i}, ~ 
    g(s, y_{n}, z_{n}) = g_1(y_1,\dots g_{n-1}(y_{n-1}, g_n(y_{n}, z_{n})))
\]
for $s = (y_1, \dots, y_{n-1})$.
\plaineqref{eqn:missing-deterministic} reduces to
\begin{gather*}
    W_p^p(P_{XS}, P_{GS}) = \inf_{(h, \breve{h}) \in \mathcal{H}} \Expect_{P_{XS}}
    d^p\big( X, g\circ(\mathcal{A}(h, \breve{h}))(X, S) \big)
    \quad \text{where} \\
    \mathcal{H} = \{(h, \breve{h}) | h:\mathcal{X}\times\mathcal{S}\to\mathcal{Y}_n, \breve{h}:\mathcal{X}\times\mathcal{S}\to\mathcal{Z}_n ~\text{measurable},
    (h, \breve{h})_{\sharp}P_{XS} = P_{Y_n} \otimes P_{Z_n}
    \}
    ,
\end{gather*}
and \plaineqref{eqn:missing-chain} also reduces to
\begin{gather*}
    W_p^p(P_{XS}, P_{GS}) = \inf_{(f, h) \in \mathcal{I}}
    \Expect_{P_{XS}} d^p \big( X, g \circ (\mathcal{A}_1f)\circ (\mathcal{A}_0h)(X, S) \big)
    \quad \text{where} \\
    \mathcal{I} =  \{(f,h)| f \!: \mathcal{X} \!\times\! \mathcal{S} \!\times\! \mathcal{Y}_{n} \!\to\! \mathcal{Z}_{n}, h \!: \mathcal{X} \!\times\! \mathcal{S} \!\to\! \mathcal{Y}_{n} ~ \text{measurable},
    ((\mathcal{A}_1f)\circ (\mathcal{A}_0h))_{\sharp}P_{XS} = P_{S} \otimes P_{Y_n} \otimes P_{Z_n}
    \}.
\end{gather*}
Fix $(f,h) \in \mathcal{I}$. Define $\breve{h}(x,s) := f(x, s, h(x,s))$. Then $(\mathcal{A}_1 f) \circ (\mathcal{A}_0 h)(x,s) = (s, h(x,s), f(x, s, h(x,s))) = (s, h(x,s), \breve{h}(x,s))$. $((\mathcal{A}_1f)\circ (\mathcal{A}_0h))_{\sharp}P_{XS} = P_{S} \otimes P_{Y_n} \otimes P_{Z_n}$ implies $(h, \breve{h})_{\sharp}P_{XS} = P_{Y_n} \otimes P_{Z_n}$.

For $n=1$, the proof is straightforward by omitting $S$.
\end{proof}

\section{Stacked Generative Model with Correlated Response and Nuisance Variables}\label{sec:app-strwae-fair}

Let $S = Y_{1:(n-1)}$, the set of all nuisance variables, as in \Cref{sec:pf-missing-obj}. In this section, $Y$ and $S$ are allowed to be correlated. \Cref{fig:graph-MNIST-vgg:fair} actually describes the \emph{conditional} distribution $P_{X|S}$ of $X$ given $S$. 

In case the data are fully observed, the following result is obtained from \Cref{thm:supervised-obj} by considering $G = g_s(y, z_2)$ for $g_{s} = g_1(s, g_2(\cdot, \cdot))$ and $W_p^p(P_{XY|s}, P_{GY|s})$, $s\in\mathcal{S}$.
\begin{corollary}\label{cor:fairWAE}
If the conditional distributions $P_{XY|S}$ are non-atomic and $g_1, g_2$ are injective, then
\begin{align}\label{eqn:fairWAE}
    & W_p^p(P_{XY|S}, P_{GY|S}) 
    = \inf_{f\in\mathcal{F}} 
    \Expect_{P_{XY|S}} d^p(X, g\circ(\mathcal{A}_1f)(X, S, Y)), ~ P_{S}\text{-a.e.}
    \quad\text{where}
    \\
    \mathcal{F} &= \{ f: \mathcal{X} \!\times\! \mathcal{S} \!\times\! \mathcal{Y} \!\to\! \mathcal{Z}_2~\text{measurable} \mid 
    f_{ys} = f(\cdot, s, y), f_{ys \sharp}P_{X|ys} = P_{Z_2},~P_{Y|s}\text{-a.e.} \}
    \nonumber \\
    &= \{ f: \mathcal{X} \!\times\! \mathcal{S} \!\times\! \mathcal{Y} \!\to\! \mathcal{Z}_2~\text{measurable} \mid
    \tilde{f}_{s\sharp}P_{XY|S} = P_{Y|S} \otimes P_{Z_2}, \tilde{f}_s: (x,y) \mapsto (y, f(x,s,y)) \}.
    \nonumber
\end{align}
\end{corollary}

If the response $Y$ is missing, \Cref{thm:deterministic} applies directly if we replace $Z$ with $(Y, Z_2)$ and condition on $S$: $P_{G|s} = g_{s\sharp}(P_{Y|s} \otimes P_{Z_2})$ and hence 
\begin{align*}
    & W_p^p(P_{X|S}, P_{G|S}) = \inf_{(h, \breve{h}) \in \mathcal{H}} 
    \Expect_{P_{X|S}} d^p(X, g\circ(\mathcal{A}_1(h,\breve{h}))(X,S)), P_S\text{-a.e.},
    \quad \text{where}
    \\
    \mathcal{H} & = \big\{ (h, \breve{h}) \mid h: \mathcal{X}\times\mathcal{S}\to\mathcal{Y}, \breve{h}: \mathcal{X}\times\mathcal{S}\to\mathcal{Z}_2 ~\text{measurable}, 
    \\ & \qquad
    (h_s,\breve{h}_s)_{\sharp}P_{X|s} = P_{Y|s} \otimes P_{Z_2}, P_S\text{-a.e.}, h_s = h(\cdot,s), \breve{h}_s = \breve{h}(\cdot, s), s \in \mathcal{S} \big\}.
\end{align*}
The following result connects this quantity with \Cref{cor:fairWAE}.
\begin{theorem}\label{thm:fairWAEmissing}
    Under the conditions of \Cref{cor:fairWAE}, the following holds for $g_1:\mathcal{S}\times\mathcal{Z}_1\to\mathcal{X}$ and $g_2:\mathcal{Y}\times\mathcal{Z}_2\to\mathcal{Z}_1$ that are both measurable and injective.
    \begin{align}\label{eqn:fairWAEmissing}
        & W_p^p(P_{X|S}, P_{G|S}) =
        \inf_{(f, h) \in \mathcal{I}} 
        \Expect_{P_{X|S}} d^p(X, g\circ(\mathcal{A}_1f)\circ(\mathcal{A}_0h)(X, S)), P_S\text{-a.e.},
        \quad \text{where}
        \\
        \mathcal{I} & = \{(f, h) \mid 
        f : \mathcal{X} \times \mathcal{Y} \times \mathcal{S} \to \mathcal{Z}_2, 
        h : \mathcal{X} \times \mathcal{S} \to \mathcal{Y} ~\text{measurable},
        (\tilde{f}_s\circ\tilde{h}_s)_{\sharp}P_{X|s} = P_{Y|s} \otimes P_{Z_2},
        P_S\text{-a.e.},
        \nonumber
        \\ 
        & \qquad 
        \tilde{f}_s: (x,y) \mapsto (y, f(x,s,y)),
        \tilde{h}_s: x \mapsto (x, h(x,s)),
        ~
        s \in \mathcal{S}
        \}. \nonumber
    \end{align}
\end{theorem}
\begin{proof}
    Fix $(f, h) \in \mathcal{I}$. Define $\breve{h}_s(x) = f(x, s, h(x,s))$ and $\breve{h}(x,s) = \breve{h}_s(x)$. Then $\tilde{f}_s\circ\tilde{h}_s(x) = (h_s(x), \breve{h}_s(x))$ and hence $(h_s, \breve{h}_s)_{\sharp}P_{X|s} = P_{Y|s} \otimes P_{Z_2}$. This implies \[
        \inf_{(h, \breve{h}) \in \mathcal{H}} \Expect_{P_{X|S}} d^p(X, g_1(S, g_2(h(X,S), \breve{h}(X,S))))
        \geq
        \inf_{(f, h) \in \mathcal{A}} \Expect_{P_{X|S}} d^p(X, g_1(S, g_2(h(X,S), f(X, S, h(X, S)))))
        .
    \]
    For the opposite direction, fix $(h, \breve{h}) \in \mathcal{H}$. Define $f_s: (x,y) \mapsto \breve{h}_s(x)$ and $f: (x,s,y) \mapsto f_s(x,y)$. Also define $\tilde{f}_s(x,y) = (y, f(x,s,y))$ and $\tilde{h}_s(x) = (x, h(x,s))$. Then $(h_s(x), \breve{h}_s(x)) = \tilde{f}_s\circ\tilde{h}_s(x)$ and thus $(\tilde{f}_s\circ\tilde{h}_s)_{\sharp}P_{X|s} = P_{Y|s} \otimes P_{Z_2}$ and $(f, h) \in \mathcal{I}$.
\end{proof}

\paragraph{Building StrWAEs.}
The constraints defining the encoder set $\mathcal{F}$ in \Cref{cor:fairWAE} are equivalent to
	$f(X, Y, S) \stackrel{d}{=} Z_2$ and 
	$Y \independent f(X, Y, S)$
given $S$.
Proceeding as \Cref{ex:M2} while considering the additional independence constraint $Z_1 \independent S$,
a penalized version of \plaineqref{eqn:fairWAE} is
\begin{align*}
    \inf_f & \big\{ 
    \Expect_{P_S} [\Expect_{P_{XY|S}} d^p(X, g\circ(\mathcal{A}_1f)(X, S, Y))
    + \lambda \mathcal{D}( f_{S\sharp}P_{XY|S} \Vert P_{Z_2})
    \\
    &\quad
    + \mu_1 \mathcal{H}(\{Y|S\}, \{f(X, Y, S) | S\})]
    + \mu_2 \mathcal{H}(S, g_2(Y, f(X, Y, S)))
    \big\}
\end{align*}
for appropriate $\lambda, \mu_1, \mu_2 > 0$ where $f_s(x,y) := f(x,s,y)$.
If $Y$ is only partially observed, \Cref{thm:fairWAEmissing} entails
a functional
\begin{align*}
    \delta(f, h, g_1, g_2) &=
    \Expect_{P_S} [ \Expect_{P_{X\hat{Y}_h|S}} d^p(X, g\circ(\mathcal{A}_1f)(X, S, \hat{Y}_h))
    + \lambda_1 \mathcal{D}(f_{S\sharp}P_{XY|S} \Vert P_{Z_2})
    \nonumber
    \\ & \qquad
    + \lambda_2 \mathcal{D}(P_{\hat{Y}_h|S} \Vert P_{Y|S})
    + \mu_1 \mathcal{H}(\{\hat{Y}_h|S\}, \{f(X, S, \hat{Y}_h) | S\})]
    + \mu_2 \mathcal{H}(S, g_2(\hat{Y}_h, f(X,S, \hat{Y}_h))
\end{align*}
to minimize, where $\hat{Y}_h = Y$ if $Y$ is observed and $\hat{Y}_h = h(X, S)$ otherwise.




\newpage
\section{Ablation Study}\label{sec:ablation}

We conducted an ablation study 
on the semi-supervised classification task to explore the sensitivity of hyperparameters. Recall that we used the sum of cross entropy (if $Y$ is observed, 0 otherwise) and MMD for $\mathcal{D}(P_{\hat{Y}_h} \Vert P_Y)$ in \plaineqref{eqn:conditionalWAE_semisupervised}. We summarised our analysis of the sensitivity of penalty coefficients as follows.
\begin{enumerate}
    \item $\lambda_1$ (coefficient of the GAN penalty): 
    the performance was good when the coefficient of the GAN penalty $\lambda_1$ was balanced to the scale of the GAN penalty with the reconstruction term. Moreover, for the other parameters, the model was well trained when we scaled the other terms such as HSIC and cross entropy smaller than the previous two terms.
    \item $\lambda_2$ (coefficient of cross entropy and MMD):
    When the classification accuracy is based, conditional generation will be good, so the cross entropy term should be prioritized during the training. In \Cref{tab:ablation}, there is significant performance degradation when either the cross entropy or MMD term are missing. Our choice of $\lambda_2$ was 500 or 1000 to match the scale of the cross entropy to the reconstruction term after 1 epoch.
    \item $\mu_1$ (coefficient of HSIC):
    \Cref{tab:ablation} shows that the conditional generation performance becomes worse if the HSIC term is missing. Note that HSIC is needed to ensure the independence within the encoder constraints, $(\hat{Y}_h, f(X, \hat{Y}_h)) \stackrel{d}{=} (Y, Z)$. A good rule of thumb for this is to first fit the marginal distributions and then ensure independence. Therefore, we set $\mu_1$ to make the HSIC term smaller in scale.
\end{enumerate} 

\begin{table*}[ht]
\centering
\caption{Ablation studies over penalty terms on MNIST and SVHN datasets. The bolded row refers to the penalty coefficients reported in \Cref{tab:semi}. MMD: maximum mean discrepancy. CE: cross entropy. $A/B$: $A$ for the MNIST dataset and $B$ for the SVHN dataset.}
{\small
\begin{tabular}{ccccccccc}
\toprule
\multirow{3}{*}{$\mathcal{D}(P_{\hat{Y}_h} \Vert P_Y)$} & \multirow{3}{*}{$\lambda_2$} & \multirow{3}{*}{$\mu_1$} & \multicolumn{3}{c}{MNIST(100)} & \multicolumn{3}{c}{SVHN(1000)} \\ \cline{4-9} 
& & & \multirow{2}{*}{Classification} & \multicolumn{2}{c}{Conditional Generation} & \multirow{2}{*}{Classification} & \multicolumn{2}{c}{Conditional Generation} \\ \cline{5-6} \cline{8-9} 
 & & & & $\raisebox{-0.9ex}{$Y$}$ & $\raisebox{-0.9ex}{$\hat{Y}$}$ & & $\raisebox{-0.9ex}{$Y$}$ & $\raisebox{-0.9ex}{$\hat{Y}$}$ \\ 
\midrule
\textbf{CE + MMD} & \textbf{500/1000} & \textbf{100/10} & \textbf{98.69} & \textbf{96.06} & \textbf{94.74} & \textbf{85.59} & \textbf{98.80} & \textbf{82.69} \\ 
CE & 500/1000 & 100/10 & 88.00 & 25.59 & 22.98 & 83.74 & 96.67 & 79.48 \\
MMD & 500/1000 & 100/10 & 12.85 & 51.13 & 34.12 & 14.16 & 21.49 & 11.39 \\
CE + MMD & 500/1000 & 0/0 & 98.48 & 92.89 & 91.42 & 76.35 & 95.39 & 73.29 \\
CE & 500/1000 & 0/0 & 87.70 & 32.78 & 32.74 & 83.00 & 94.80 & 77.46 \\
MMD & 100/1000 & 0/0 & 22.44 & 24.03 & 22.46 & 13.17 & 25.11 & 11.37 \\
- & 0/0 & 500/10 & 65.48 & 99.48 & 43.99 & 15.43 & 64.13 & 12.30 \\
- & 0/0 & 0/0 & 62.91 & 99.44 & 47.55 & 20.21 & 73.32 & 12.60 \\
\bottomrule
\end{tabular}
}
\label{tab:ablation}
\end{table*}

\section{Additional Experiments on the Choice of Divergence}\label{sec:various_divergences}

We experimented with the Kullback-Leibler (KL) and Sinkhorn divergences in addition to the GAN penalty in place of $\mathcal{D}(f_{\sharp}P_{X\hat{Y}_h} \Vert P_Z)$ in \plaineqref{eqn:conditionalWAE_semisupervised}. Classification accuracy similar to \Cref{tab:semi} is presented in \Cref{tab:various_divergences}. Using Sinkhorn divergence achieved a similar classification performance, but the conditional generation performance dropped significantly. We used the normal distribution as the prior, but \citet{patrini2020sinkhorn} reports that the Sinkhorn divergence for the normal distribution did not perform well on image data. We found that penalties that require adversarial training performed better empirically. To compute the KL divergence between the aggregate posterior and the prior distributions, we utilized a variational representation of KL divergence, named Donsker-Varadhan formula: $D_{KL}(P, Q) = \sup_{d:\mathcal{Z} \to \mathbb{R}} \Expect_{P}[d(X)] - \Expect_{Q}[e^{d(X)}]$.

\begin{table*}[ht]
\centering
\caption{Classification accuracies of different divergences for the prior matching term on MNIST and SVHN datasets.}
{\small
\begin{tabular}{ccccccc}
\toprule
\multirow{3}{*}{$\mathcal{D}(f_{\sharp}P_{X\hat{Y}_h} \Vert P_Z)$} & \multicolumn{3}{c}{MNIST(100)} & \multicolumn{3}{c}{SVHN(1000)} \\ \cline{2-7} 
& \multirow{2}{*}{Classification} & \multicolumn{2}{c}{Conditional Generation} & \multirow{2}{*}{Classification} & \multicolumn{2}{c}{Conditional Generation} \\ \cline{3-4} \cline{6-7} 
 & & $\raisebox{-0.9ex}{$Y$}$ & $\raisebox{-0.9ex}{$\hat{Y}$}$ & & $\raisebox{-0.9ex}{$Y$}$ & $\raisebox{-0.9ex}{$\hat{Y}$}$ \\ 
\midrule
Jensen-Shannon (=GAN penalty) & 98.69 & 96.06 & 94.74 & 85.59 & 98.80 & 82.69 \\
KL & 98.65 & 97.23 & 95.62 & 81.50 & 97.94 & 78.30 \\
Sinkhorn & 98.38 & 52.65 & 51.59 & 78.57 & 77.65 & 56.79 \\
\bottomrule
\end{tabular}
}
\label{tab:various_divergences}
\end{table*}

\section{Further implementation details}

The prior $P_Z$ was set to be a normal distribution $\mathcal{N}(0, I_k)$, where $k$ is the dimension of the latent space $\mathcal{Z}$.
For the penalty divergences $\mathcal{D}$ between encoded $Z$ and samples from $P_Z$, we used the GAN loss \citep{goodfellow2014generative}, which requires an additional discriminator.
Our models were trained using RAdam \citep{Liu2020On} and Adam \citep{kingma2014adam} optimizers.

\subsection{Semi-supervised learning}
The autoencoder network of StrWAE for the MNIST (resp. SVHN) dataset had 0.9M (resp. 6.8M) parameters, and the discriminator had 0.018M (resp. 0.035M) parameters; see \Cref{table:StrWAE-MNIST} (resp. \Cref{table:StrWAE-SVHN}). We trained the model end-to-end with 500 and 200 epochs, respectively. 
For the dimension of Z, we used $k=10$ for the MNIST dataset and $k = 20$ for the SVHN dataset. We set the hyper-parameters as follows: for the MNIST, $\lambda_{1} = 100$, $\lambda_{2} = 100$, $\mu_{1} = 500$, and $\mu_{2} = 0$ for the SVHN, $\lambda_{1} = 10$, $\lambda_{2} = 10$, $\mu_{1} = 1000$, and $\mu_{2} = 0$.

The similar architecture is used for the adversarial autoencoder \citep[AAE,][]{makhzani2015adversarial} and the characteristic capturing VAE \citep[CCVAE,][]{joy2021capturing}. For the AAE, the prior $P_Z$ was set to $\mathcal{N}(0, I_k)$ and SGD with momentum is used for optimization. For the Smooth-ELBO \citep[SHOT-VAE,][]{feng2021shot} and Gaussian mixture VAE \citep[GMVAE,][]{dilokthanakul2016deep}, the networks architecture proposed by the authors achieves better performance. 
To generate images conditional on specific digits, it is necessary to assign clusters to corresponding digits. For this purpose, we employed the labeled data used for semi-supervised learning, despite it being unlabeled during GMVAE training. The encoder deduced the cluster to which a digit image belongs, and the cluster that was most frequently inferred for a particular digit image was designated as the representative cluster for that digit.

Note that we utilized an extra set consisting of approximately 530K images from the SVHN dataset for training.

\subsection{Identity-preserving conditional generation}

The face region of images from the 
VGGFace2 dataset \citep{cao2018vggface2} 
were cropped and resized into a size of $128 \times 128$. The autoencoder architecture of the StrWAE had 88.4M parameters, and the discriminator architecture had 206k parameters (\Cref{table:StrWAE-vggface2}). We pre-trained the $(Y,S)$-encoder with 3K iterations, then optimized the rest of the network for 30K iterations
. The results were compared with Fader Network \citep{lample_fader_2018} having an encoder-decoder architecture with 70.2M parameters and a discriminator architecture with 0.48M parameters (\Cref{table:fader-vggface2}) trained for 20K iterations. In our experiment, we set $\lambda_1 = 100, \mu_1 = 10000$, and $\lambda_2=\mu_2 = 0$.

\subsection{Invariant representations}

The cropped version of the Extended Yale Face Database B dataset \citep{georghiades2001few, lee2005acquiring} were resized into a size of $128 \times 128$. The autoencoder architecture of the StrWAE had total of 17.4M parameters, and the discriminator architecture had 881 parameters (\Cref{table:StrWAE-eyaleb}). After pre-training the 
$h(X)$ in \plaineqref{eqn:missing-fair}
with 2K iterations, we optimized the network for 5K iterations
. The results were compared with the VAE and HSIC-constrained VAE \citep[HCV,][]{lopez2018information}. Here, VAE denotes HCV without HSIC penalty term. To compare with our model, HCV was trained to minimize a semi-supervised objective. For the Extended Yale Face Database B dataset, we set $\lambda_1 = 100, \mu_1 = 10, \mu_2 = 50000000$, and $\lambda_2 = 0$.

\paragraph{Computing infrastructure.} 
We trained the networks with Intel® Xeon® CPU Silver 4114 @ 2.20GHz processors and Nvidia Titan V GPUs with 12GB memory. For the VGGFace2 experiments, we trained the network using four GPUs; those for the other experiments were all trained using a single GPU. All the implementations were based on Python 3.11, PyTorch 2.1.1, and CUDA 12.1.

\begin{table}[tp]
\centering
\caption{Network architecture for the MNIST dataset.} 
\resizebox{\columnwidth}{!}
{
\footnotesize
\begin{tabular}{crrrrrrrr}
\toprule
Map & Layer & Operation   & Filters & Kernel & Strides & Batch norm & Activation & Linked layer  \\
\midrule
\multirow[t]{6}{*}{$f$} & 1     & Convolution & 32     & 4x4    & 2x2     & Yes        & LeakyReLU       & $X$ \\
&2     & Convolution & 64     & 4x4    & 2x2     & Yes        & LeakyReLU       & 1  \\
&3     & Convolution & 128     & 4x4    & 2x2     & Yes        & LeakyReLU       & 2  \\
& 4 & Linear & 4x4x128 & - & - & No & LeakyReLU & 3 \\
& 5 & Linear & 128 & - & - & No & LeakyReLU & 4 \\
& 6 & Linear & 20 & - & - & No & LeakyReLU & 5 \\
& $h$ & Softmax & 10 & - & - & No & - & 6 \\
& 7 & Linear & 10 & - & - & No & - & (6,$Y$) or (6,$h$) \\
\midrule
\multirow[t]{4}{*}{$g$} &
1     & Linear & 128    & -    & -     & No    & LeakyReLU & ($Y$,$f$) or ($h$,$f$) \\
& 2 & Linear & 128 & - & - & No & LeakyReLU & 1 \\
& 3 & Linear & 4x4x128 & - & - & No & LeakyReLU & 2 \\
&4     & Transposed Convolution & 64     & 4x4    & 2x2     & Yes        & LeakyReLU       & 3 \\
&5     & Transposed Convolution & 32     & 4x4    & 2x2     & Yes        & LeakyReLU       & 4 \\
&6     & Transposed Convolution & 1     & 4x4   & 2x2     & No        & Sigmoid       & 5  \\
\midrule
\multirow[t]{5}{*}{Discriminator} & 
1     & Linear       & 128     & -      & -       & No        & LeakyReLU       & $f$ \\
&2     & Linear       & 128     & -      & -       & No        & LeakyReLU       & 1 \\
&3     & Linear       & 1     & -      & -       & No        & -       & 2 \\
\bottomrule
\end{tabular}
}
\label{table:StrWAE-MNIST}
\end{table}

\begin{table}[tp]
\centering
\caption{Network architecture for the SVHN dataset.} 
\resizebox{\columnwidth}{!}
{
\footnotesize
\begin{tabular}{crrrrrrrr}
\toprule
Map & Layer & Operation   & Filters & Kernel & Strides & Batch norm & Activation & Linked layer  \\
\midrule
\multirow[t]{10}{*}{$f$} & 1     & Convolution & 64     & 4x4    & 2x2     & Yes        & LeakyReLU       & $X$ \\
&2     & Convolution & 128     & 4x4    & 2x2     & Yes        & LeakyReLU       & 1  \\
&3     & Convolution & 256     & 4x4    & 2x2     & Yes        & LeakyReLU       & 2  \\
&4     & Convolution & 512     & 4x4    & 2x2     & Yes        & LeakyReLU       & 3  \\
& 5 & Linear & 256 & - & - & Yes & LeakyReLU & 4 \\
& 6 & Linear & 256 & - & - & Yes & LeakyReLU & 5 \\
& 7 & Linear & 256 & - & - & Yes & LeakyReLU & 6 \\
& 7 & Linear & 256 & - & - & Yes & LeakyReLU & 7 \\
& $h$ & Softmax & 10 & - & - & No & - & 8 \\
& 9 & Linear & 20 & - & - & No & - & 9 \\
\midrule
\multirow[t]{4}{*}{$g$} &
1   & Linear & 256    & -    & -     & Yes    & LeakyReLU & ($Y$,$f$) or ($h$,$f$) \\
& 2 & Linear & 256 & - & - & Yes & LeakyReLU & 1 \\
& 3 & Linear & 256 & - & - & Yes & LeakyReLU & 2 \\
& 4 & Linear & 2x2x512 & - & - & Yes & LeakyReLU & 3 \\
&5     & Transposed Convolution & 256     & 4x4    & 2x2     & Yes        & LeakyReLU       & 4 \\
&6     & Transposed Convolution & 128     & 4x4    & 2x2     & Yes        & LeakyReLU       & 5 \\
&7     & Transposed Convolution & 64    & 4x4    & 2x2     & Yes        & LeakyReLU       & 6 \\
&8     & Transposed Convolution & 1     & 4x4   & 2x2     & No        & Sigmoid       & 7  \\
\midrule
\multirow[t]{5}{*}{Discriminator} & 
1     & Linear       & 128     & -      & -       & No        & LeakyReLU       & $f$ \\
&2     & Linear       & 128     & -      & -       & No        & LeakyReLU       & 1 \\
&3     & Linear       & 128     & -      & -       & No        & LeakyReLU       & 2 \\
&5     & Linear       & 1     & -      & -       & No        & -       & 3 \\
\bottomrule
\end{tabular}
}
\label{table:StrWAE-SVHN}
\end{table}

\begin{table}[tp]
\centering
\caption{StrWAE architecture for the VGGFace2 dataset.}
\resizebox{\columnwidth}{!}
{
\footnotesize
\begin{tabular}{crrrrrrrr}
\toprule
Map & Layer & Operation   & Filters & Kernel & Strides & Batch norm & Activation & Linked layer  \\
\midrule
\multirow[t]{5}{*}{$(h_1, h_2)$} &
1     & Convolution & 128     & 5x5    & 2x2     & Yes        & ReLU       & $X$ \\
& 2     & Convolution & 256     & 5x5    & 2x2     & Yes        & ReLU       & 1  \\
& 3     & Convolution & 512     & 5x5    & 2x2     & Yes        & ReLU       & 2  \\
& 4     & Convolution & 1024     & 5x5    & 2x2     & Yes        & ReLU       & 3  \\
& 5     & Linear       & 71     & -      & -       & -        & -       & 4 \\
\midrule
\multirow[t]{9}{*}{$f$} & 
1     & Convolution & 128     & 5x5    & 2x2     & Yes        & ReLU       & $X$ \\
& 2     & Convolution & 128     & 5x5    & 1x1     & Yes        & ReLU       & 1  \\
& 3     & Convolution & 256     & 5x5    & 2x2     & Yes        & ReLU       & 2  \\
& 4     & Convolution & 256     & 5x5    & 1x1     & Yes        & ReLU       & 3  \\
& 5     & Convolution & 512     & 5x5    & 2x2     & Yes        & ReLU       & 4  \\
& 6     & Convolution & 512     & 3x3    & 1x1     & Yes        & ReLU       & 5  \\
& 7     & Convolution & 1024     & 3x3    & 2x2     & Yes        & ReLU       & 6  \\
& 8     & Convolution & 1024     & 3x3    & 1x1     & Yes        & ReLU       & 7  \\
& 9     & Linear       & 32     & -      & -       & -        & -       & 8 \\
\midrule
\multirow[t]{10}{*}{$g$}
& 1     & Linear & 8x8x1024    & -    & -     & No     & -          & $h_1, h_2, f$ \\
& 2     & Transposed Convolution & 512     & 5x5    & 2x2     & Yes        & LeakyReLU       & 1 \\
& 3     & Residual Block & 512     & 5x5, 1x1    & 1x1     & Yes        & LeakyReLU       & 2 \\
& 4     & Transposed Convolution & 256     & 5x5   & 2x2     & Yes        & LeakyReLU       & 3  \\
& 5     & Residual Block & 256     & 5x5, 1x1    & 1x1     & Yes        & LeakyReLU       & 4 \\
& 6     & Transposed Convolution & 128     & 5x5   & 2x2     & Yes        & LeakyReLU       & 5  \\
& 7     & Residual Block & 128     & 3x3, 1x1    & 1x1     & Yes        & LeakyReLU       & 6 \\
& 8     & Transposed Convolution & 64     & 5x5   & 2x2     & Yes        & LeakyReLU       & 7  \\
& 9     & Residual Block & 64     & 3x3, 1x1    & 1x1     & Yes        & LeakyReLU       & 8 \\
& 10     & Convolution       & 3     & 3x3      & 1x1       & No        & Sigmoid       & 9 \\
\midrule
\multirow[t]{5}{*}{Discriminator} &
1     & Linear       & 256     & -      & -       & No        & ReLU       & $f$ \\
& 2     & Linear       & 256     & -      & -       & No        & ReLU       & 1 \\
& 3     & Linear       & 256     & -      & -       & No        & ReLU       & 2 \\
& 4     & Linear       & 256     & -      & -       & No        & ReLU       & 3 \\
& 5     & Linear       & 1     & -      & -       & No        & -       & 4 \\
\bottomrule
\end{tabular}
}
\label{table:StrWAE-vggface2}
\end{table}

\begin{table}[tp]
\centering
\caption{Fader Network architecture for the VGGFace2 dataset.}
\resizebox{\columnwidth}{!}
{
\footnotesize
\begin{tabular}{crrrrrrrr}
\toprule
Map & Layer & Operation   & Filters & Kernel & Strides & Batch norm & Activation & Linked layer  \\
\midrule
\multirow[t]{9}{*}{Encoder $f$} & 
1     & Convolution & 128     & 5x5    & 2x2     & Yes        & ReLU       & $X$ \\
&2     & Convolution & 128     & 5x5    & 1x1     & Yes        & ReLU       & 1  \\
&3     & Convolution & 256     & 5x5    & 2x2     & Yes        & ReLU       & 2  \\
&4     & Convolution & 256     & 5x5    & 1x1     & Yes        & ReLU       & 3  \\
&5     & Convolution & 512     & 5x5    & 2x2     & Yes        & ReLU       & 4  \\
&6     & Convolution & 512     & 3x3    & 1x1     & Yes        & ReLU       & 5  \\
&7     & Convolution & 1024     & 3x3    & 2x2     & Yes        & ReLU       & 6  \\
&8     & Convolution & 1024     & 3x3    & 1x1     & Yes        & ReLU       & 7  \\
&9     & Linear       & 96     & -      & -       & -        & -       & 8 \\
\midrule
\multirow[t]{10}{*}{Decoder $g$} &
1     & Linear & 8x8x1024    & -    & -     & No     & -          & $S,Z$ \\
&2     & Transposed Convolution & 512     & 5x5    & 2x2     & Yes        & LeakyReLU       & 1 \\
&3     & Residual Block & 512     & 5x5, 1x1    & 1x1     & Yes        & LeakyReLU       & 2 \\
&4     & Transposed Convolution & 256     & 5x5   & 2x2     & Yes        & LeakyReLU       & 3  \\
&5     & Residual Block & 256     & 5x5, 1x1    & 1x1     & Yes        & LeakyReLU       & 4 \\
&6     & Transposed Convolution & 128     & 5x5   & 2x2     & Yes        & LeakyReLU       & 5  \\
&7     & Residual Block & 128     & 3x3, 1x1    & 1x1     & Yes        & LeakyReLU       & 6 \\
&8     & Transposed Convolution & 64     & 5x5   & 2x2     & Yes        & LeakyReLU       & 7  \\
&9     & Residual Block & 64     & 3x3, 1x1    & 1x1     & Yes        & LeakyReLU       & 8 \\
&10     & Convolution       & 3     & 3x3      & 1x1       & No        & Sigmoid       & 9 \\
\midrule
\multirow[t]{5}{*}{Discriminator} &
1     & Linear       & 384     & -      & -       & No        & ReLU       & $Z$ \\
&2     & Linear       & 384     & -      & -       & No        & ReLU       & 1 \\
&3     & Linear       & 384     & -      & -       & No        & ReLU       & 2 \\
&4     & Linear       & 384     & -      & -       & No        & ReLU       & 3 \\
&5     & Linear       & 7     & -      & -       & No        & -       & 4 \\
\bottomrule
\end{tabular}
}
\label{table:fader-vggface2}
\end{table}

\begin{table}
\centering
\caption{StrWAE architecture for the Extended Yale B dataset.}
\resizebox{\columnwidth}{!}
{
\footnotesize
\begin{tabular}{crrrrrrrr}
\toprule
Map & Layer & Operation   & Filters & Kernel & Strides & Batch norm & Activation & Linked layer  \\
\midrule
\multirow[t]{6}{*}{$h$} &
1     & Convolution & 64     & 5x5    & 2x2     & Yes        & ReLU       & $X$ \\
&2     & Convolution & 128     & 5x5    & 2x2     & Yes        & ReLU       & 1  \\
&3     & Convolution & 256     & 5x5    & 2x2     & Yes        & ReLU       & 2  \\
&4     & Convolution & 512     & 3x3    & 2x2     & Yes        & ReLU       & 3  \\
&5     & Convolution & 1024     & 3x3   & 2x2       & Yes        & ReLU       & 4 \\
&6     & Linear       & 8     & -      & -       & -        & -       & 5 \\
\midrule
\multirow[t]{6}{*}{$f$} & 
1     & Convolution & 32     & 5x5    & 2x2     & Yes        & ReLU       & $X$ \\
&2     & Convolution & 64     & 5x5    & 2x2     & Yes        & ReLU       & 1  \\
&3     & Convolution & 128     & 5x5    & 2x2     & Yes        & ReLU       & 2  \\
&4     & Convolution & 256     & 3x3    & 2x2     & Yes        & ReLU       & 3  \\
&5     & Convolution & 512     & 3x3   & 2x2       & Yes        & ReLU       & 4 \\
&6     & Linear       & 2     & -      & -       & -        & -       & 5 \\
\midrule
\multirow[t]{8}{*}{$g_1$} & 1     & Linear & 8x8x1024    & -    & -     & No     & -          & $g_2$ \\
&2     & Transposed Convolution & 512     & 3x3    & 2x2     & Yes        & LeakyReLU       & 1 \\
&3     & Transposed Convolution & 256     & 3x3    & 2x2     & Yes        & LeakyReLU       & 2  \\
&4     & Convolution & 256     & 3x3    & 1x1     & Yes        & LeakyReLU       & 3  \\
&5     & Transposed Convolution & 128     & 5x5    & 2x2     & Yes        & LeakyReLU       & 4  \\
&6     & Transposed Convolution & 64     & 5x5    & 2x2     & Yes        & LeakyReLU       & 5  \\
&7     & Convolution & 64     & 5x5   & 1x1       & Yes        & LeakyReLU       & 6 \\
&8     & Convolution       & 1     & 5x5      & 1x1       & No        & Sigmoid       & 7 \\
\midrule
$g_2$ & 1     & Linear       & 50     & -      & -       & Yes        & LeakyReLU       & $h,f$ \\
\midrule
\multirow[t]{5}{*}{Discriminator} & 1     & Linear       & 16     & -      & -       & No        & ReLU       & $f$ \\
&2     & Linear       & 16     & -      & -       & No        & ReLU       & 1 \\
&3     & Linear       & 16     & -      & -       & No        & ReLU       & 2 \\
&4     & Linear       & 16     & -      & -       & No        & ReLU       & 3 \\
&5     & Linear       & 1     & -      & -       & No        & -       & 4 \\
\bottomrule
\end{tabular}
}
\label{table:StrWAE-eyaleb}
\end{table}

\begin{table}
\centering
\caption{HCV architecture for the Extended Yale B dataset.}
\resizebox{\columnwidth}{!}
{
\footnotesize
\begin{tabular}{crrrrrrrr}
\toprule
Map & Layer & Operation   & Filters & Kernel & Strides & Batch norm & Activation & Linked layer  \\
\midrule
\multirow[t]{8}{*}{$Q_{Z_1|X,S}$} & 
1     & Convolution & 64     & 5x5    & 2x2     & Yes        & ReLU       & $X$ \\
&2     & Convolution & 128     & 5x5    & 2x2     & Yes        & ReLU       & 1  \\
&3     & Convolution & 256     & 5x5    & 2x2     & Yes        & ReLU       & 2  \\
&4     & Convolution & 512     & 3x3    & 2x2     & Yes        & ReLU       & 3  \\
&5     & Convolution & 1024     & 3x3   & 2x2       & Yes        & ReLU       & 4 \\
&\(\mu\)   & Linear       & 10     & -      & -       & No        & -       & 5, $S$ \\
&\(\sigma^2\)   & Linear       & 10     & -      & -       & No        & -       & 5, $S$\\
&Output (\(Z_1|X,S\))   & Sample \(Z_1|X,S\)  & -     & -      & -       & -        &    -   & \(\mu\), \(\sigma^2\) \\

\midrule
\multirow[t]{4}{*}{$Q_{Z_2|Z_1,Y}$} & 
1     & Linear       & 20     & -      & -       & Yes       & ReLU       & $Z_1, Y$ \\
&\(\mu\)   & Linear       & 10     & -      & -       & No        & -       & 1 \\
&\(\sigma^2\)   & Linear       & 10     & -      & -       & No        & -       & 1\\
&Output (\(Z_2|Z_1,Y\))   & Sample \(Z_2|Z_1,Y\)  & -     & -      & -       & -        &    -   & \(\mu\), \(\sigma^2\) \\

\midrule 
\multirow[t]{2}{*}{$Q_{Y|Z_1}$} &
1     & Linear       & 20     & -      & -       & Yes        & ReLU       & $Z_1$ \\
&2     & Linear       & 38     & -      & -       & No        & -       & 1 \\

\midrule
\multirow[t]{4}{*}{$P_{Z_1|Z_2,Y}$} & 
1     & Linear       & 20     & -      & -       & Yes        & ReLU       & $Z_2, Y$ \\
&\(\mu\)   & Linear       & 10     & -      & -       & No        & -       & 1 \\
&\(\sigma^2\)   & Linear       & 10     & -      & -       & No        & -       & 1\\
&Output (\(Z_1|Z_2,Y\))   & Sample \(Z_1|Z_2,Y\)  & -     & -      & -       & -        &    -   & \(\mu\), \(\sigma^2\) \\

\midrule
\multirow[t]{8}{*}{$P_{X|Z_1,S}$} & 
1     & Linear & 8x8x1024    & -    & -     & No     & -          & $Z_1,S$ \\
&2     & Transposed Convolution & 512     & 3x3    & 2x2     & Yes        & ReLU       & 1 \\
&3     & Transposed Convolution & 256     & 3x3    & 2x2     & Yes        & ReLU       & 2  \\
&4     & Convolution & 256     & 3x3    & 1x1     & Yes        & ReLU       & 3  \\
&5     & Transposed Convolution & 128     & 5x5    & 2x2     & Yes        & ReLU       & 4  \\
&6     & Transposed Convolution & 64     & 5x5    & 2x2     & Yes        & ReLU       & 5  \\
&7     & Convolution & 64     & 5x5   & 1x1       & Yes        & ReLU       & 6 \\
&8     & Convolution       & 1     & 5x5      & 1x1       & No        & Sigmoid       & 7 \\

\bottomrule
\end{tabular}
}
\label{table:HCV-eyaleb}
\end{table}

\section{Additional Figures}\label{sec:extra-figures}

\begin{figure}
	\centering
	\begin{subfigure}[b]{.25\textwidth}
		\centering
		\includegraphics[width=\linewidth]{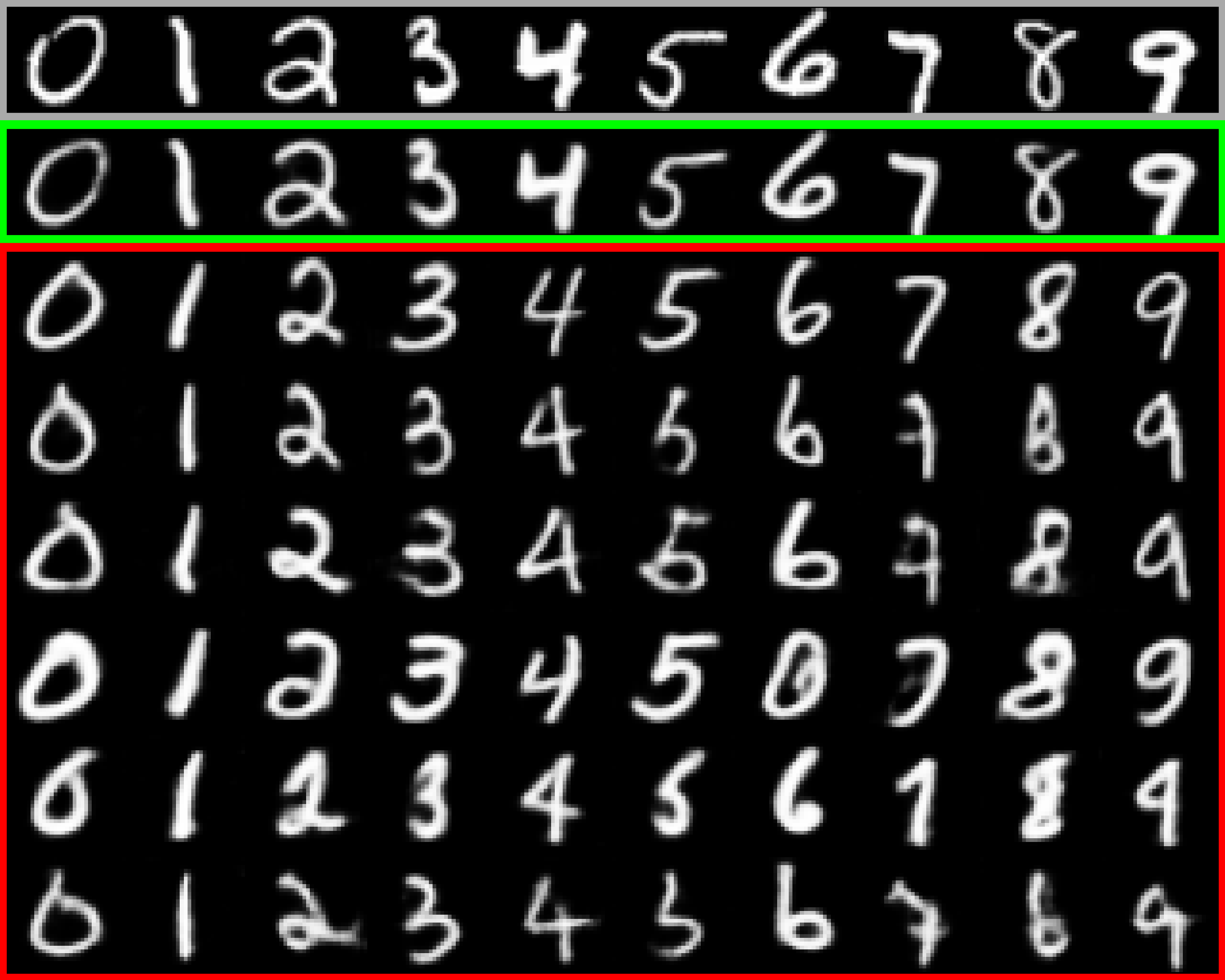}
		\caption{StrWAE}
		\label{fig:MNISTaa}
 	\end{subfigure}
 	\hspace{4mm}
 	\begin{subfigure}[b]{.25\textwidth}
   		\centering
   		\includegraphics[width=\linewidth]{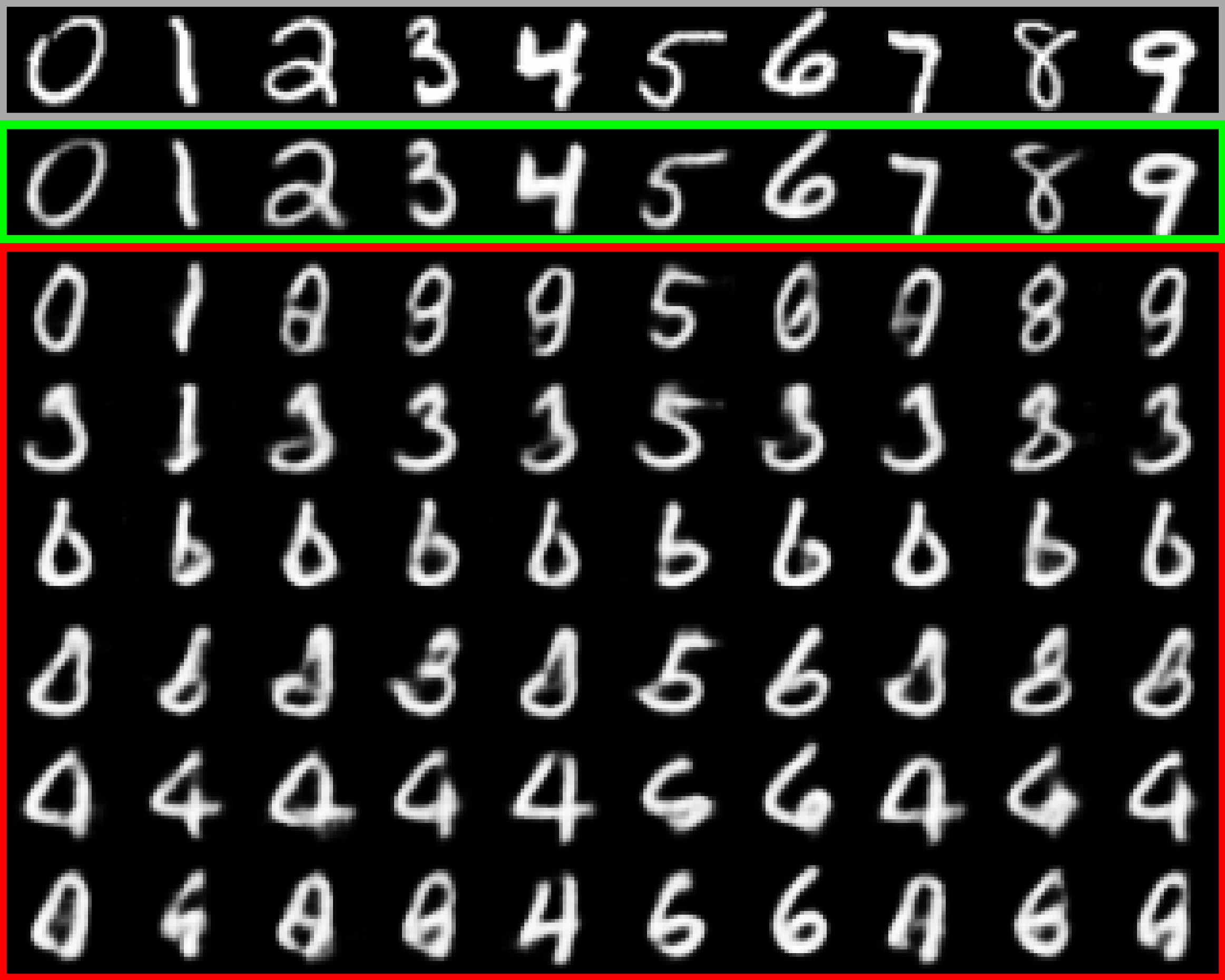}
   		\caption{AAE}
   		\label{fig:MNISTab}
 	\end{subfigure}
 	\vskip \baselineskip
 	\begin{subfigure}[b]{.25\textwidth}
   		\centering
   		\includegraphics[width=\linewidth]{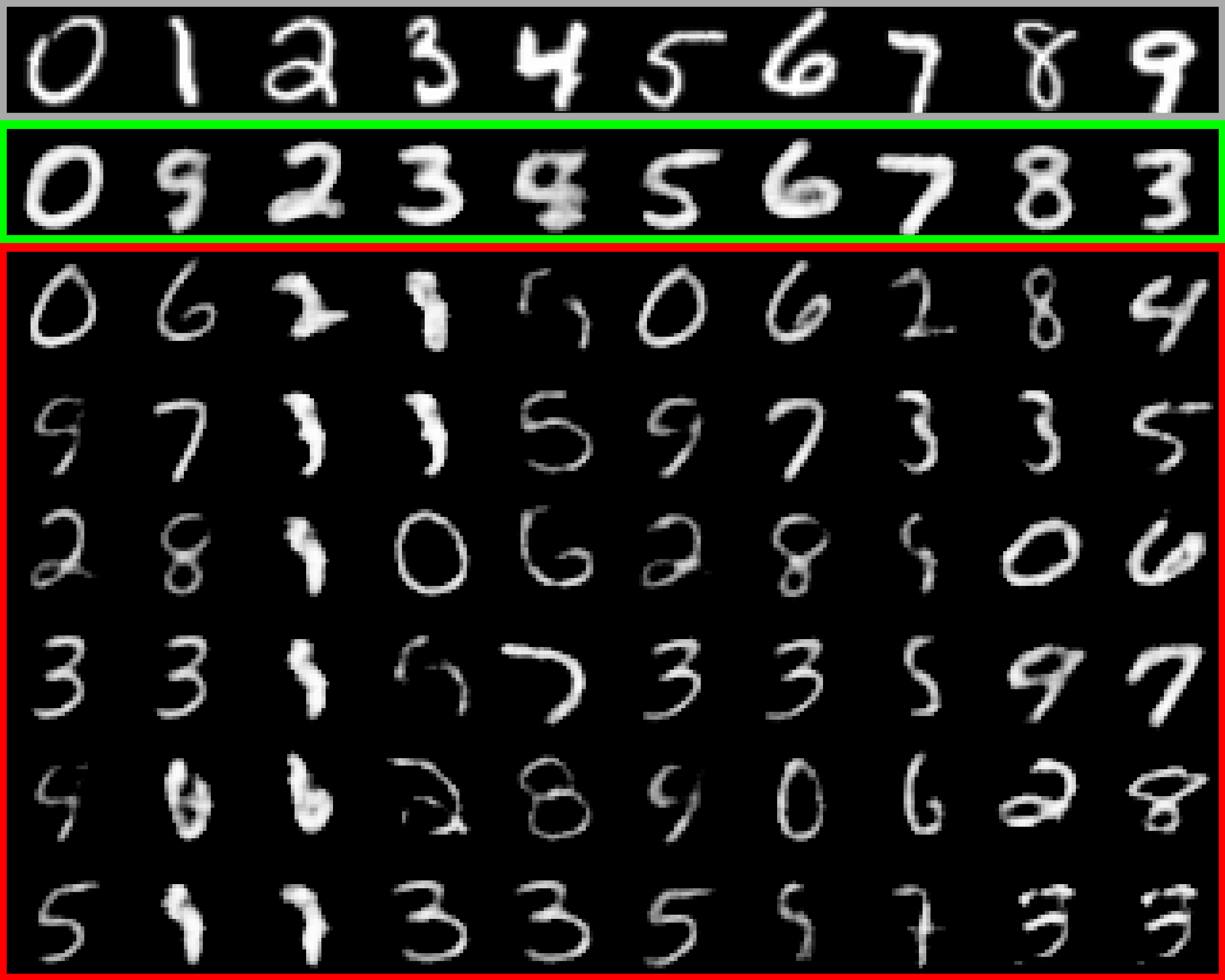}
   		\caption{Smooth-ELBO}
  		\label{fig:MNISTac}
	\end{subfigure}
	\hspace{4mm}
	\begin{subfigure}[b]{.25\textwidth}
	\centering
	\includegraphics[width=\linewidth]{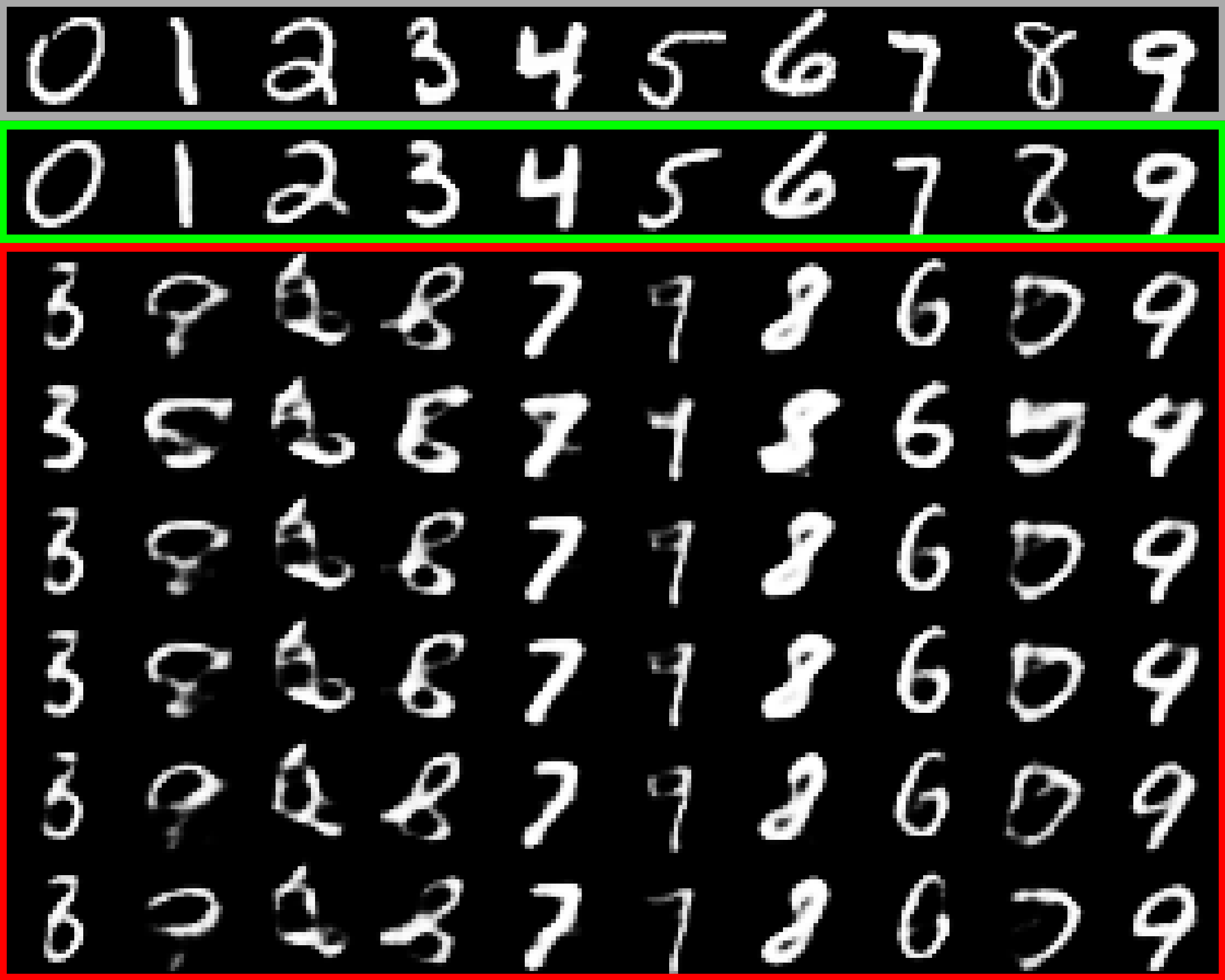}
	\caption{CCVAE}
	\label{fig:MNISTad}
	\end{subfigure}

	\hspace{10mm}

	\begin{subfigure}[b]{.25\textwidth}
		\centering
		\includegraphics[width=\linewidth]{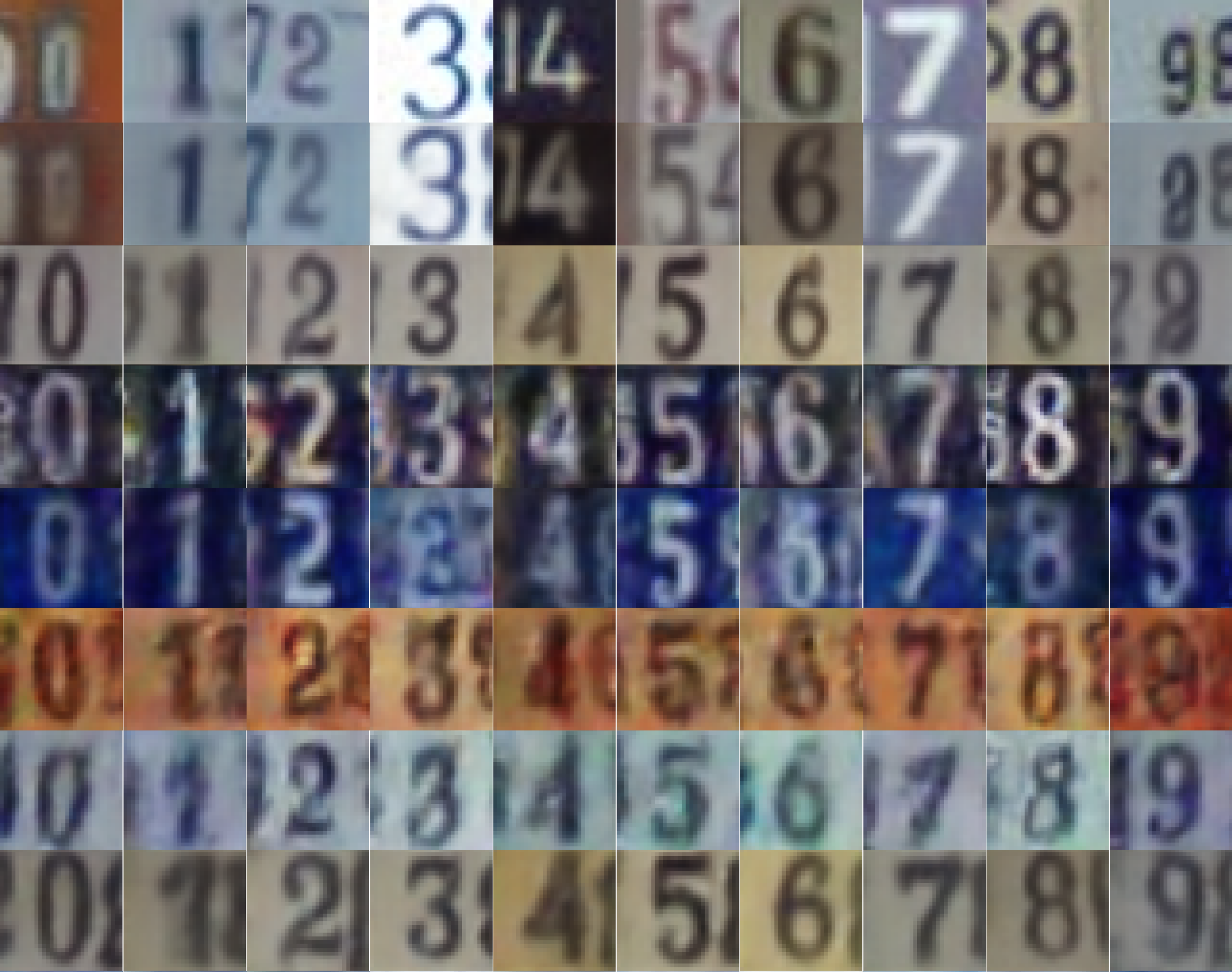}
		\caption{StrWAE}
		\label{fig:SVHNaa}
	\end{subfigure}
	\hspace{4mm}
	\begin{subfigure}[b]{.25\textwidth}
		\centering
		\includegraphics[width=\linewidth]{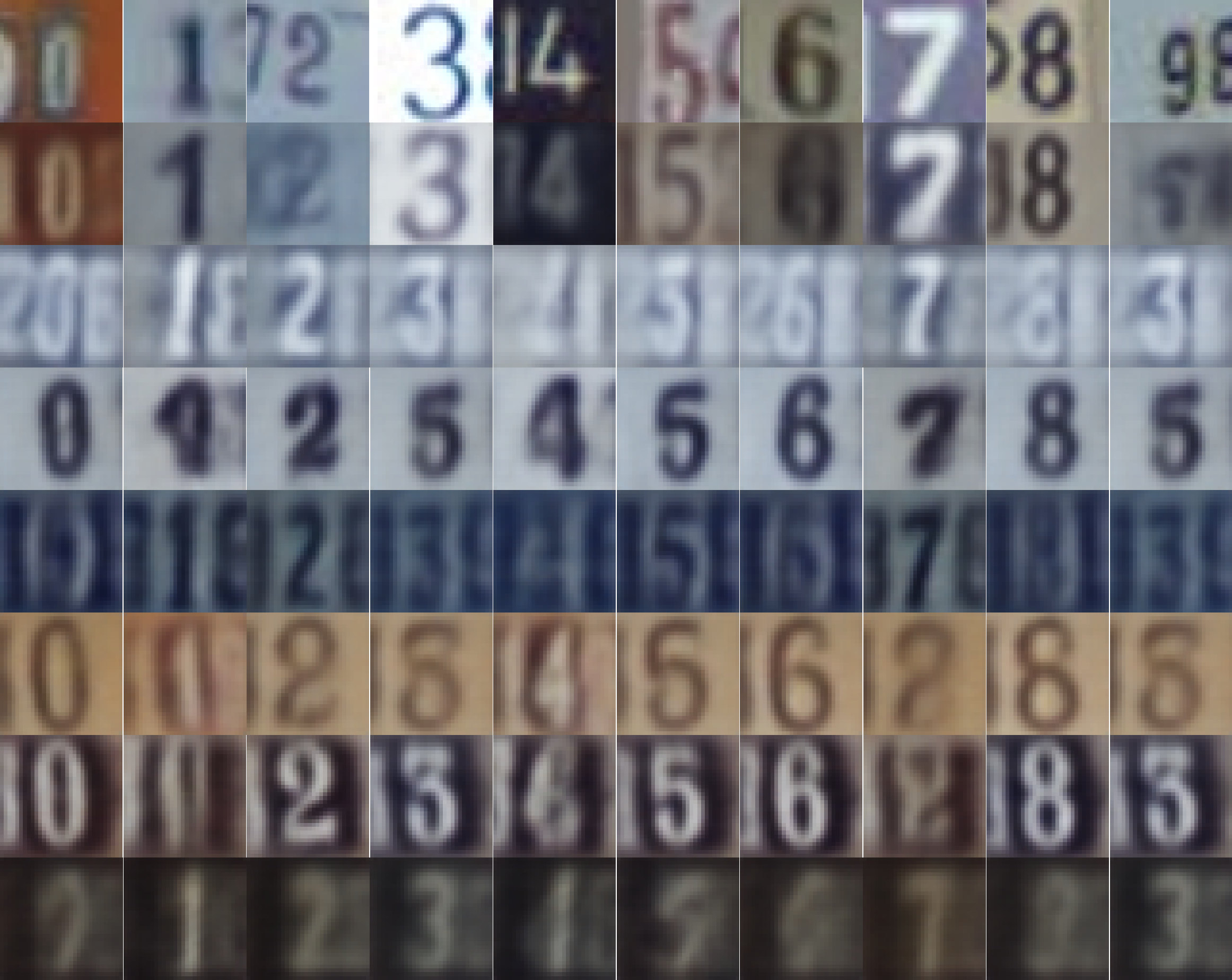}
		\caption{AAE}
		\label{fig:SVHNab}
	\end{subfigure}
	\vskip \baselineskip
	\begin{subfigure}[b]{.25\textwidth}
		\centering
		\includegraphics[width=\linewidth]{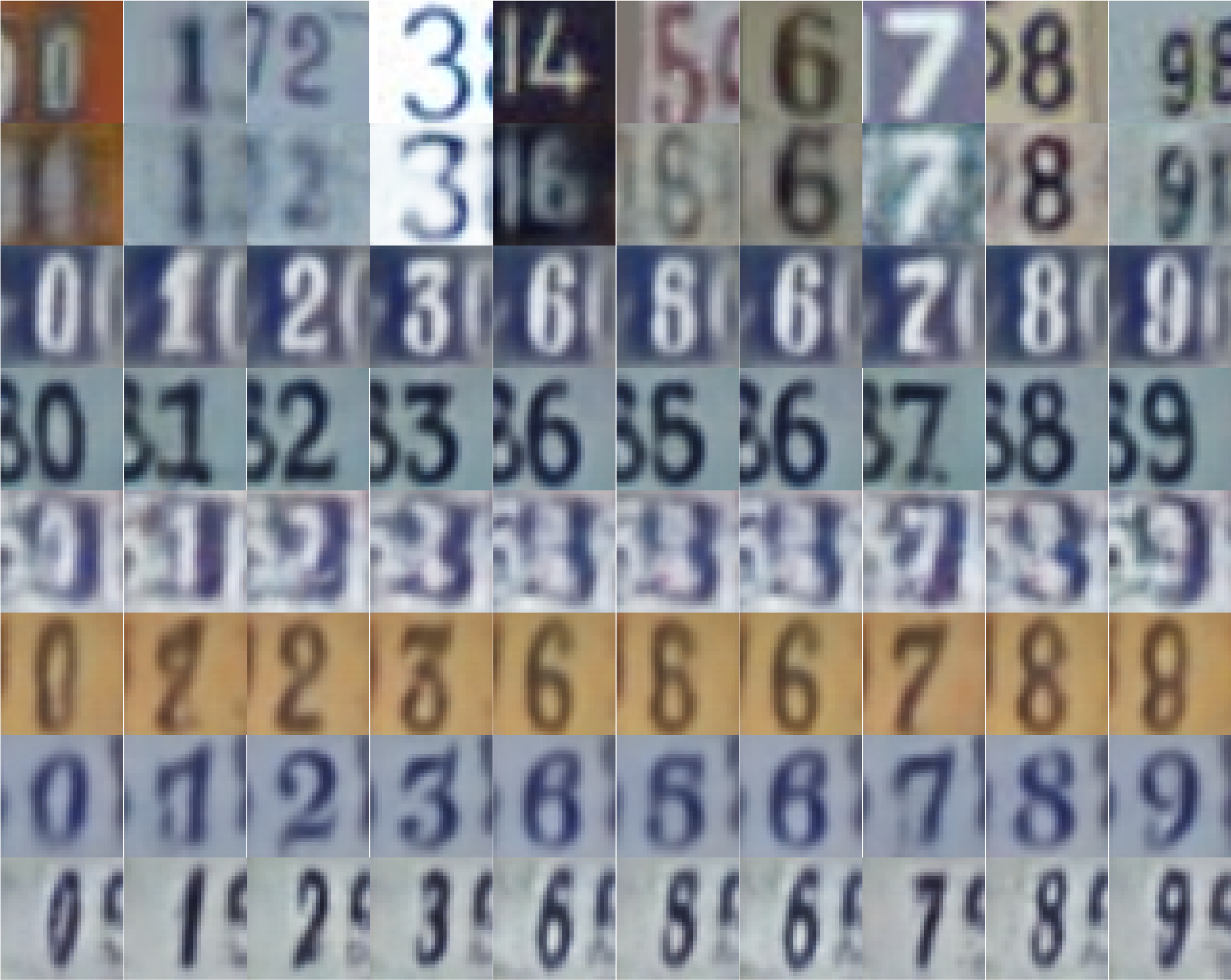}
		\caption{Smooth-ELBO}
		\label{fig:SVHNac}
	\end{subfigure}
	\hspace{4mm}
	\begin{subfigure}[b]{.25\textwidth}
		\centering
		\includegraphics[width=\linewidth]{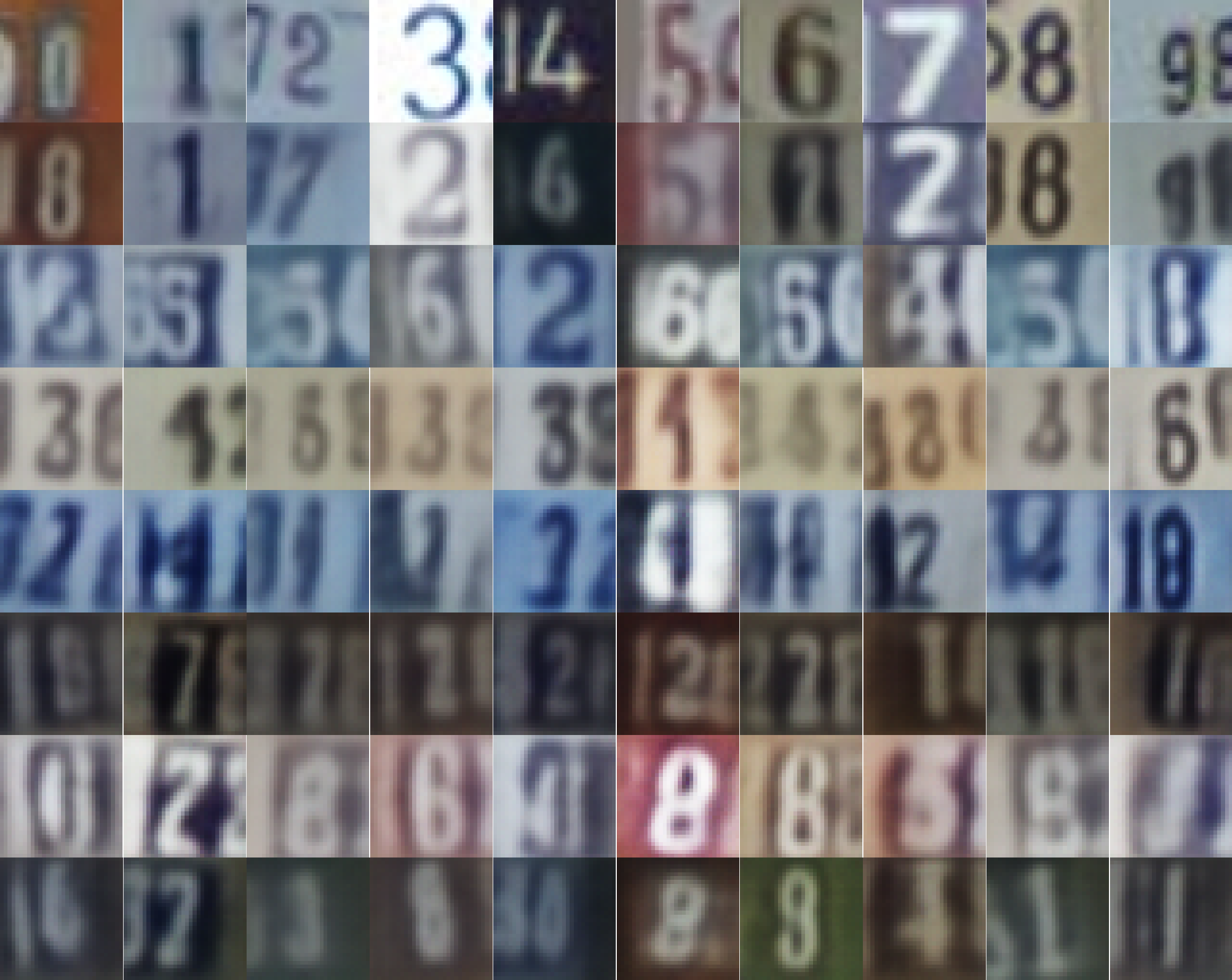}
		\caption{CCVAE}
		\label{fig:SVHNad}
	\end{subfigure}

	\caption{Class-preserving generation from the MNIST and SVHN dataset.
	Green box and red box denote reconstruction images and conditionally generated images respectively.
 	}
	\label{fig:MNISTa}
\end{figure}

\begin{figure}
 \centering
 \begin{subfigure}[b]{.25\textwidth}
   \centering
   \includegraphics[width=\linewidth]{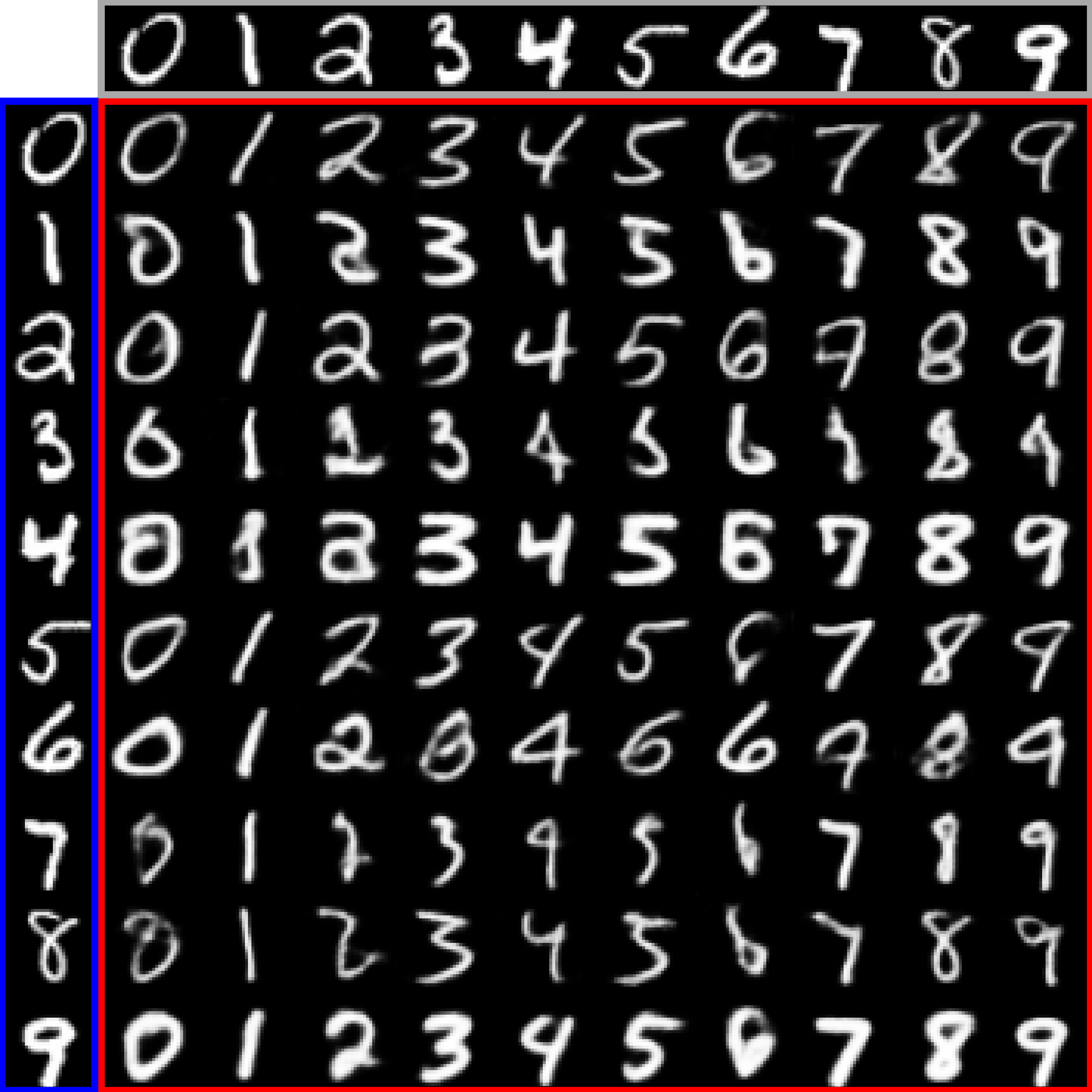}
   \caption{StrWAE}
   \label{fig:MNISTba}
 \end{subfigure}
 \hspace{4mm}
 \begin{subfigure}[b]{.25\textwidth}
   \centering
   \includegraphics[width=\linewidth]{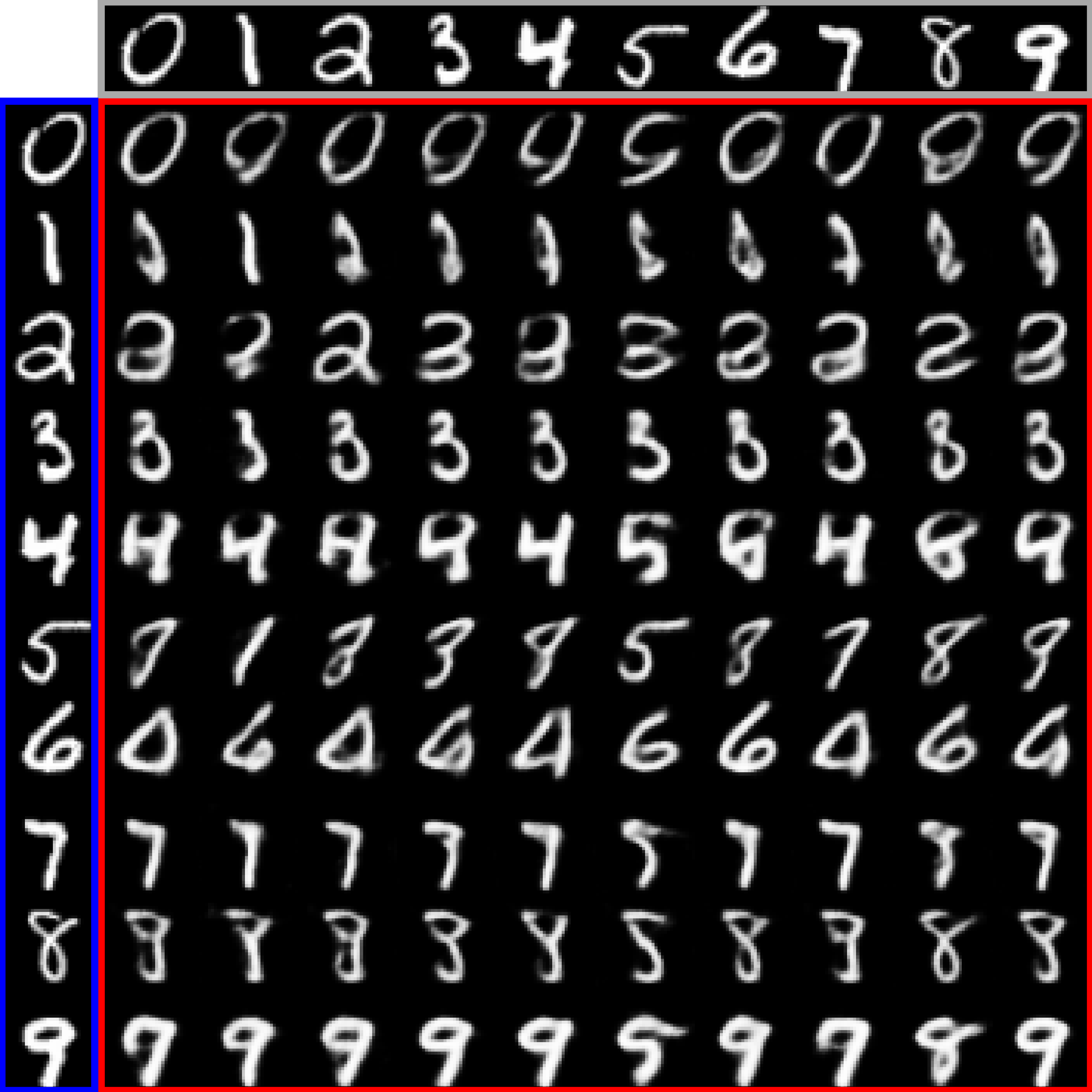}
   \caption{AAE}
   \label{fig:MNISTbb}
 \end{subfigure}
 \vskip \baselineskip
 \begin{subfigure}[b]{.25\textwidth}
   \centering
   \includegraphics[width=\linewidth]{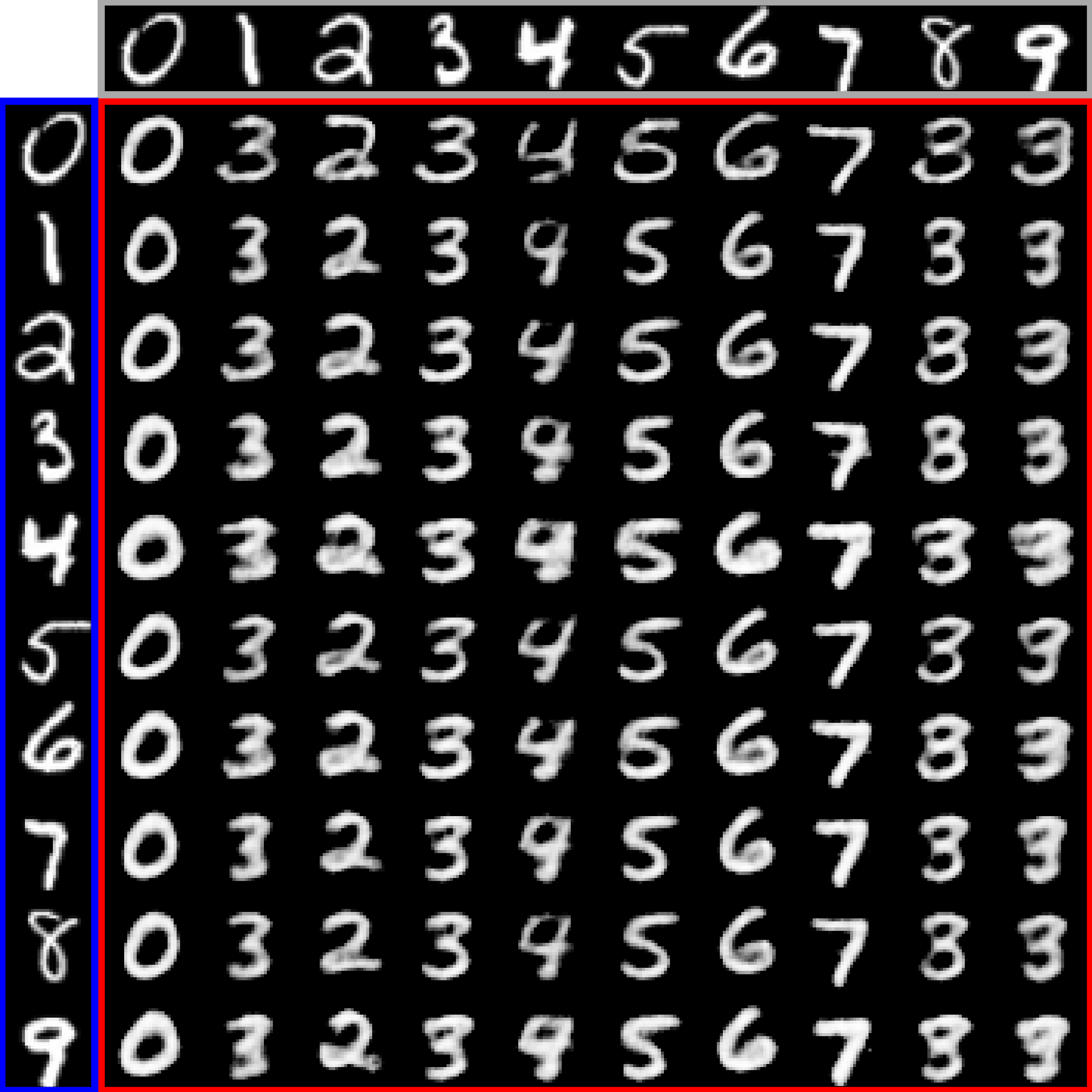}
   \caption{Smooth-ELBO}
   \label{fig:MNISTbc}
 \end{subfigure}
 \hspace{4mm}
 \begin{subfigure}[b]{.25\textwidth}
   \centering
   \includegraphics[width=\linewidth]{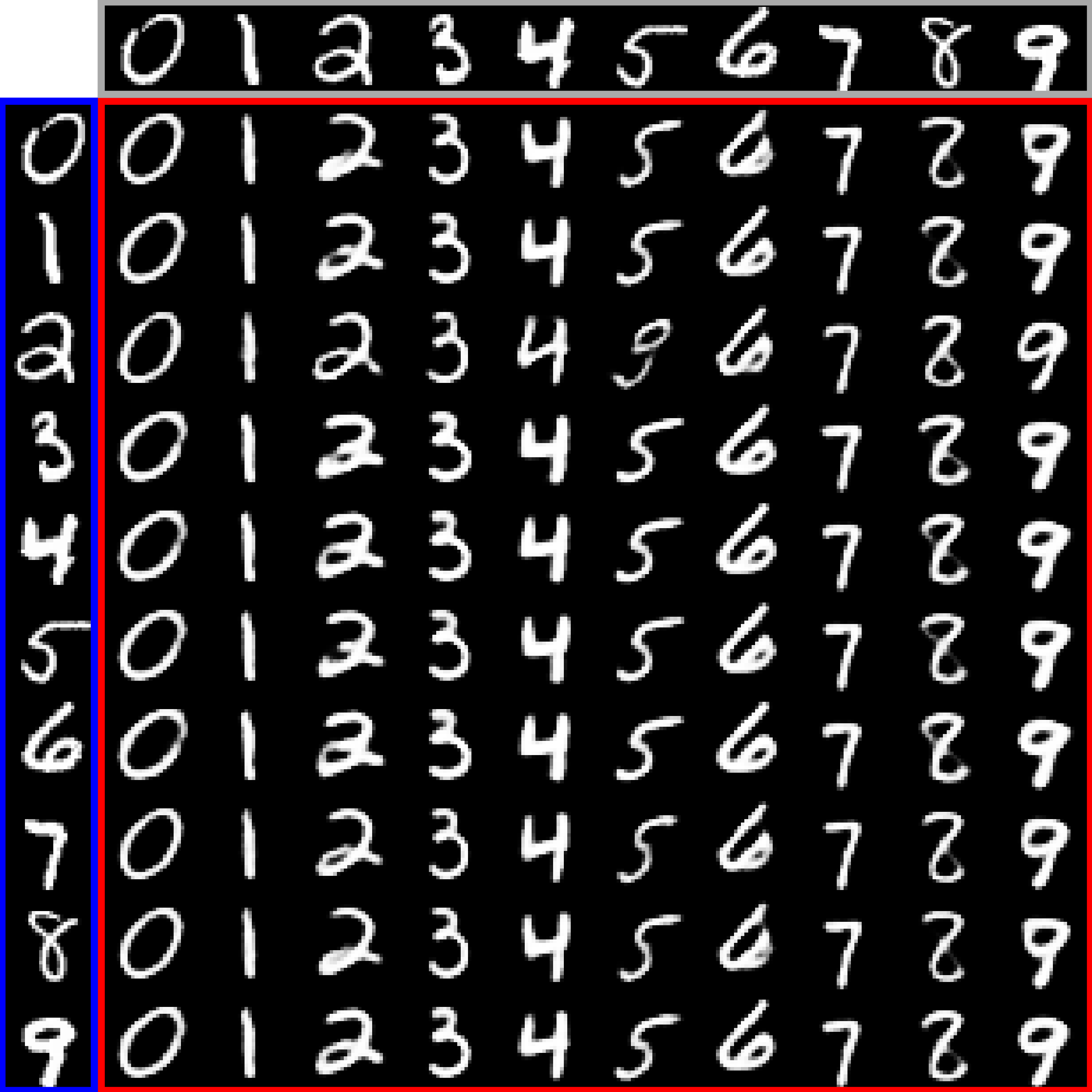}
   \caption{CCVAE}
   \label{fig:MNISTbd}
 \end{subfigure}
 \caption{Style transfer in the MNIST dataset. 
 }
 \label{fig:MNISTb}
 \end{figure}

\paragraph{MNIST and SVHN.} \Cref{fig:MNISTa} depicts the class-preserving samples 
trained with MNIST and SVHN dataset. Note that all test data were not used in training, and we did not provide information about actual digit class $Y$ of the test data to generate images.
\Cref{fig:MNISTb} presents the full result of the style transfer task shown in \Cref{fig:style-transfer}.

\begin{figure}[ht]
	\centering
	\includegraphics[height=.55\linewidth]{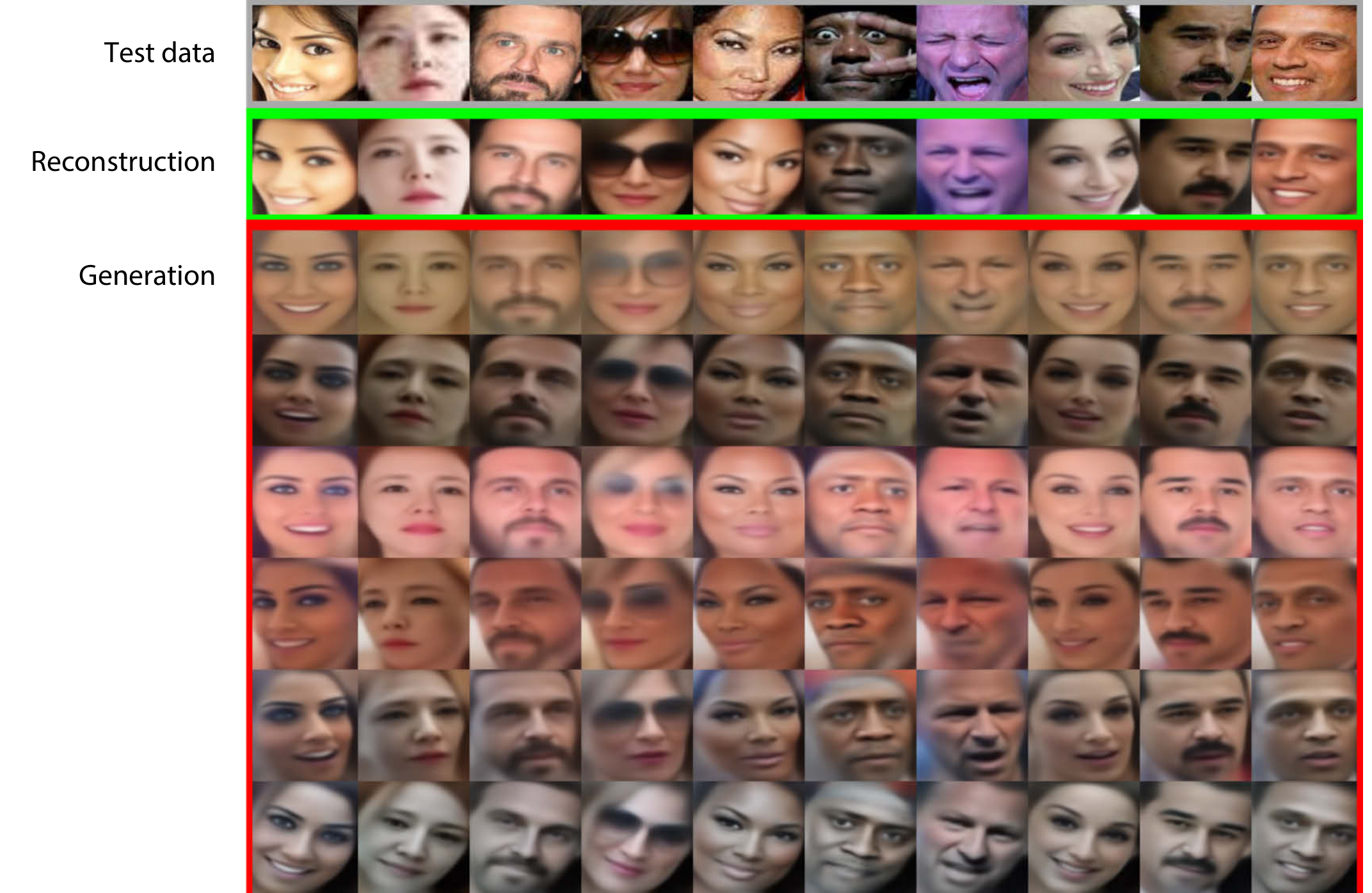}
	\caption{Class-preserving generation from the VGGFace2 dataset.}
	\label{fig:vggface2aa}
\end{figure}

\begin{figure}[ht]
	\centering
	\includegraphics[height=.77\linewidth]{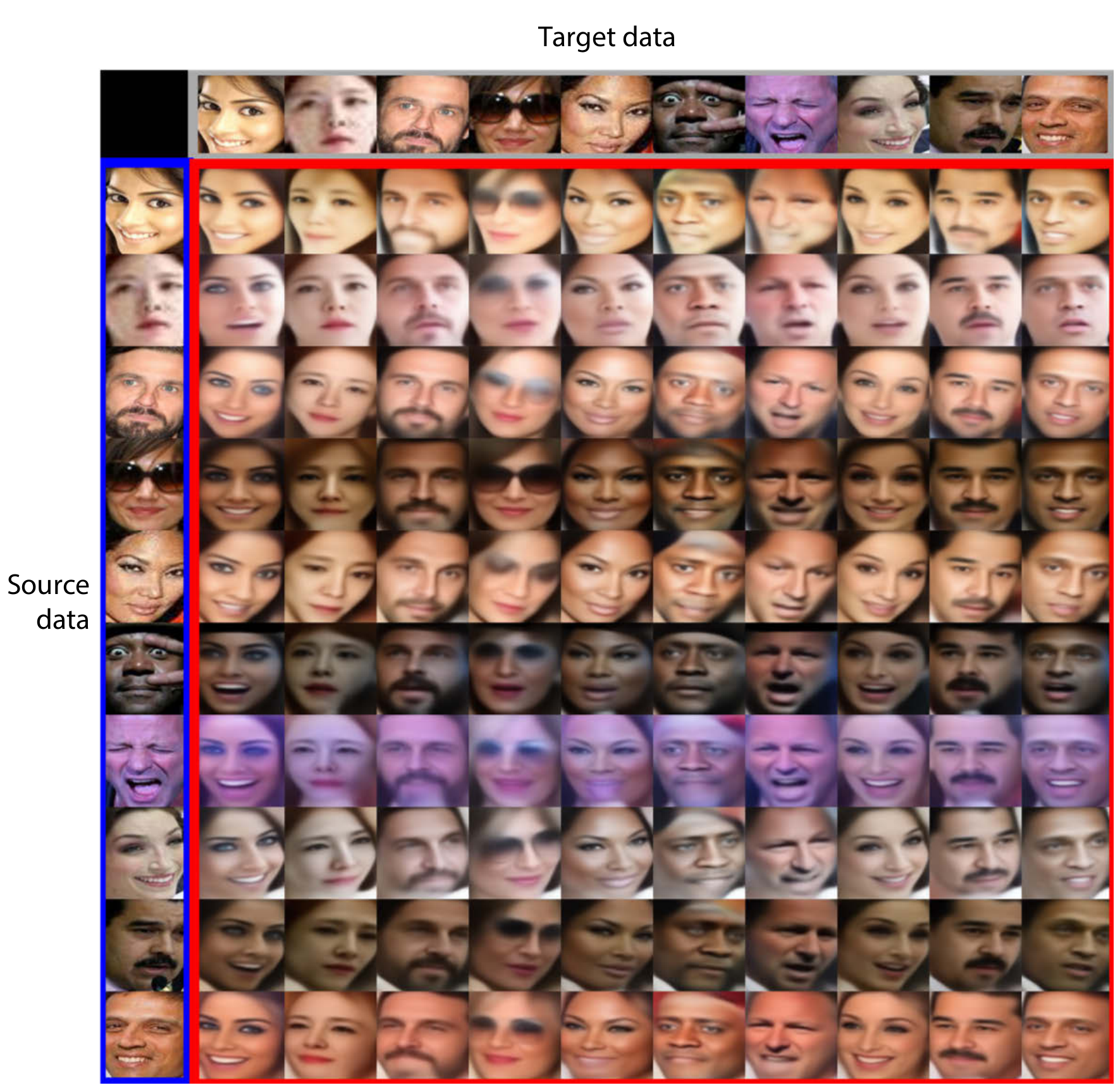}
	\caption{Style transfer in the VGGFace2 dataset.}
	\label{fig:vggface2ab}
\end{figure}

\begin{figure}[t]
	\begin{subfigure}{\textwidth}
	\centering
	\includegraphics[height=0.21\linewidth]{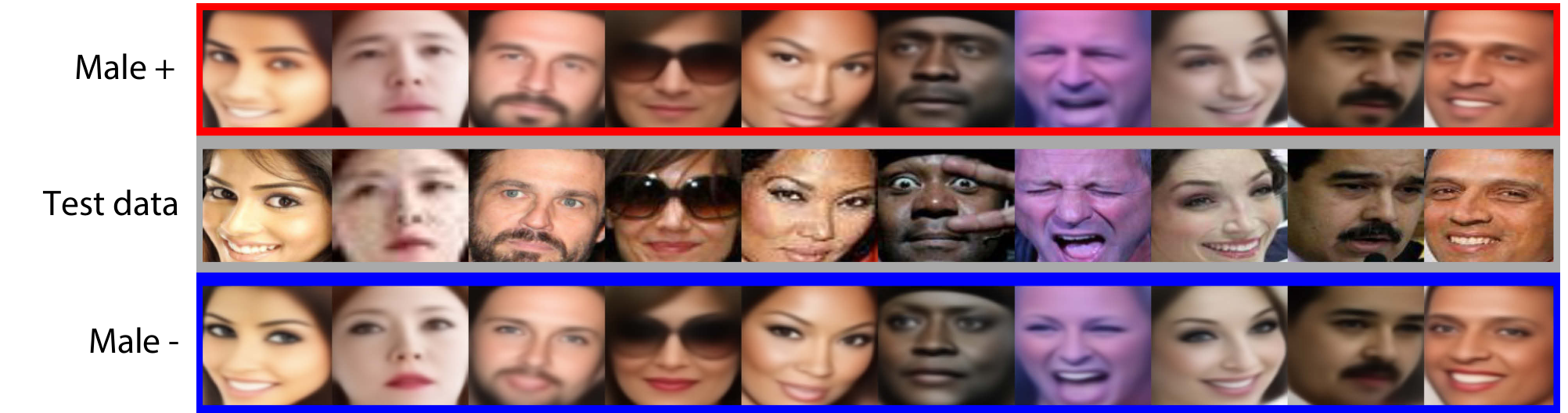}
	\caption{Attribute Manipulation - Male}
	\end{subfigure}
	\begin{subfigure}{\textwidth}
	\centering
	\includegraphics[height=0.21\linewidth]{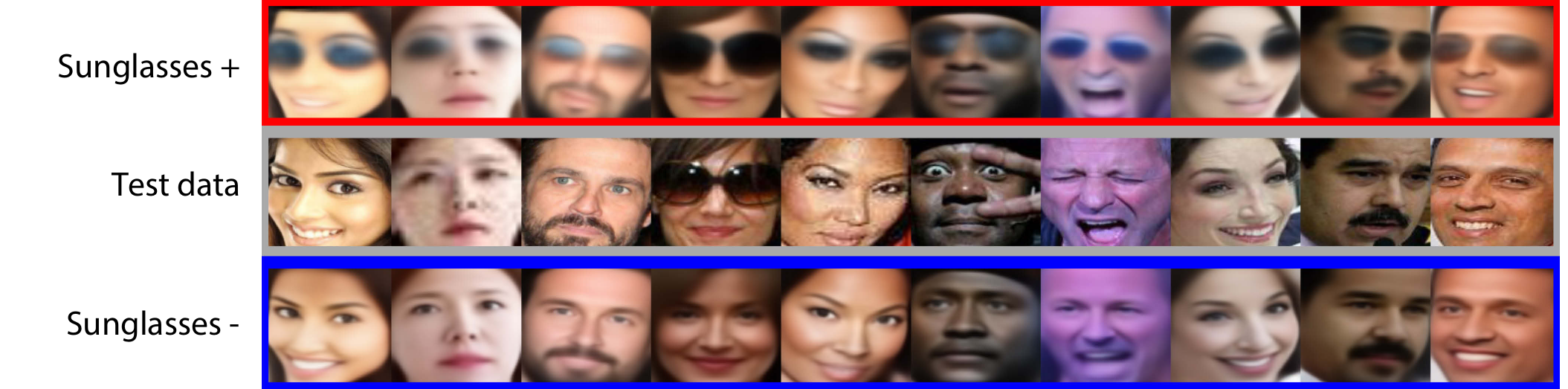}
	\caption{Attribute Manipulation - Sunglasses}
	\end{subfigure}
	\begin{subfigure}{\textwidth}
	\centering
	\includegraphics[height=0.21\linewidth]{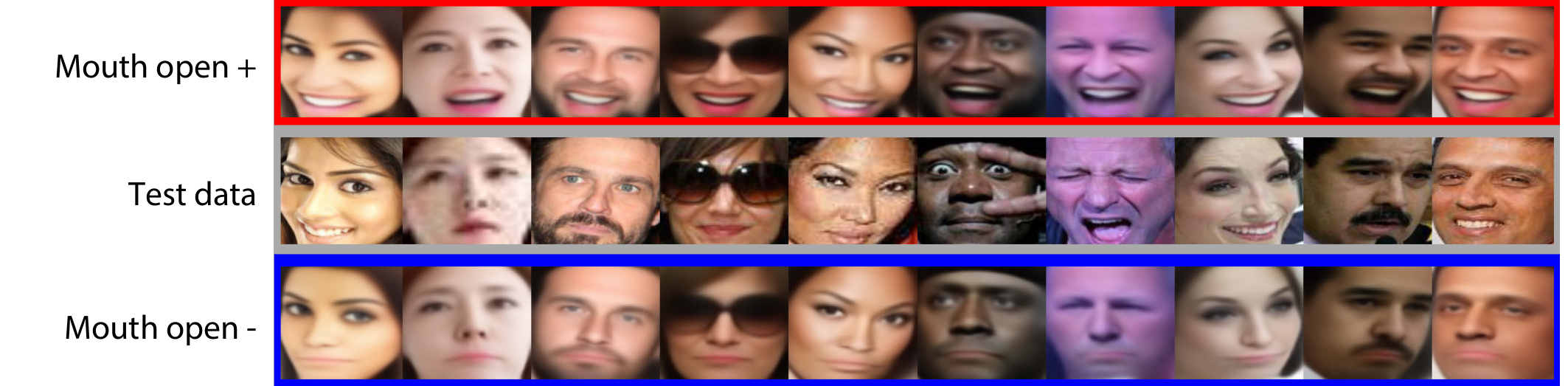}
	\caption{Attribute Manipulation - Mouth open}
	\end{subfigure}
	\caption{Decoded images with attribute score manipulated to either 4.0 (red box, first row) or -3.0 (blue box, third row).}
	\label{fig:vggface2ata}
\end{figure}

\begin{figure}[t]
	\begin{subfigure}{\textwidth}
	\centering
	\includegraphics[height=0.2\linewidth]{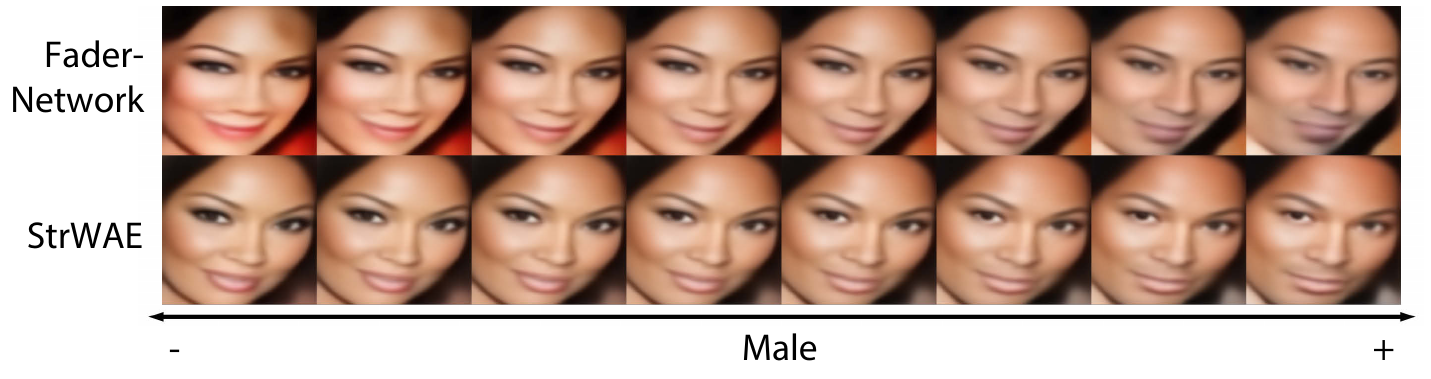}
	\caption{Attribute Interpolation - Male}
	\end{subfigure}
	\begin{subfigure}{\textwidth}
	\centering
	\includegraphics[height=0.2\linewidth]{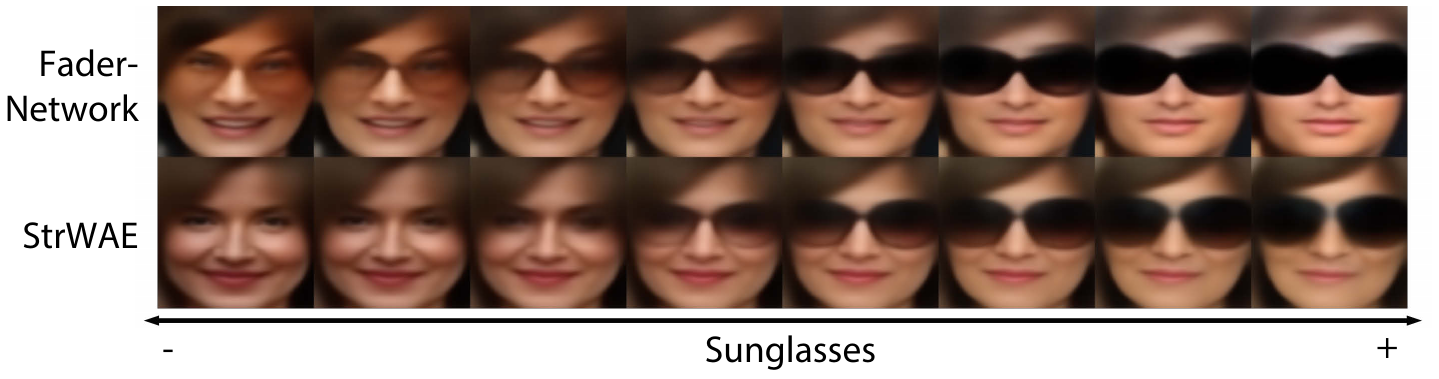}
	\caption{Attribute Interpolation - Sunglasses}
	\end{subfigure}
	\begin{subfigure}{\textwidth}
	\centering
	\includegraphics[height=0.2\linewidth]{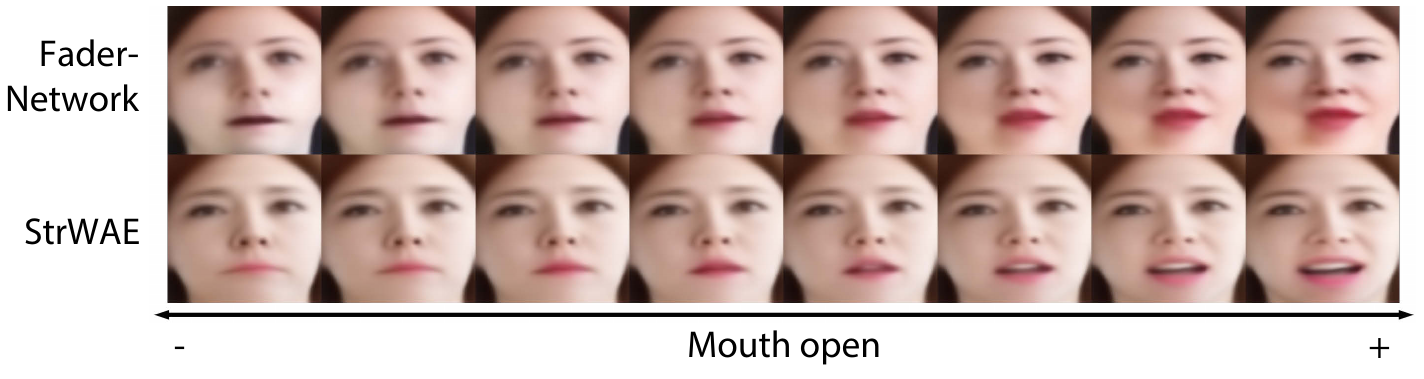}
	\caption{Attribute Interpolation - Mouth open}
	\end{subfigure}
	\caption{Decoded images with attribute score interpolated in trained Fader Network and StrWAE}
	\label{fig:vggface2inta}
\end{figure}

\paragraph{VGGFace2.}
\Cref{fig:vggface2aa} shows the class-preserving generation results for the VGGFace2 dataset, extending the corresponding results in \Cref{fig:condgen}.
\Cref{fig:vggface2ab} shows the extended style transfer results corresponding to \Cref{fig:style-transfer}.
%
\Cref{fig:vggface2ata,fig:vggface2inta} extend the attribute manipulation results (\Cref{fig:attribute}), including gender, sunglasses and mouth open state.
Manipulating the gender attribute changed eyes and lips of the test data so that the images resemble stereotypical male (or female) pictures.
Letting the sunglasses attribute positive produced decoded images having darkened eye area 
that resembles sunglasses; making it negative
on an image with sunglasses produced one without them. 
Manipulating mouth open could make the manipulated images with either mouth wide open or closed.

\begin{figure}
	\centering
	\begin{subfigure}{.5\textwidth}
	\centering
	\includegraphics[height=0.8\linewidth]{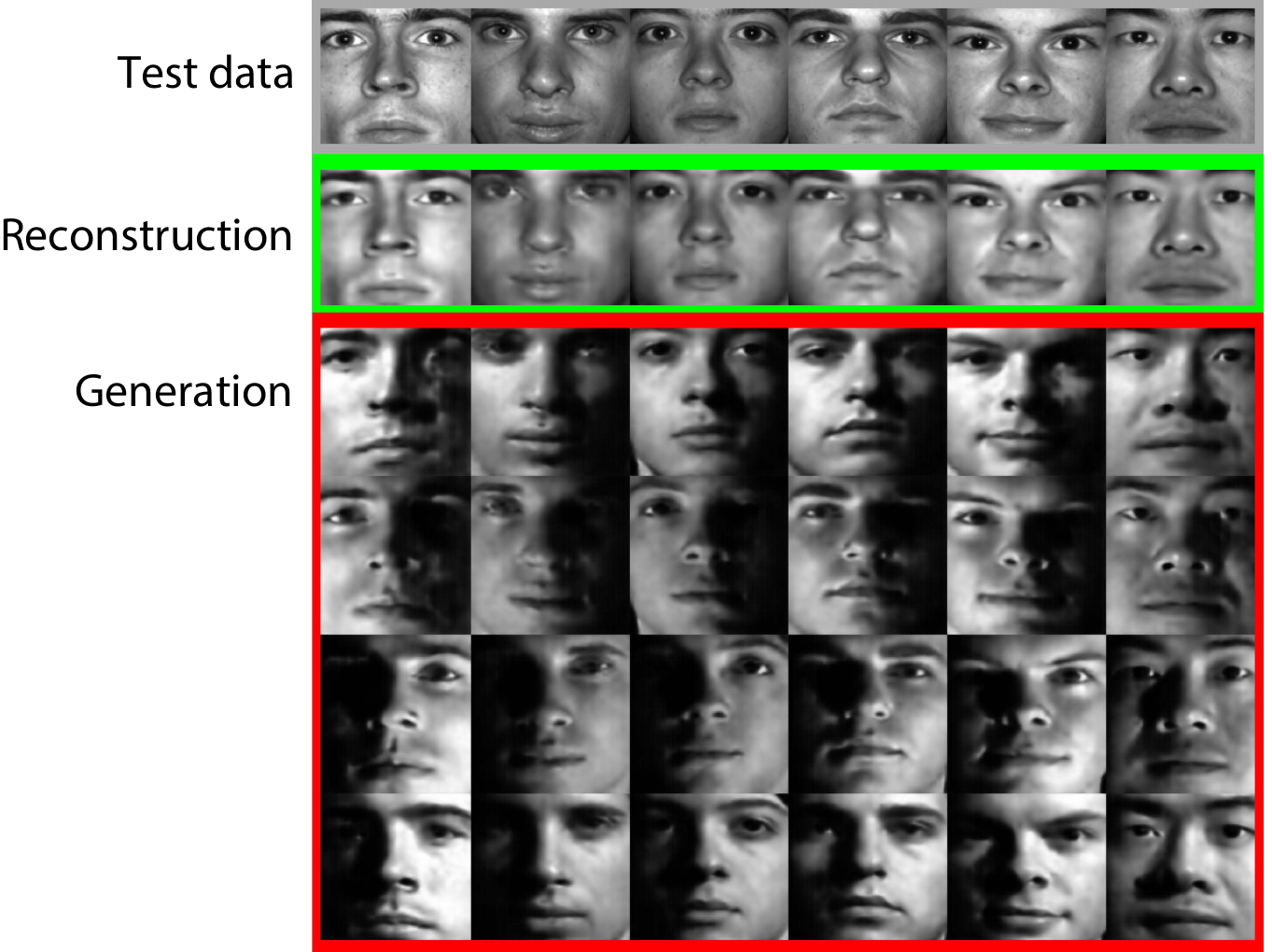}
	\caption{StrWAE}
	\label{fig:eYalebaa}
	\end{subfigure}
	\hfill
	\begin{subfigure}{.4\textwidth}
	\centering
  	\includegraphics[height=\linewidth]{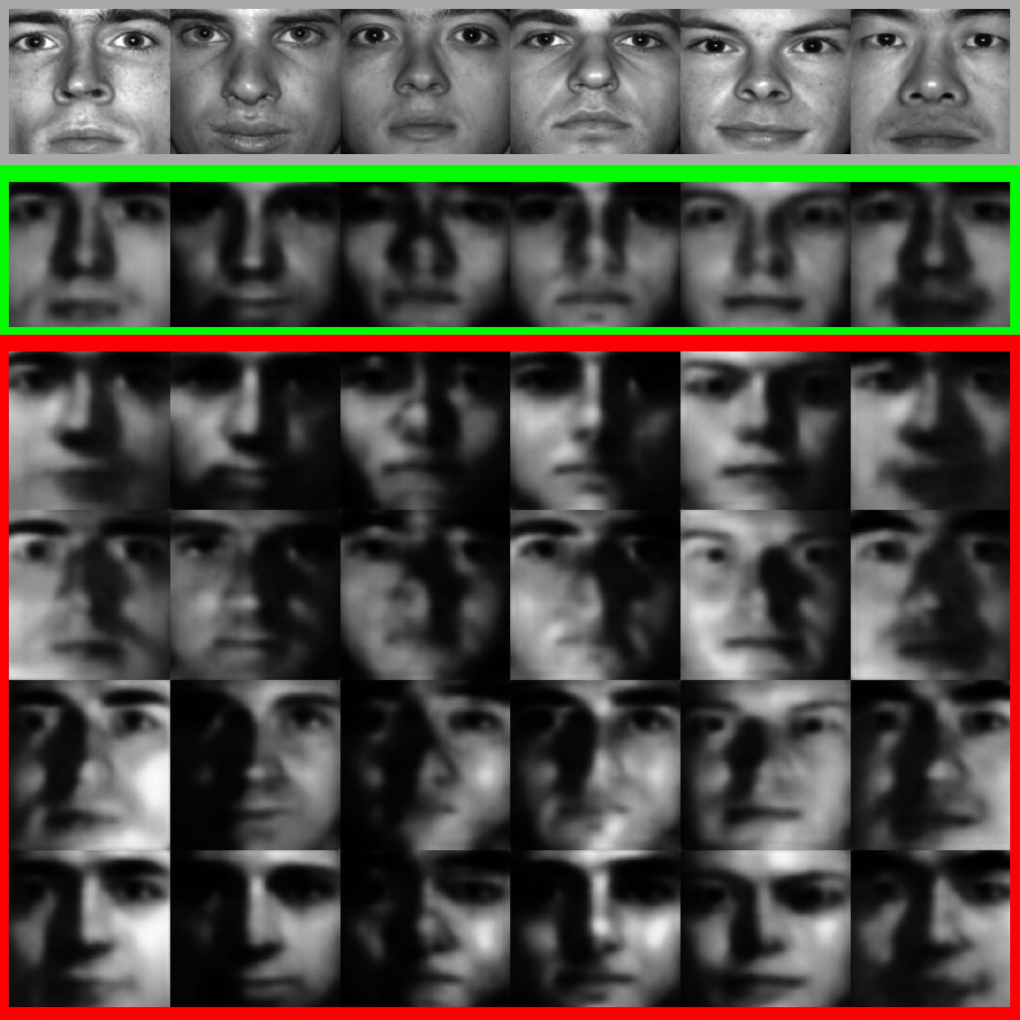}
	\caption{HCV}
	\label{fig:eYalebab}
	\end{subfigure}
	\caption{Class-preserving generation from the Extended Yale B dataset.}
	\label{fig:eYaleba}
\end{figure}

\paragraph{Extended Yale B.}
\Cref{fig:eYaleba} depicts the class-preserving samples generated from StrWAE 
and HCV, 
trained with the Extended Yale B dataset, which enlarges the corresponding results presented in \Cref{fig:condgen}. 
Note that StrWAE has better generation quality and clearer effects of manipulating the lighting conditions than HCV, while keeping the identity of the test data.

\section{Experiments on a Tabular Dataset}\label{sec:exp_diverse}

We reproduced the experiment on fair representations in \citet{louizos2016variational} using the Adult Income dataset, where the response variable $Y$ is an indicator of high income and the nuisance variable $S$ is gender. The size of train data and test data are 30,162 and 15,060, respectively, and all variables are fully-observed. Continuous variables were categorized into 5 categories, and one-hot encoding was used for variables with multiple category. The goal here is that the fair representation $Z_1 = g_2(Y, f(X, Y, S))$ encompasses information of $Y$ while excluding information related to $S$. Consequently, we expect this representation to yield high classification accuracy for $Y$ and low classification accuracy for $S$. Furthermore, the probability of predicting $Y=1$ should be similar regardless of $S$. To formulate our framework in this setting, modeling of the conditional distribution of the data on $S$ is required since $Y$ and $S$ are correlated, in which case the formulation in \Cref{sec:app-strwae-fair} should be applied. Fairness is measured by the demographic parity, $\Delta_{DP} := | P(\hat{Y} = 1 | S = 1) - P(\hat{Y} = 1 | S = 0) |$. We used the logistic regression to predict $Y$ and $S$ from $Z_1$. StrWAE showed higher accuracy on $Y$ and lower $\Delta_{DP}$ compared to HCV. VAE achieved the highest accuracy on $Y$ and lowest accuracy on $S$, but with large statistical parity.

\begin{table}[ht]
    \centering
    \caption{Fair representation results. Accuracy is measured by logistic regression. VAE denotes HCV without HSIC penalty term.}
    \begin{tabular}{cccc}
        \toprule
        Model & $Y$-accuracy & $S$-accuracy & $\Delta_{DP}$ \\
        \midrule
        VAE & \textbf{0.8249 (±7.818e-4)} & \textbf{0.6638 (±5.458e-4)} & 0.1586 (±3.311e-3) \\
        HCV & 0.8090 (±1.972e-3) & 0.6738 (±0.0) & 0.0718 (±4.748e-3) \\
        StrWAE & 0.8193 (±6.567e-3) & 0.6735 (±4.384e-4) & \textbf{0.05583 (± 0.01200)} \\
        \bottomrule
    \end{tabular}
    \label{tab:fairness}
\end{table}


\end{document}